\pdfoutput=1
\documentclass[10pt,twocolumn,letterpaper]{article}
\usepackage[pagenumbers]{cvpr-preprint}
\usepackage{microtype,multirow,tabularx,makecell,stfloats}
\definecolor{linkblue}{rgb}{0.21,0.49,0.74}
\usepackage[breaklinks,colorlinks,allcolors=linkblue]{hyperref}
\usepackage{bookmark}
\graphicspath{{figures/}}
\newcommand{\inst}[1]{\textsuperscript{\normalfont #1}}
\newcommand{\scenecase}[1]{\hyperlink{case.#1}{Case~#1}}
\bookmarksetup{depth=2}
\newcounter{coregenalgorithm}
\renewcommand{\thecoregenalgorithm}{S\arabic{coregenalgorithm}}
\newcommand{\algheading}[2]{%
  \refstepcounter{coregenalgorithm}\label{#1}%
  \hrule\smallskip\noindent\textbf{Algorithm~\thecoregenalgorithm.\enspace #2}\par\smallskip}
\makeatletter
\patchcmd{\@maketitle}{\vskip .375in}{\vskip .14in}{}{}
\patchcmd{\@maketitle}{\vspace*{24pt}}{\vspace*{12pt}}{}{}
\patchcmd{\@maketitle}{\vspace*{12pt}\end{center}}{\vspace*{0pt}\end{center}}{}{}
\apptocmd{\@maketitle}{%
  \par\vspace{-8pt}%
  \noindent\begin{minipage}{\textwidth}
  \centering
  \includegraphics[width=\linewidth]{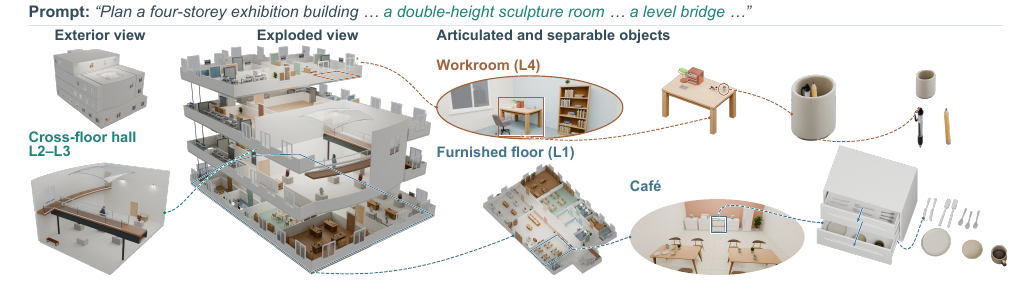}
  \captionsetup{hypcap=false,skip=4pt}
  \captionof{figure}{\textbf{CoReGen generates multi-floor buildings with complex architecture and interactive interiors.}
  The exhibition building combines a double-height hall, a bridge, and a curved roof with furnished rooms and articulated and movable objects.}
  \label{fig:teaser}
  \end{minipage}\par\vspace{7pt}
}{}{\PackageError{coregen}{Teaser placement failed}{Check the title block.}}
\makeatother
\newcommand{\startsupplement}{%
  \setcounter{section}{0}\setcounter{table}{0}\setcounter{figure}{0}\setcounter{equation}{0}%
  \renewcommand{\thesection}{S\arabic{section}}%
  \renewcommand{\thetable}{S\arabic{table}}%
  \renewcommand{\thefigure}{S\arabic{figure}}%
  \renewcommand{\theequation}{S\arabic{equation}}%
  \renewcommand{\theHsection}{supp.\arabic{section}}%
  \renewcommand{\theHsubsection}{\theHsection.\arabic{subsection}}%
  \renewcommand{\theHsubsubsection}{\theHsubsection.\arabic{subsubsection}}%
  \renewcommand{\theHtable}{supp.\arabic{table}}%
  \renewcommand{\theHfigure}{supp.\arabic{figure}}%
  \renewcommand{\theHequation}{supp.\arabic{equation}}%
  \twocolumn[{\centering\pdfbookmark[0]{Supplementary Material}{supplement}%
     \Large\bfseries Supplementary Material\par\vspace{10pt}}]%
  \noindent We describe CoReGen's implementation (Sec.~\ref{sec:supp_method}) and the CoReWorld dataset (Sec.~\ref{sec:supp_dataset}).
  Section~\ref{sec:supp-evaluation} details the evaluation and robot demonstrations. Section~\ref{sec:supp_analysis} analyzes failures and presents additional views of the generated scenes. Section~\ref{supp:complete_prompts} lists all 100 evaluation prompts.\par}

\newenvironment{visualplate}{\par\begingroup\centering\captionsetup{type=figure,skip=5pt}\parindent=0pt}{\par\endgroup}
\newcommand{\visualheading}[3]{%
  \pdfbookmark[2]{#1}{video.#2}%
  \noindent{\large\bfseries #1}\hfill{\small Video~#2\quad\scenecase{#3}}\par\smallskip\noindent}

\title{CoReGen: Coupled Planning and Hierarchical Revision for Physically Interactive\\
Building-Scale Scene Generation}
\author{%
  \normalsize Junyi Yao\inst{1}\quad Mingxuan Zhao\inst{1}\quad Pufan Li\inst{1}\quad
  Bi'an Du\inst{1}\quad Wei Dai\inst{2}\quad Xinjie Gao\inst{1}\quad Wei Hu\inst{1}\\[3pt]
  \normalsize\inst{1}Peking University\qquad\inst{2}Xi'an Jiaotong University}
\date{}
\hypersetup{
  pdftitle={CoReGen: Coupled Planning and Hierarchical Revision for Physically Interactive Building-Scale Scene Generation},
  pdfauthor={Junyi Yao, Mingxuan Zhao, Pufan Li, Bi'an Du, Wei Dai, Xinjie Gao, Wei Hu},
  pdfsubject={Language-driven generation of physically interactive building-scale scenes},
  pdfkeywords={3D scene generation, architectural layout, agentic generation, embodied simulation, CoReWorld},
  colorlinks=true,linkcolor=linkblue,citecolor=linkblue,urlcolor=linkblue,
  pdfdisplaydoctitle=true,bookmarksopen=true,bookmarksopenlevel=1,bookmarksnumbered=true,
  pdfstartview=FitH
}

\begin{document}
\maketitle
\pdfbookmark[1]{Abstract}{abstract}
\begin{abstract}
Generating building-scale scenes for embodied simulation requires architectural geometry and object arrangements that support the same activities.
Existing pipelines often fix the building geometry before floor planning and furnishing, leaving some interaction conflicts unresolved even after objects are rearranged.
We propose \textbf{CoReGen}, a language-driven agentic framework that generates physically interactive multi-floor scenes through two complementary mechanisms.
With \emph{coupled planning}, we derive 2D room layouts from shared 3D geometry and use room requirements to revise that geometry across floors.
With \emph{adaptive hierarchical revision}, we use geometric checks and physical simulation to decide which objects, rooms, or architectural components to modify while preserving unaffected parts of the scene.
CoReGen leads the human evaluation in realism, requirement satisfaction, and aesthetic quality, receiving 83\% of overall preferences.
Compared with Codex, it reduces generation time and token consumption per object by about 90\%.
We also introduce \textbf{CoReWorld}, a dataset of approximately 1,000 interactive buildings with 12,000 rooms and one million object instances, spanning diverse building uses, spatial configurations, and interior arrangements.
\end{abstract}

\section{Introduction}
\label{sec:intro}

Research on general-purpose robots increasingly targets long-horizon tasks that combine navigation and object manipulation in everyday environments~\cite{black2025pi05,li2023behavior1k,che2026mansion}.
Training and evaluating these capabilities require experience in diverse settings, yet collecting real-world robot data is costly and time-consuming~\cite{maddukuri2025simreal}.
Simulation lets us scale up training and evaluate policies under controlled conditions~\cite{savva2019habitat,nasiriany2026robocasa365}.
For these tasks, simulated buildings need to capture both the spatial variety of real environments and the physical interactions they support.

Recent work has explored spatial diversity through procedural and language-guided generation of furnished multi-room layouts~\cite{deitke2022procthor,yang2024holodeck,li2026homeworld}, and physical interactivity through articulated asset generation and interaction-aware placement~\cite{joshi2025infinigenarticulated,du2026physag3d,yang2024physcene}.
Agentic frameworks further coordinate planning, construction, and validation to generate detailed interactive interiors and connected multi-floor buildings~\cite{pfaff2026scenesmith,che2026mansion}.
However, many pipelines fix architectural geometry before detailed floor planning and furnishing.
Requirements that emerge during room allocation, object placement, or simulation then have limited influence on earlier decisions.
This makes it difficult to generate complex 3D architecture and functional interiors together.

The exhibition building in Fig.~\ref{fig:teaser} illustrates this interdependence.
The double-height sculpture hall determines where rooms can be placed on the floor above.
A bridge across the hall provides an upper-level route, while the height and placement of the sculptures below constrain the bridge's elevation and position.
Together, the architectural design and the layout must preserve space for both circulation and object use.

To address this challenge, we introduce \textbf{CoReGen}, a hierarchical agentic framework for generating physically interactive buildings from natural language.
We develop \emph{coupled planning} to coordinate 2D room layouts and 3D architectural geometry.
Shared structures define the space available to individual rooms, and each room's access and clearance requirements constrain the same structures in return.

These constraints become more specific as we furnish the building.
A collision may be resolved by moving one object, or it may require changing a room boundary or a structure shared across floors.
We therefore develop \emph{adaptive hierarchical revision} to determine which decisions to revisit and how far the changes should propagate.
The agent uses geometric and physical feedback to select edits within a shared hierarchy of regions, rooms, object groups, and individual objects.
By tracking dependencies across this hierarchy, we can revise the surrounding architecture while reusing unaffected scene content and validation results.

We summarize our contributions as follows.
\begin{itemize}
  \item We introduce \textbf{CoReGen}, a language-driven agentic framework for generating physically interactive environments that combine spaces spanning multiple floors, interiors with varying heights, and curved architectural geometry.
  \item We couple 2D room layouts with 3D architectural geometry and use adaptive hierarchical revision to translate geometric and simulation feedback into changes at the appropriate spatial scale.
  \item We evaluate the complete system on 100 briefs. CoReGen leads the reported architectural and object placement metrics and receives 83\% of overall preferences. We also introduce \textbf{CoReWorld}, a dataset of approximately 1,000 interactive buildings with 12,000 rooms and one million object instances.
\end{itemize}

\section{Related Work}
\label{sec:related}

\subsection{Building and Interior Layout Generation}
Optimization and learned geometric models translate functional requirements and spatial relations into floor plans and building volumes~\cite{merrell2010architecture,hu2020graph2plan,shabani2023housediffusion,chang2021buildinggan}.
Hierarchical representations also organize 3D part assembly~\cite{du2024generative}, world modeling~\cite{du2026part}, and sparse-view reconstruction~\cite{du2026hiergf}.
Within buildings, joint optimization and heterogeneous graph models capture dependencies between room boundaries and furniture layouts~\cite{xiang2026colayout,miao2026nestwork}.
Hierarchical approaches extend generation across floors by coordinating building structure and progressively furnishing rooms~\cite{che2026mansion,tang2026text2villa}.
When a pipeline fixes the building envelope before laying out rooms or fixes room boundaries before furnishing, later requirements have limited influence on earlier choices.
We extend the idea of joint layout modeling to shared architectural components, so that room requirements on different floors can constrain the same 3D design.

\subsection{Language-Guided and Agentic Generation}
Natural language can specify spatial constraints for scene generation~\cite{yang2024holodeck} and guide view-consistent editing~\cite{li2026view}.
Chain-of-thought reasoning has been used to refine visual prompts~\cite{yao2024promptcot} and plan explicit 3D layouts~\cite{ran2025directlayout}.
Agentic systems combine tool execution with semantic, visual, or physical feedback to refine scenes iteratively~\cite{yang2025sceneweaver,xia2026sage,pfaff2026scenesmith}.
Hierarchical decomposition and local layout optimization make these decisions manageable at larger scales~\cite{li2026homeworld,ran2026scenemosaic}.
As SceneSmith notes, a later stage may encounter a constraint that it cannot resolve within the decisions left open to it~\cite{pfaff2026scenesmith}.
We track which design task can change each attribute and which other tasks depend on it. This lets the agent revisit the source of a conflict even when the conflict first appears during furnishing.

\subsection{Physically Interactive Scene Generation}
Procedural methods generate large collections of furnished environments by combining reusable assets with placement constraints~\cite{deitke2022procthor,raistrick2024infinigenindoors}.
Interaction-aware synthesis and optimization account for collisions, access, and the space required for articulated motion~\cite{yang2024physcene,sun2024haisor}.
Procedural and generative approaches also construct interactive assets~\cite{joshi2025infinigenarticulated,du2026physag3d}, while executable scene programs integrate layout with editable articulated objects~\cite{wang2026scenecode}.
These methods motivate our use of the actual geometry and motion range of each asset during placement.
When the required motion is incompatible with the available space, we can also revise the room boundary or a shared architectural component.

\begingroup
\boldmath
\section{Method}
\label{sec:method}

\begin{figure*}[t]
    \centering
    \includegraphics[width=\linewidth]{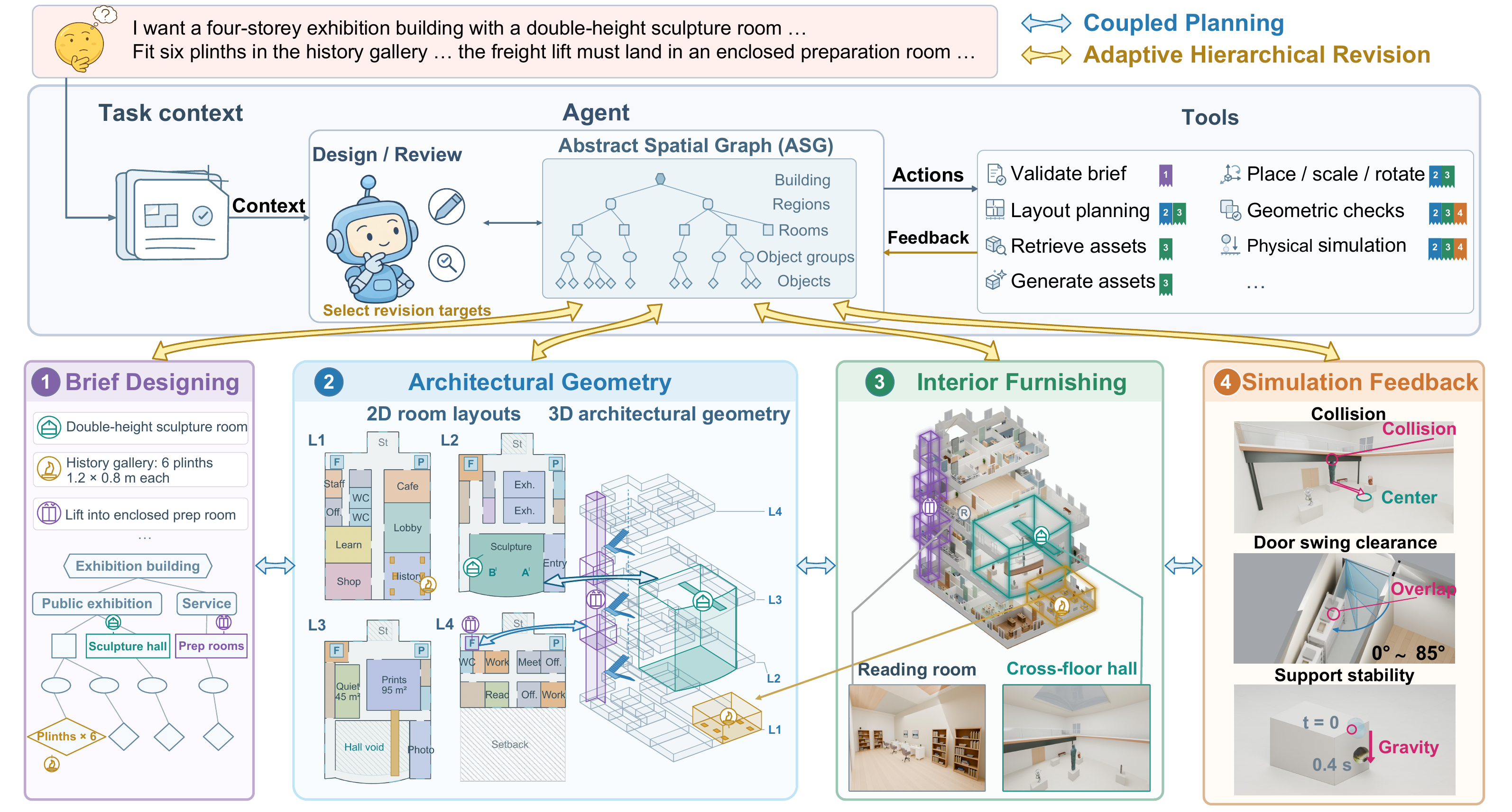}
    \caption{\textbf{The CoReGen framework.} The ASG links requirements, architectural decisions, and generated interiors. Coupled planning (blue) coordinates local layouts with shared 3D geometry. Adaptive hierarchical revision (gold) uses geometric and physical feedback to select edits and update dependent tasks. The diagram illustrates a variant of the exhibition brief with six plinths in the history gallery.}
    \label{fig:framework}
\end{figure*}

Given a natural language brief, we generate a physically interactive building through design tasks grounded in a shared Abstract Spatial Graph (ASG).
Figure~\ref{fig:framework} shows how we coordinate the agents and construction tools (Sec.~\ref{sec:formulation}).
We use coupled planning to capture reciprocal constraints between 3D architectural geometry and local layouts (Sec.~\ref{sec:planning}). When a constraint is violated, adaptive hierarchical revision identifies the responsible design decisions and updates the affected parts of the scene (Sec.~\ref{sec:coordination}).

\subsection{CoReGen Agentic Framework}
\label{sec:formulation}
\label{sec:realization}

\paragraph{ASG and agent context.}
The scene includes architectural geometry, furnished interiors, and the collision models, joints, and physical properties required for simulation.
We denote the shared scene state by $\mathcal G$. It links the ASG to the current geometry, objects, requirements, and validation results.
Architectural nodes represent regions, rooms, and shared spaces or components.
Containment links define the spatial hierarchy, while interface references and recorded construction dependencies connect decisions across branches and floors.
Furnishing groups and object instances are linked to their host rooms and support surfaces, grounding interior generation and physical feedback in the same representation.

Each design task $t$ specifies the spatial entities it concerns and the attributes or relations it may change.
The controller assembles a \emph{task-specific context} $\mathcal C_t$ from $\mathcal G$, containing the task requirements, relevant entities and relations, current geometry and asset properties, permitted edits, and previous feedback.
Context assembly follows ASG relations and construction dependencies across rooms and floors.
Within $\mathcal C_t$, $\mathbf{d}_t$ denotes local design variables and $\mathbf{p}_t$ the spatial parameters held fixed during the current local solve.
The local problem is to find $\mathbf{d}_t\in\mathcal D_t(\mathbf{p}_t)$, where $\mathcal D_t(\mathbf p_t)$ contains designs satisfying the task's spatial and interaction requirements under those spatial parameters.
Semantic and aesthetic preferences guide the proposals.
Only the task responsible for an architectural or asset attribute can change its value in $\mathbf p_t$. The original requirements remain fixed.

\paragraph{Agentic coordination.}
Design and review are task-specific roles operating on $\mathcal C_t$.
The design agent selects spatial groupings, shared geometric configurations, and the specific entity attributes and relations to revise.
Construction tools implement the proposed changes, while review assesses functionality and adherence to the brief alongside geometric and physical checks.
The controller records the resulting scene changes and updates the contexts of tasks whose inputs are affected.
This allows the agent to revise both the spatial decomposition and the architectural conditions of the geometric problems.

\paragraph{Generation and retrieval for interactive interiors.}
The host-room geometry supplied through $\mathcal C_t$ conditions a visual furnishing proposal~\cite{li2026homeworld}, from which objects are reconstructed and placed.
Functional review identifies required actions, and suitable articulated assets are retrieved with their native dimensions and joints.
When retrieval provides no suitable asset, supported articulations are constructed on generated geometry.
Placement is then refined against the realized asset geometry, support relationships, and motion ranges.
The resulting object records retain their host and support references.
If a cabinet door cannot open fully, for example, the agent may need to move a nearby object, revise the room, or request a change to the enclosing structure.
Section~\ref{sec:supp_assets} details asset acquisition, alignment, and physical validation.

\subsection{Coupled Planning}
\label{sec:planning}

\paragraph{From 3D architecture to local layout domains.}
Architectural geometry referenced by the ASG determines where rooms can be allocated and how they connect.
We use planar domains for local allocation~\cite{che2026mansion}, while retaining their dependence on the current 3D design.
For each floor $f$ intersecting the region assigned to allocation task $t$, the available domain is
\begin{equation}
\Omega_{t,f}(\mathbf{p}_t)
=F_{t,f}(\mathbf{p}_t)\setminus R_{t,f}(\mathbf{p}_t),
\label{eq:coregen-domain}
\end{equation}
where $F_{t,f}$ is the footprint of the enclosing region identified in the ASG, and $R_{t,f}$ is the union of reservations imposed by the referenced spaces and components on floor $f$.
These domains follow curved boundaries and exclude reserved voids. We evaluate elevations, room heights, support, and clearance in 3D.
In Fig.~\ref{fig:framework}, the sculpture hall is represented by one spatial entity whose continuous volume and floor relations induce an upper-level void.
The same shared geometry thus induces different layout conditions across the floors it spans.
Editing that entity's boundary or height changes the domains of dependent tasks, whose contexts we update before reconsidering their layouts.

\paragraph{From local layouts to a shared 3D configuration.}
Local capacity, access, and connection requirements also constrain the architecture.
For a shared architectural node $n$ in $\mathcal G$, let $\boldsymbol{\theta}_n$ denote its geometric configuration parameters, including shape, elevations, and interfaces.
Let $\mathcal T_n$ index the layout tasks whose spatial parameters depend on this shared configuration.
A task authorized to revise selected attributes of that node instead includes them in its editable design.
For a proposed local design $\mathbf{d}_t$, let $\Theta_{n,t}(\mathbf{d}_t)$ be the set of configurations of $n$ compatible with task $t$'s spatial and interface requirements, with the other spatial parameters fixed.
A consistent shared configuration satisfies
\begin{equation}
\boldsymbol{\theta}_n
\in\bigcap_{t\in\mathcal T_n}\Theta_{n,t}(\mathbf{d}_t).
\label{eq:coregen-shared}
\end{equation}
The intersection requires one shared configuration that is compatible with all dependent layouts.
Individually feasible layouts can otherwise demand incompatible positions, heights, or access interfaces.
For example, the preparation-room tasks on different floors reference the same freight-lift node and its required landing interfaces.
Its shaft and landing configuration constrains their allocation, while each room's enclosure and access requirements restrict that same node's configuration in return.

\paragraph{Coordinated proposal and validation.}
The design agent proposes geometric attributes and spatial relations in $\mathcal G$. Numerical tools derive the local domains and construct candidate layouts.
The resulting layouts expose capacity and interface constraints, which are checked against that same shared proposal.
When a constraint fails, the agent proposes a local or architectural revision (Sec.~\ref{sec:coordination}), and we update the domains of the dependent tasks.
We apply Eq.~\eqref{eq:coregen-shared} by testing candidate configurations against the dependent layouts (Algorithm~\ref{alg:coupled}).
This reciprocal process keeps cross-floor spaces, room allocations, and shared components coordinated as the building becomes geometrically and functionally detailed.

\begingroup\unboldmath

\begin{figure*}[t]
  \centering
  \includegraphics[width=\textwidth]{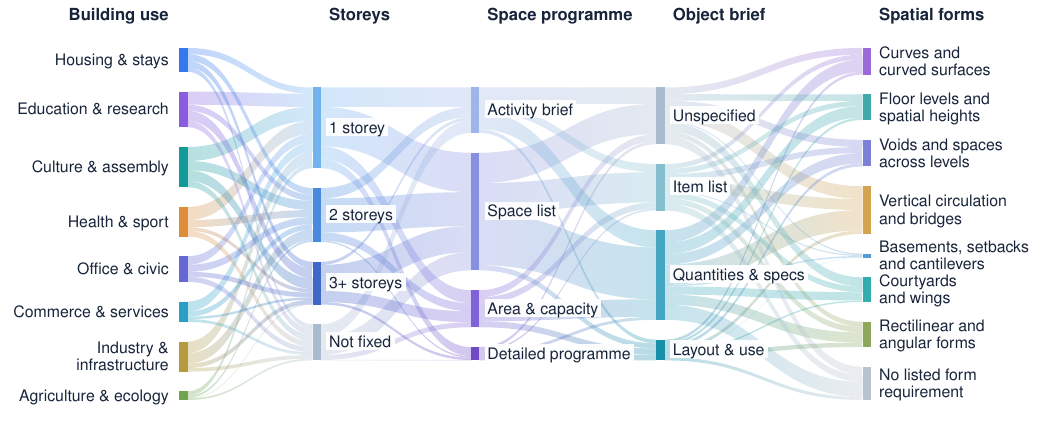}
  \caption{\textbf{Coverage of CoReWorld's 1,024 building briefs.}
  Ribbons show associations between adjacent columns. Each brief contributes one unit per column, divided among its use or form labels. Spatial forms include requirements and preferences.}
  \label{fig:dataset}
\end{figure*}

\endgroup

\subsection{Adaptive Hierarchical Revision}
\label{sec:coordination}

\paragraph{Adapting the spatial decomposition.}
The ASG containment hierarchy is itself a design choice.
The agent decides whether a region should contain rooms directly or first be subdivided to coordinate functions, circulation, privacy, or shared architectural features.
These choices introduce or revise child nodes and containment relations.
The controller expands the spatial hierarchy one level at a time and assembles contexts for the resulting tasks, establishing neighboring regions before their detailed layouts.
The depth and spatial extent of a task therefore follow the design requirements.
Revising a parent can change its child structure and the spatial conditions inherited by dependent tasks, while preserving the original design obligations.

\paragraph{Selecting revision targets in the ASG.}
A failed check identifies the violated requirement and the architectural entities or objects involved.
Using this feedback and $\mathcal C_t$, the agent selects the attributes and relations to revise.
The controller identifies the design task responsible for these changes and determines the spatial scope over which they must be coordinated.
When selected targets span several regions, their common enclosing region provides the coordination scope. Read-only attributes remain outside the edit set.
For a sculpture--bridge collision, the agent may select only the sculpture's placement fields, leaving the bridge node as read-only context.
If the selected revision instead changes the bridge configuration or enclosing room, the responsible architectural task is reopened and dependent tasks receive updated spatial conditions.
This feedback identifies the relevant entities without fixing the revision level or edit extent.
An unsuccessful bounded search alone does not establish local infeasibility.

\paragraph{Nested revision and selective continuation.}
We retain the original requirement while revising a prerequisite design (Algorithm~\ref{alg:coregen}).
The change set $\Delta$ identifies modified entities, attributes, and relations in the ASG and its associated scene data.
The controller follows the recorded input dependencies of these changes to identify affected design tasks, realizations, and checks, then updates their contexts before resuming generation.
Results with verified unchanged dependencies are reused, including already valid scene content and checks.
A changed bridge or lift node can therefore update tasks on several floors or branches, beyond its containment descendants.
The original task is resolved only when the updated scene satisfies its requirement and passes the checks for affected designs and interfaces.

Geometric checks, articulated-motion tests, and gravity-based settling supply complementary feedback on collision, clearance, and support.
Their entity references ground the feedback in $\mathcal G$, so the affected architecture and interiors are realized and checked again through the same revision process.
This closes the loop from object use back to building design while retaining unaffected generated content.
The system returns the current scene and unresolved requirements when no permitted revision is selected or the budget is exhausted.
Sections~\ref{sec:supp_state}--\ref{sec:supp_assets} detail agent coordination, coupled planning, nested revision, and physical realization.

\endgroup

\section{The Proposed CoReWorld Dataset}
\label{sec:dataset}

We curate \textbf{CoReWorld}, a dataset pairing 1,024 bilingual design briefs with scenes generated by CoReGen. The briefs span 16 building uses and 132 subtypes.
We formulate each brief as a single building program whose architectural form, room organization, and object use must be considered together.

We design the collection to complement the room- and house-level prompts used by SceneSmith~\cite{pfaff2026scenesmith}, the text--layout pairs in Text2Villa~\cite{tang2026text2villa}, and the multi-floor environments in MansionWorld~\cite{che2026mansion}.
We emphasize requirements that connect cross-floor volumes, varying heights, and curved geometry with circulation, operating conditions, and interior use.
For example, the upper and lower entrances, stepped seating, wheelchair places, and equipment route of a lecture hall must fit the same spatial design.

We summarize the corpus along five dimensions in Fig.~\ref{fig:dataset}.
Among the briefs, 226 specify cross-floor spaces and 215 specify curves or curved surfaces, with 68 describing both.
The briefs range from open descriptions to detailed spatial and furnishing specifications.
We retain English and Chinese text with annotations linked to supporting passages, including requirement strength.
The dataset contains approximately 1,000 interactive buildings with 12,000 rooms and one million placed objects.
Object counts refer to placed instances, including separately modeled small items, rather than unique asset models.
Data fields, coverage statistics, and counting rules appear in Sec.~\ref{sec:supp_dataset}.

\begin{table*}[t]
\centering
\caption{\textbf{Generation quality across scene scales (\%).} We report each budget separately. Scores include missing-output penalties and, for partially observed baselines, statistical imputation as described in Sec.~\ref{sec:supp-metric-aggregation}.}
\label{tab:main-results}
\footnotesize
\setlength{\tabcolsep}{2.5pt}
\renewcommand{\arraystretch}{1.18}
\begin{tabular*}{\textwidth}{@{\extracolsep{\fill}}clc*{7}{r}@{}}
\toprule
& & & \multicolumn{3}{c}{\textbf{Scene Requirements}} & \multicolumn{4}{c}{\textbf{Object Placement}$^{*}$}\\
\cmidrule(lr){4-6}\cmidrule(l){7-10}
Scope & Method & Budget (h) & SCR$\uparrow$ & RPS$\uparrow$ & 3DReq$\uparrow$ & CNT$\uparrow$ & COL$\downarrow$ & OOB$\downarrow$ & ACC$\uparrow$\\
\midrule
\multirow[c]{4}{*}{\makecell[c]{Single\\Room}} & DirectLayout~\cite{ran2025directlayout} & 3 & n/a & n/a & n/a & 55.1 & 28.7 & 33.8 & 71.6 \\
 & \multirow[c]{2}{*}{SceneCode~\cite{wang2026scenecode}} & 3 & n/a & n/a & n/a & 28.6 & 64.8 & 70.1 & 31.5 \\
 &  & 10 & n/a & n/a & n/a & 58.4 & 34.3 & 40.7 & 59.6 \\
 & SceneMosaic~\cite{ran2026scenemosaic} & 3 & n/a & n/a & n/a & 49.1 & -- & 48.9 & -- \\
\midrule
\multirow[c]{3}{*}{\makecell[c]{Single\\Floor}} & Holodeck$^\dagger$~\cite{yang2024holodeck} & 3 & 0.0 & 68.2 & 58.9 & 74.9 & 26.3 & 22.2 & 72.3 \\
 & \multirow[c]{2}{*}{SceneSmith$^\dagger$~\cite{pfaff2026scenesmith}} & 3 & 0.0 & 57.7 & 39.4 & 43.5 & 52.0 & 50.9 & 43.4 \\
 &  & 10 & 0.0 & 57.7 & 40.2 & 47.3 & 49.7 & 47.9 & 46.0 \\
\midrule
\multirow[c]{3}{*}{\makecell[c]{Multi\\Floor}} & MANSION~\cite{che2026mansion} & 3 & 0.0 & 62.7 & 33.3 & 53.2 & 36.0 & 32.9 & 56.1 \\
 & Codex~\cite{openai2026codex} & 3 & 37.5 & 57.1 & 68.0 & 79.2 & 13.7 & 10.9 & 85.3 \\
 & \textbf{CoReGen (ours)} & \textbf{3} & \textbf{84.4} & \textbf{88.2} & \textbf{89.3} & \textbf{92.1} & \textbf{1.0} & \textbf{1.1} & \textbf{99.3} \\
\bottomrule
\end{tabular*}
\par\smallskip
\begin{minipage}{\textwidth}\footnotesize
SCR uses 32 applicable briefs. Other metrics use 100 requests. $^{*}$Object metrics follow SceneEval~\cite{tam2026sceneeval} with missing-output penalties. $\dagger$ denotes a multi-floor wrapper. We use n/a for metrics outside the method's scope and a dash when the scale in meters is unavailable.
\end{minipage}
\end{table*}

\section{Experiments}
\label{sec:experiments}

We evaluate whether our coordinated treatment of architecture and furnishing can satisfy complex building descriptions while preserving interior placement quality.
We then examine human preferences, generation cost, and robot interaction.

\subsection{Evaluation Setup}
\label{sec:eval-setup}
We use a common development benchmark of 100 descriptions from CoReWorld, SceneSmith~\cite{pfaff2026scenesmith}, and Text2BIM~\cite{du2026text2bim}, spanning room, floor, and building scales.
We compare DirectLayout~\cite{ran2025directlayout}, SceneCode~\cite{wang2026scenecode}, SceneMosaic~\cite{ran2026scenemosaic}, Holodeck~\cite{yang2024holodeck}, SceneSmith~\cite{pfaff2026scenesmith}, MANSION~\cite{che2026mansion}, and the autonomous coding agent Codex~\cite{openai2026codex}.
To account for their different generation scopes, we evaluate room-only methods on a predetermined target space shared with CoReGen and assess whole-building requirements against the complete description.
For multi-floor cases, we use per-floor generation and assembly wrappers for Holodeck and SceneSmith, marked with $\dagger$, and include their costs.
We retain each method's generated geometry and object arrangements during evaluation.

We report a 3\,h generation allowance, with additional 10\,h results for SceneCode and SceneSmith.
We accept usable saved intermediate outputs and retain an earlier usable result when a larger allowance does not produce a later qualified output.
Section~\ref{sec:supp-evaluation} describes the protocol, and Sec.~\ref{supp:complete_prompts} lists the 100 prompts and the instructions for room-only generation.

\subsection{Generation Quality}
\label{sec:whole-building-eval}
\paragraph{Metrics.}
We evaluate scene requirements and object placement in Table~\ref{tab:main-results}.
Structural completion rate (SCR) measures joint satisfaction of the applicable curved-geometry, cross-floor, and varying-height requirements in 32 architectural briefs.
We use RPS for room-program satisfaction and 3DReq for geometric and spatial-relation requirements.
For matched target spaces, we adapt SceneEval's object-count satisfaction (CNT), collision rate (COL), out-of-bounds rate (OOB), and accessibility (ACC)~\cite{tam2026sceneeval}.
Except for SCR, we average over 100 requests. A missing output at the required scale receives zero satisfaction or accessibility and the maximum error for COL and OOB. Where a saved output could be evaluated only in part, we estimated scores using the observed constraints and other cases from the same method (Secs.~\ref{sec:supp-metric-aggregation}--\ref{sec:supp-static-quality}).

\paragraph{Architectural requirements.}
CoReGen meets the specified structural requirements in 27 of the 32 applicable cases.
Compared with Codex's 12 completions, we increase SCR from 37.5\% to 84.4\%.
We also obtain 88.2\% RPS and 89.3\% 3DReq, exceeding the strongest baseline scores by 20.0 and 21.3 percentage points.
These comparisons evaluate the complete system, including the interaction between coupled planning and adaptive hierarchical revision.

\begin{figure*}[tb]
\centering
\includegraphics[width=.94\textwidth]{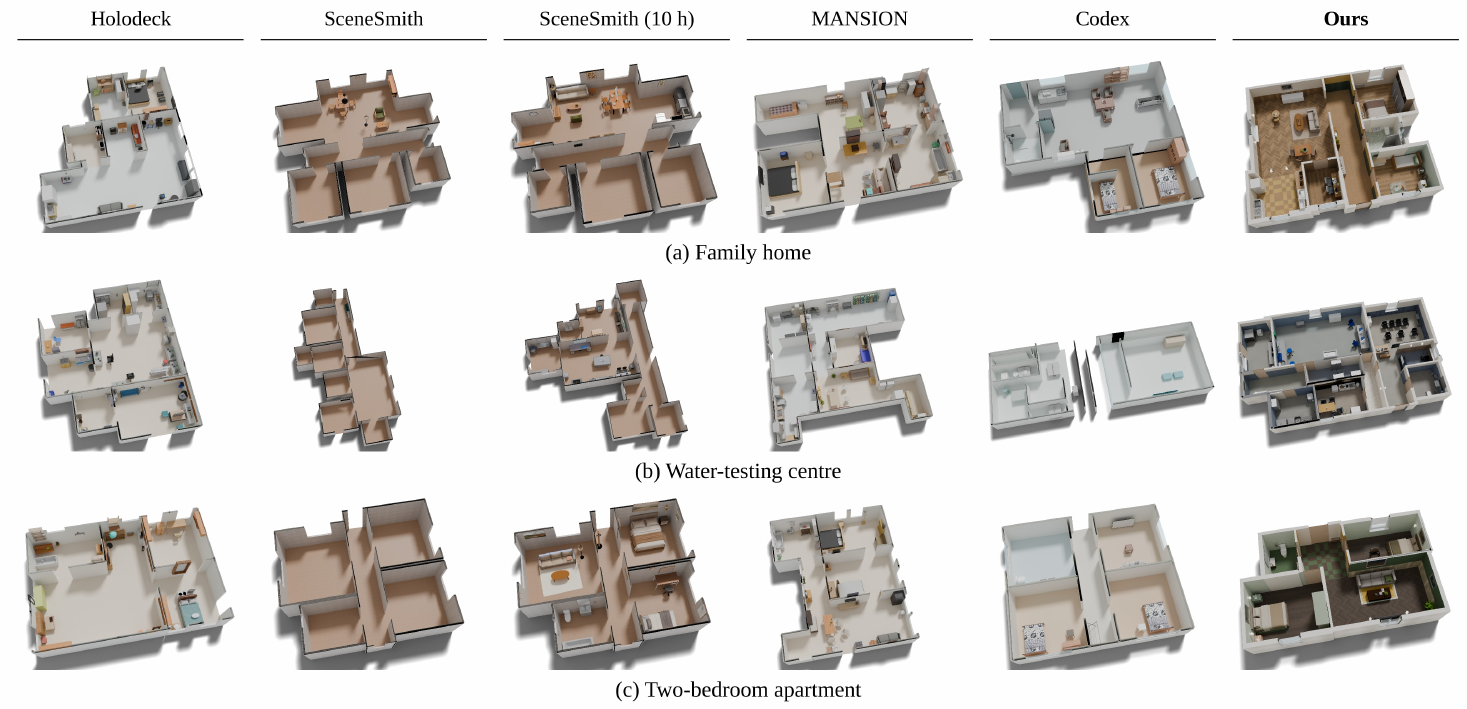}
\caption{\textbf{Architectural layout and furnishing.} Selected outputs span residential and service settings, retaining the generated geometry of each method.}
\label{fig:building-comparison}
\end{figure*}

\begin{figure*}[tb]
\centering
\includegraphics[width=\textwidth]{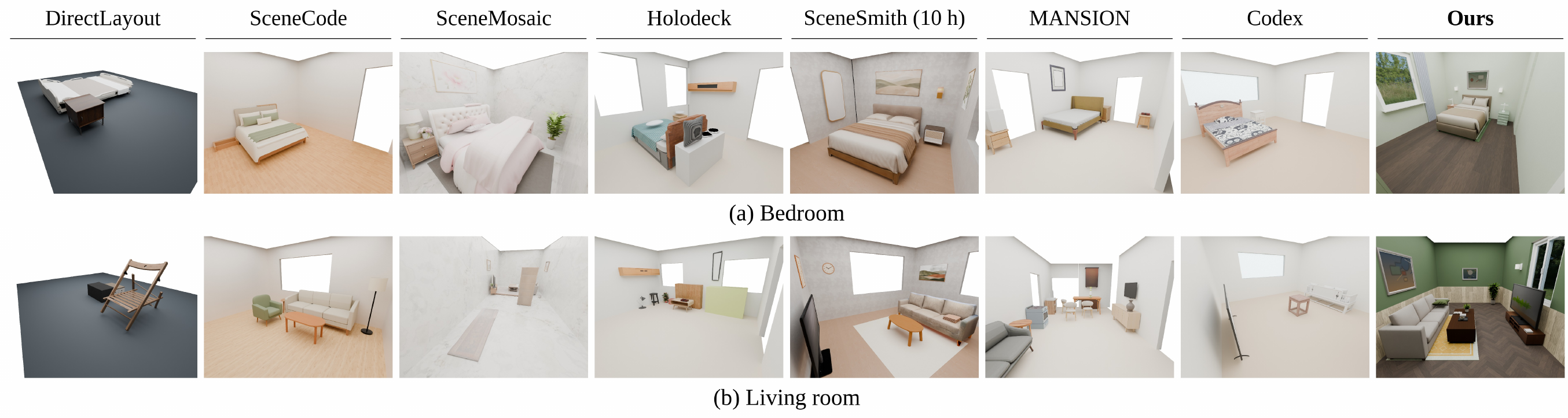}
\caption{\textbf{Interior generation.} Comparison of object arrangements and appearance for bedroom and living-room outputs.}
\label{fig:interior-comparison}
\end{figure*}

\paragraph{Interior arrangement.}
We next examine whether this architectural flexibility preserves the quality of the generated interiors.
In matched target spaces, we achieve 92.1\% CNT and 99.3\% ACC, compared with 79.2\% and 85.3\% for the strongest baseline.
We reduce COL and OOB to 1.0\% and 1.1\%, below the best baseline values of 13.7\% and 10.9\%, and retain the advantage over the 10\,h configurations of SceneCode and SceneSmith.
These scores describe object arrangements within the designated target spaces.
We complement the scores with building and matched-room views in Figs.~\ref{fig:building-comparison} and~\ref{fig:interior-comparison}, showing spatial organization, furnishing coverage, and interior detail.

\begin{table}[tb]
\centering
\caption{\textbf{Human preference shares (\%).} Overall is a separate judgment of holistic quality.}
\label{tab:user-study}
\footnotesize
\setlength{\tabcolsep}{2.5pt}
\renewcommand{\arraystretch}{1.12}
\begin{tabular*}{\columnwidth}{@{\extracolsep{\fill}}lrrrr@{}}
\toprule
Method & Real.$\uparrow$ & Req.$\uparrow$ & Aesth.$\uparrow$ & Overall$\uparrow$\\
\midrule
Holodeck~\cite{yang2024holodeck} & 4.0 & 1.0 & 0.0 & 0.0 \\
SceneSmith~\cite{pfaff2026scenesmith} & 2.0 & 2.0 & 2.0 & 3.0 \\
MANSION~\cite{che2026mansion} & 4.0 & 2.0 & 3.0 & 3.0 \\
Codex~\cite{openai2026codex} & 15.0 & 8.0 & 7.0 & 11.0 \\
\textbf{CoReGen (ours)} & \textbf{75.0} & \textbf{87.0} & \textbf{88.0} & \textbf{83.0} \\
\bottomrule
\end{tabular*}
\end{table}

\paragraph{Effect of the generation budget.}
Across all 100 requests, SceneCode and SceneSmith improve on all four object metrics at 10\,h. CNT rises from 28.6\% to 58.4\% for SceneCode and from 43.5\% to 47.3\% for SceneSmith. SceneSmith's RPS stays at 57.7\%. Its later outputs preserve the room layouts, and we retain earlier layouts when no later one qualifies (Sec.~\ref{sec:supp-metric-aggregation}).

\paragraph{Human evaluation.}
\label{sec:user-study}
To assess whether the geometric improvements also produce convincing environments, we compare five methods on all 100 cases. Participants judge realism, requirement satisfaction, aesthetic quality, and overall quality separately.
Overall is an independent judgment.
Our scenes receive an overall preference share of 83\%, compared with 11\% for Codex, and also lead in realism (75\%), requirement satisfaction (87\%), and aesthetic quality (88\%) (Table~\ref{tab:user-study}).
The largest margins occur in requirement satisfaction and aesthetics. Since missing outputs cannot receive votes, these results also reflect how often each method produces a scene. Section~\ref{sec:supp-human-protocol} describes the preference protocol.

\begin{table}[t]
\centering
\caption{\textbf{Generation time and token usage.} We normalize full-pipeline costs by the numbers of rooms and placed objects.}
\label{tab:efficiency}
\footnotesize
\setlength{\tabcolsep}{1.8pt}
\renewcommand{\arraystretch}{1.10}
\begin{tabular*}{\columnwidth}{@{\extracolsep{\fill}}lcrrr@{}}
\toprule
Method & Budget~(h) & Time$\downarrow$ & Input~(k)$\downarrow$ & Output$\downarrow$\\
\midrule
\multicolumn{5}{c}{\textit{Per room (time: min)}}\\
\addlinespace[2pt]
Holodeck$^\dagger$~\cite{yang2024holodeck} & 3 & 6.09 & 20 & 5,355 \\
\multirow{2}{*}{SceneSmith$^\dagger$~\cite{pfaff2026scenesmith}} & 3 & 13.28 & 1,566 & 15,242 \\
 & 10 & 26.24 & 2,768 & 25,631 \\
MANSION~\cite{che2026mansion} & 3 & 3.10 & 30 & 6,923 \\
Codex~\cite{openai2026codex} & 3 & 0.84 & 115 & 1,178 \\
\midrule
\textbf{CoReGen (ours)} & 3 & 0.91 & 143 & 1,552 \\
\midrule
\multicolumn{5}{c}{\textit{Per object (time: s)}}\\
\addlinespace[2pt]
Holodeck$^\dagger$~\cite{yang2024holodeck} & 3 & 12.24 & 1 & 179 \\
\multirow{2}{*}{SceneSmith$^\dagger$~\cite{pfaff2026scenesmith}} & 3 & 278.24 & 547 & 5,323 \\
 & 10 & 382.16 & 672 & 6,223 \\
MANSION~\cite{che2026mansion} & 3 & 9.90 & 2 & 368 \\
Codex~\cite{openai2026codex} & 3 & 11.93 & 27 & 278 \\
\midrule
\textbf{CoReGen (ours)} & 3 & 1.07 & 3 & 31 \\
\bottomrule
\end{tabular*}
\par\smallskip
\begin{minipage}{\columnwidth}\footnotesize
Input is in thousands of tokens and output in individual tokens. Both are rounded. $\dagger$ denotes a multi-floor wrapper. SceneSmith's rows use different cohorts (Sec.~\ref{sec:supp-efficiency-normalization}).
\end{minipage}
\end{table}

\raggedbottom
\subsection{Generation Efficiency}
\label{sec:efficiency}
To assess the cost of these quality gains, we normalize full-pipeline time and token usage by realized rooms and object instances. We exclude room-only methods from this comparison (Table~\ref{tab:efficiency}).
CoReGen takes 1.07\,s per object, the lowest time among the evaluated building-scale generators. This is approximately 91\% less than the 11.93\,s required by Codex.
We also use approximately 90\% fewer input and output tokens per object than Codex, while generation time per room remains close (0.91 versus 0.84\,min).
This difference between the two normalizations reflects the number of objects placed per room. Section~\ref{sec:supp-efficiency-normalization} provides the accounting rules and output denominators.

\subsection{Downstream Embodied Tasks}
\label{sec:simulation-interaction}
\begin{figure}[t]
\centering
\includegraphics[width=\linewidth]{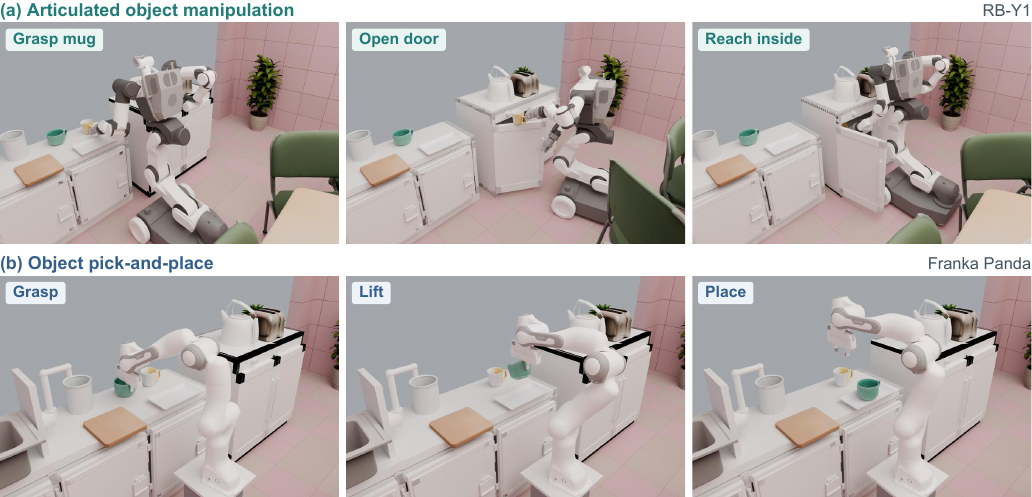}
\caption{\textbf{Embodied interaction in a generated scene.} Selected states from the two MuJoCo demonstrations, with successive states shown from left to right.}
\label{fig:robot-demos}
\end{figure}

To connect scene quality with functional use, we demonstrate articulated-object manipulation and object pick-and-place in MuJoCo, using control scripts generated by GPT.
We use \mbox{RB-Y1} to open a refrigerator and place a mug inside, testing the door's motion range and access to the storage compartment.
With a Franka Panda arm, we transfer a mug from a counter to a tray, testing grasp and placement locations among surrounding furnishings.
Figure~\ref{fig:robot-demos} shows both tasks (Videos~4 and~5). Section~\ref{sec:supp-embodied-protocol} presents two additional executions in a different building.

\newpage
\subsection{Limitations and Failure Cases}
\label{sec:limitations}
We still encounter unstable generation when complex cross-floor structures and multiple curved surfaces must be designed together, and our control over free-form geometry and overall building form remains limited.
Such coupled constraints can remain unresolved after repeated revisions.
We also synthesize object geometry individually and coordinate the resulting assets through placement and revision.
Extending this process hierarchically from object groups to entire rooms could improve consistency among assets while reducing repeated generation and adjustment.
Finally, we currently support rigid and articulated objects but not deformable objects, limiting downstream tasks involving fabrics and other soft materials. Section~\ref{sec:supp_analysis} analyzes failure cases and presents additional visualizations.

\section{Conclusion}
\label{sec:conclusion}
We present CoReGen, a language-driven agentic framework for generating physically interactive buildings with complex 3D architecture.
We develop coupled planning to coordinate 2D room layouts and 3D structures, and adaptive hierarchical revision to resolve geometric and physical conflicts while reusing unaffected content.
On our benchmark, CoReGen achieves the best reported scores for architectural layout and object placement and receives 83\% of overall human preferences. Compared with Codex, it reduces both time and token use per object by approximately 90\%.
We also introduce CoReWorld to support research on scene generation and embodied interaction.

\section*{LLM Usage Statement}
We used OpenAI GPT models and Codex to assist with literature search, reference organization, manuscript preparation, and code for implementation, evaluation, rendering, and visualization.
We also used GPT-generated scripts to control the robots in the MuJoCo demonstrations.
The authors take responsibility for the content of this work.

\clearpage
\flushbottom
\pdfbookmark[1]{References}{references}
\begingroup
\small
\setlength{\bibsep}{1pt plus .3pt minus .2pt}
\bibliographystyle{coregen}
\bibliography{references}
\endgroup

\clearpage
\startsupplement
\begingroup
\boldmath
\section{Method Details}
\label{sec:supp_method}
We implement coupled planning and adaptive hierarchical revision as a single process. Planning records how local layouts depend on shared geometry. When construction or simulation reveals a conflict, the agent uses these dependencies to revisit the responsible decisions and resume the affected tasks.

\subsection{Scene Representation and Agent Coordination}
\label{sec:supp_state}

We use one shared scene state throughout architectural design, furnishing, and revision. The Abstract Spatial Graph (ASG) stores spatial entities and their relationships, while linked records retain geometric realizations, object assets, requirements, and validation results. A room, its realized boundary, and the requirements assigned to it therefore remain identifiable across revisions. We distinguish the requested function from its current realization: changing the position or subdivision of a room does not remove the requirement that the room serves.

\paragraph{Containment and spatial dependencies.}
We use containment to organize the building into regions, rooms, object groups, and object instances. This hierarchy is adaptive: a region may contain rooms, smaller regions, or both, and a space spanning several floors is represented as one spatial entity rather than as independent rooms on each floor. Containment alone does not describe all dependencies. We also retain references to shared components, floor elevations, openings, support surfaces, and other geometric interfaces. A lift can therefore constrain several preparation rooms, and a bridge can affect both circulation on its own level and clearance in the hall below. These references allow us to propagate a change across branches without treating every change as a whole-building revision.

\paragraph{Task-specific context.}
For each generation or revision task, we assemble the current requirements, relevant ASG entities, available geometry, unresolved checks, previous attempts, and permitted edits into the context $\mathcal C_t$. We retain the difference between evidence that the agent may read and variables that it may change. In particular, a room task may need the full geometry of an adjacent lift or bridge while having permission to edit only the room layout. The context also identifies the responsible task for a prerequisite change, so an architectural restriction can be revised through the appropriate owner rather than silently overwritten during furnishing.

\paragraph{Design, review, and execution.}
We implement design and review as task-dependent LLM roles operating on this shared state. The design role proposes spatial organization, layout alternatives, and bounded edits; the review role assesses their consistency with the brief and the intended activities. Numerical tools resolve dimensions and poses and return geometric or physical evidence. The controller checks edit permissions, commits valid changes, records their dependencies, and schedules the tasks affected by the new state. The same model can perform either role with the corresponding task context. This arrangement lets the agents reason about architectural intent while keeping coordinates, validity checks, and accepted scene state explicit.

\paragraph{The unit of coordination.}
We distinguish a spatial entity from the task that is currently allowed to modify it. A task identifies its responsible design level, scope roots, focus entities, pending requirements, and the scene revision on which its context is based. Its edit contract constrains the fields and operations the design role may propose. The same lift node can consequently be read by several room tasks without becoming independently editable in each task. When a proposed correction needs a different edit contract, we dispatch it to the responsible task while retaining the blocked requirement. This separates architectural reasoning from unrestricted mutation of the shared state.

\paragraph{Inputs, proposals, and committed results.}
The agent receives a context assembled from the current scene; its response proposes a design program or an assessment under the active response schema. Numerical tools return a realization and diagnostics tied to that context. We accept the result only within the permitted scope and retain the actual state changes and dependencies for continuation. Thus, an agent-selected target, a successfully executed tool, and a satisfied requirement are distinct records. Their identities connect the semantic decision to the geometry and checks used to assess it.

\begin{table}[t]
\centering\small
\caption{Information retained for generation and revision. Reading an entity does not grant permission to modify it.}
\label{tab:supp_context}
\begin{tabularx}{\columnwidth}{@{}lX@{}}
\toprule
Information & Purpose \\
\midrule
Requirements & User constraints, functional objectives, and revisable design assumptions. \\
ASG context & Relevant entities, containment, shared components, and interfaces. \\
Realizations & Current room boundaries, elevations, geometry, assets, and poses. \\
Editable targets & Entity or relation identities and the attributes that may change. \\
Feedback & Failed predicates, involved entities, measured conflicts, and review findings. \\
Dependencies & Inputs to completed tasks and checks, including shared resources. \\
History & Previous proposals, actual changes, unresolved issues, and resource use. \\
\bottomrule
\end{tabularx}
\end{table}

\paragraph{Persistent state.}
We retain checkpoints and validation records together with the scene state on which they depend. A check performed before a geometry change is not reused as evidence for the changed geometry. Similarly, an interrupted or failed acquisition does not create a valid object instance. We preserve unresolved requirements and cumulative resource use across nested revisions and resumptions, allowing the system to return a useful partial scene without presenting it as a fully validated result.

\paragraph{Context and response templates.}
We construct prompts from typed current state instead of passing a complete building transcript to every call. The following shortened template preserves the field names of the implementation; bracketed values describe their contents and are not literal prompts or generated outputs. The active stage adds its own authoring instructions and response schema.

{\footnotesize
\begin{verbatim}
{
  "task": {
    "id": "<task identity>",
    "ownership_layer": "<responsible layer>",
    "scope_root_ids": ["<ASG scope roots>"],
    "focus_ids": ["<entities to consider>"],
    "obligation_ids": ["<requirements>"],
    "dependency_revision": "<scene version>",
    "phase": "<stage-specific phase>",
    "body_path": "<permitted source region>"
  },
  "layout_listing": "<relevant ASG state>",
  "semantic_overlays": ["<brief and uses>"],
  "realizations": ["<geometry and assets>"],
  "obligations": ["<unresolved obligations>"],
  "frozen_interfaces": ["<fixed interfaces>"],
  "diagnostics": ["<current failures>"],
  "quality_signals": ["<review evidence>"],
  "acceptance_preview": ["<visible checks>"],
  "memory_page": "<relevant prior attempts>",
  "type_signatures": "<permitted types>",
  "language_reference": "<editing grammar>",
  "context_digest": "<context identity>"
}
\end{verbatim}
}

For revision, the context additionally provides an editable-dependency projection. It names the editable targets and their allowed attribute paths, the predicates they may affect, read-only dependencies, ASG relation edges, and whether the visible dependency closure is complete. The following schema illustration omits values and optional fields for readability:

{\footnotesize
\begin{verbatim}
{
  "edit_targets": [{
    "target_id": "<ASG entity>",
    "target_kind": "<entity type>",
    "editable_paths": ["<allowed attributes>"],
    "declaration_regions": ["<allowed regions>"],
    "amendment_regions": ["<allowed regions>"],
    "removable": "<boolean>"
  }],
  "predicates": [{
    "predicate_id": "<predicate identity>",
    "code": "<check code>",
    "rule_id": "<rule identity>",
    "subject_ids": ["<involved entities>"],
    "failure_predicate": "<failed condition>"
  }],
  "read_dependencies": [{
    "id": "<read-only entity>",
    "kind": "<entity type>",
    "role": "<dependency or fixed interface>"
  }],
  "edges": ["<containment and ASG links>"],
  "closure": {
    "complete": "<boolean>",
    "readable_id_count": "<integer>",
    "omitted_external_stubs": ["<identities>"]
  }
}
\end{verbatim}
}

The authoring instructions distinguish design proposals from validation. For example, the implementation instructs the model to ``Preserve user-origin Brief requirements, accepted identities, and frozen interfaces'' and to ``Follow the active operation's response schema.'' Read-only review returns an assessment; an authorized design call returns a bounded spatial design program. A review decision therefore cannot directly promote a stage or replace geometric validation.

\paragraph{Tool results and routed feedback.}
The numerical solver interface takes the current ASG and a scope containing the responsible layer, root and focus identities, scene revision, and applicable geometry or checkpoint bindings. It returns a \texttt{SolverDelta} with \texttt{backend}, \texttt{base\_revision}, \texttt{node\_solutions}, \texttt{relation\_solutions}, \texttt{diagnostics}, \texttt{metrics}, and \texttt{quality\_signals}. The controller verifies that the proposed realization and its supporting evidence correspond to the current task and scene version before accepting them.

Each diagnostic identifies its \texttt{code}, \texttt{rule\_id}, severity, responsible entities, contextual entities, expected and actual values, and a geometric witness where available. It also specifies the editable attributes, required postconditions, and any dependency request. An upstream request names its source and target layers, failed predicate, involved ASG entities and datums, requested capability, and constraints to preserve. The retry class distinguishes an upstream replan, wider scope on the same layer, and missing downstream completion. Thus the feedback contains both the reason for failure and the information needed to dispatch a permissible revision.

The controller derives actual changes after committing the result and computes the affected dependency closure. It records the impacted artifacts and solve units, reusable checkpoints, protected references, dependency coverage, and recommended recomputation scope. If coverage is incomplete, it broadens recomputation conservatively. We keep tool success, geometric validity, and completion of the original requirement separate throughout this process.

\subsection{Details of Coupled Planning}
\label{sec:supp_coupling}

We couple 2D room layouts and 3D architectural geometry by making each constrain the other during generation (Algorithm~\ref{alg:coupled}). The agent first proposes the functional organization and shared architectural configuration. Numerical tools derive feasible room domains and evaluate their interfaces. If the local tasks cannot accommodate the shared configuration, their feedback returns to the task that controls the relevant architectural variables. We consequently revise an architectural choice together with the layouts that depend on it, instead of retaining an incompatible 3D envelope and repeatedly rearranging its interior.

\paragraph{From architecture to room domains.}
We derive each local planning domain from its enclosing region and the geometry reserved by shared components. The planar domain $\Omega_{t,f}$ in Eq.~\eqref{eq:coregen-domain} is evaluated for the current floor elevation and architectural state. Voids, curved boundaries, shafts, and stair or bridge reservations can therefore change both its shape and its usable extent. We preserve the associated elevation, height, support, and interface information when solving a planar subproblem; a valid footprint alone is insufficient when a space is unsupported or a bridge intrudes into its required clearance. This representation allows efficient planar layout tools to handle regular local regions while retaining the 3D relationships needed by the building as a whole.

\paragraph{Vertical reservations and headroom.}
For each occupied elevation, we intersect the enclosing region with the current architectural state and subtract the projections of voids, shafts, stairs, bridges, and other reserved components. The resulting planar domain $\Omega_{t,f}$ retains references to the corresponding vertical intervals, support surfaces, and overhead-clearance constraints. A local solver can therefore operate in 2D while its accepted result remains conditioned on the 3D candidate that produced the domain.

\paragraph{From room requirements to shared geometry.}
We test each shared component against the requirements of all participating spaces (Eq.~\eqref{eq:coregen-shared}). A lift location, for example, must permit its landing to connect to an appropriate preparation room on every served floor. We evaluate a shared candidate together with these local layouts. When a child task rejects a candidate, its feedback identifies the current shared choice, the affected spaces, and the failed geometric or functional condition. We then reconsider the implicated choices while retaining unrelated choices whose dependencies remain valid. A bounded search that has not found a layout is recorded as unresolved search; it is not interpreted as proof that no architectural configuration can work.

\paragraph{Feedback tied to a shared candidate.}
We retain one selection state for the shared components involved in the local layout problems. Feedback from a dependent task must refer to the currently selected component candidates before it can affect that state. The numerical coordinator records the attempted combination and the corresponding failed requirement, releases the implicated choices, and holds unrelated or protected choices fixed. When the affected components share a resource or level, the release neighborhood can expand to those coupled choices without discarding protected bindings. Saved partial searches remain associated with their input dependencies, so their continuation is distinct from starting a new architectural proposal. A failed or incomplete visit records an unresolved candidate under its attempted conditions; it does not establish that every layout for the same building brief is infeasible.

\paragraph{Geometric realization and feedback.}
After a layout is obtained, we realize its boundaries, floor surfaces, openings, and connecting components. The layout stage provides spatial identities, contact opportunities, capacity requirements, and route or landing references. The realization stage determines the physical treatment of these interfaces, while geometric tools compute their positions, widths, clipping, support, and clearance. Both stages refer to the same candidate and shared interfaces. A failed opening or clearance check can therefore request a change to the relevant room boundary or shared component rather than being reduced to a furnishing error.

\paragraph{Candidate construction and design decisions.}
The controller continues numerical search when the current candidate family still exposes admissible choices for the failed condition. It releases only implicated choices and preserves protected bindings. A diagnostic that requires a different shared component, room boundary, or architectural family is routed to the design task that owns those variables. Exhausting the current bounded search is recorded as an unresolved candidate rather than as proof that the brief is globally infeasible.

\paragraph{Examples from the pipeline.}
The three requirements highlighted in Fig.~\ref{fig:framework} illustrate how constraints propagate. For the double-height sculpture hall, the hall volume determines an upper-floor void and the neighboring room domains; the bridge and sculpture must also remain compatible in 3D. For the six display plinths in the history gallery, the requested dimensions, arrangement, and circulation space constrain the room layout and can motivate a room-level revision. For the lift and preparation rooms, the landing configuration and the room boundaries are evaluated together across floors. These are not separate postprocessing examples: each is represented by persistent requirements and shared ASG references, and each can trigger the revision procedure in Sec.~\ref{sec:supp_revision}.

\paragraph{Coupled-planning procedure.}
Algorithm~\ref{alg:coupled} expands the shared-candidate and local-layout cycle described in Sec.~\ref{sec:supp_coupling}. It uses Algorithm~\ref{alg:coregen} when resolving the current geometric conflict requires an authorized change to an earlier design decision.

\par\medskip\noindent
\begin{minipage}{\linewidth}
\footnotesize
\algheading{alg:coupled}{Coupled Architectural Planning}
\par\smallskip
\textbf{Input.} shared state $\mathcal G$, planning task $t$,\\
its requirements and permitted architectural variables.\\
\textbf{Output.} a checked candidate or an unresolved task.
\begin{tabbing}
\hspace{1.2em}\=\hspace{1.1em}\=\hspace{1.1em}\=\hspace{1.1em}\=\hspace{1.1em}\=\kill
1\> \textbf{procedure} \textsc{CoupledPlan}($\mathcal G,t$)\\
2\>\> Recover valid partial solutions and shared choices.\\
3\>\> \textbf{while} shared budget remains \textbf{do}\\
4\>\>\> Assemble current requirements, geometry, and feedback.\\
5\>\>\> Obtain an admissible architectural proposal or\\
6\>\>\>\> continue the current numerical candidate search.\\
7\>\>\> Derive local domains $\Omega_{t,f}$ and shared interfaces\\
8\>\>\>\> from this candidate's geometry and elevations.\\
9\>\>\> Solve dependent room layouts under the same\\
10\>\>\>\> shared component choices.\\
11\>\>\> Realize available layouts; check their geometric\\
12\>\>\>\> interfaces and original requirements.\\
13\>\>\> \textbf{if} all required checks pass \textbf{then}\\
14\>\>\>\> Commit the consistent candidate; \textbf{return} checked.\\
15\>\>\> Record the failed candidate and implicated ASG entities.\\
16\>\>\> Select an authorized recovery action.\\
17\>\>\> \textbf{if} continuing numerical search \textbf{then}\\
18\>\>\>\> Release implicated choices and retain protected ones.\\
19\>\>\> \textbf{else if} revising an upstream decision \textbf{then}\\
20\>\>\>\> Request the prerequisite through Algorithm~\ref{alg:coregen}.\\
21\>\>\>\> Rebuild affected domains if resolved.\\
22\>\>\> \textbf{else break}.\\
23\>\> Save partial results and remaining requirements.\\
24\>\> \textbf{return} unresolved.
\end{tabbing}
\noindent An architectural proposal may introduce a different spatial organization or supported geometric configuration through the design agent; numerical tools instantiate and test it. Feedback constrains the attempted candidate, not all possible designs. Within each iteration, candidate layouts and checks refer to the same scene version. After a committed revision, affected contexts are rebuilt; all iterations share the overall budget.
\smallskip\hrule
\end{minipage}
\par\medskip

The recovery action is selected from the diagnostic's editable attributes, required postconditions, and owner task. This separates numerical continuation within one candidate family from a semantic design revision that changes the candidate family itself.

\subsection{Details of Adaptive Hierarchical Revision}
\label{sec:supp_revision}

We adapt revision to the cause of a conflict and the ASG entities that must change. A local collision may be resolved by moving one object, whereas a blocked lift landing can require coordinated changes to several rooms or to the lift itself. We therefore separate three decisions: which design variables may resolve the conflict, which task owns those variables, and which completed results depend on their eventual changes. This separation keeps a small correction local while allowing a genuine architectural conflict to propagate upward and across floors.

\paragraph{Selecting the editable scope.}
We convert feedback into a revision context containing the failed requirement, the involved entities, the relevant geometry, and the permitted edit surface. The agent proposes an adjustment or requests a prerequisite change. If the proposed targets lie outside the current task's authority, we route the request to their responsible task. For targets spanning several spatial groups, we identify the lowest common ancestor of the editable groups as the coordination scope. Read-only evidence is excluded from this calculation: observing a building-wide lift does not by itself grant a room task permission to redesign the building.

\paragraph{Selecting changes versus propagating consequences.}
We use the agent to propose which permitted design attributes should change, and the controller to determine the consequences of the accepted changes. The coordination root is computed from the editable spatial groups: one group remains local, while several groups use their lowest common ancestor. Read-only evidence is not included merely to enlarge this root. After execution, we compare the authored states to identify added, removed, or modified entities and relations; the agent's claimed edit list does not substitute for this comparison. Dependency propagation then follows shared resources and artifact inputs, including references across containment branches. This is why changing one bridge or shaft can require updates on several floors without forcing unrelated rooms or acquired assets to be regenerated.

\begin{table}[t]
\centering\small
\caption{Division of responsibility during revision. Each decision is associated with the state or evidence on which it depends.}
\label{tab:supp-revision-responsibility}
\begin{tabularx}{\columnwidth}{@{}p{.29\columnwidth}X@{}}
\toprule
Decision & Responsible process and evidence \\
\midrule
Proposed design change & The design role selects targets and proposed values from the task context and feedback. \\
Authorized task and scope & The controller resolves field ownership and coordination among the editable groups. \\
Actual change record & The controller compares the committed entity, relation, and associated authored records. \\
Affected results & Dependency analysis follows changed inputs and shared resources; incomplete coverage triggers broader recomputation. \\
Requirement completion & Review and applicable checks reassess the original requirement and affected interfaces on the updated realization. \\
\bottomrule
\end{tabularx}
\end{table}

\paragraph{Nested revision and return to the original requirement.}
We suspend a blocked task while its prerequisite revision is handled, then resume the dependent work using the updated scene. The prerequisite may itself require another revision, yielding the nested procedure in Algorithm~\ref{alg:coregen}. All levels share the same scene state and resource budget. We retain the original requirement throughout this process and re-evaluate it after dependent tasks have resumed. For example, moving a sculpture away from the bridge is accepted only after checking its new placement, support, and remaining interaction space. If the object cannot fit without violating the brief, the system may revise the hall or bridge through the corresponding task rather than declaring success after an unrelated local edit.

\par\medskip\noindent
\begin{minipage}{\linewidth}
\footnotesize
\algheading{alg:coregen}{Adaptive Hierarchical Revision}
\par\smallskip
\textbf{Input.} shared state $\mathcal G$, task $t$, requirement $r$, feedback.\\
\textbf{Output.} resolved flag and scene changes $\Delta$.
\begin{tabbing}
\hspace{1.2em}\=\hspace{1.1em}\=\hspace{1.1em}\=\hspace{1.1em}\=\kill
1\> \textbf{procedure} \textsc{Revise}($\mathcal G,t,r$, feedback)\\
2\>\> $\Delta\leftarrow\varnothing$; keep $r$ pending.\\
3\>\> \textbf{while} shared budget remains \textbf{do}\\
4\>\>\> $\mathcal C_t\leftarrow$ \textsc{BuildContext}($\mathcal G,t,r$, feedback).\\
5\>\>\> targets, proposal $\leftarrow$ \textsc{DesignAgent}($\mathcal C_t$).\\
6\>\>\> \textbf{if} no admissible proposal is returned \textbf{then break}.\\
7\>\>\> \textbf{if} targets require a prerequisite task \textbf{then}\\
8\>\>\>\> $(t',r',e')\leftarrow$ \textsc{Route}($\mathcal G$, targets, proposal, feedback).\\
9\>\>\>\> ready, changes $\leftarrow$ \textsc{Revise}($\mathcal G,t',r',e'$).\\
10\>\>\> \textbf{else} ready, changes $\leftarrow$\\
11\>\>\>\> \textsc{Realize}($\mathcal G$, targets, proposal).\\
12\>\>\> $\Delta\leftarrow\Delta\cup$ changes.\\
13\>\>\> affected $\leftarrow$ \textsc{AffectedTasks}($\mathcal G$, changes).\\
14\>\>\> continued, updates $\leftarrow$ \textsc{Resume}($\mathcal G$, affected).\\
15\>\>\> $\Delta\leftarrow\Delta\cup$ updates.\\
16\>\>\> feedback $\leftarrow$ \textsc{ReviewAndCheck}($\mathcal G,t,r,\Delta$).\\
17\>\>\> \textbf{if} ready and continued and checks pass \textbf{then}\\
18\>\>\>\> \textbf{return} true, $\Delta$.\\
19\>\> \textbf{return} false, $\Delta$.
\end{tabbing}
\noindent The prerequisite task $t'$ receives requirement $r'$ and supporting evidence $e'$. All calls share the scene and budget. Changes from unresolved nested calls are retained and propagated before the original requirement is accepted.
\smallskip\hrule
\end{minipage}
\par\medskip

\paragraph{Actual changes and dependency propagation.}
We compute changes from the committed scene states, including added or removed entities, modified attributes, and changed relations. We then follow recorded input dependencies and shared-resource references to identify stale artifacts and tasks. This includes dependencies across containment branches: changing a bridge or shaft can invalidate a neighboring room without changing its parent. When an entity is removed or reparented, we retain its previous dependencies long enough to identify consumers of the old state. Any additional changes made while resuming those consumers are propagated in the same way.

\paragraph{Selective reuse and conservative fallback.}
We reuse a completed layout, asset, or checkpoint when its recorded inputs are unchanged and its dependency coverage is complete. A changed room can thus require new placement while retaining already acquired assets that still satisfy their semantic and physical requirements. If dependency coverage is partial or unknown, we broaden the recomputation scope instead of treating an absent dependency as evidence of independence. We distinguish this recommended scope from the scope actually executed and checked. The method therefore preserves verified unaffected work without claiming a globally minimal revision set.

\paragraph{Autonomous revision and selective-reuse trace.}
Each revision trace records the triggering predicate, selected edit target, committed change, affected tasks, resumed checks, and final requirement status. Retries of the same unresolved requirement remain linked to one obligation, while local repairs and upstream requests remain distinct events. This trace is also the basis for invalidating stale checks and reusing unaffected artifacts.

\paragraph{Failure and stopping conditions.}
We stop a revision when the original requirement and affected interfaces pass their checks, when no admissible action remains, or when the shared budget is exhausted. Transport failures, unavailable assets, unsupported operations, bounded-search exhaustion, and confirmed geometric conflicts remain distinct outcomes. Partial changes from an unresolved nested task are retained and propagated, but the parent requirement stays unresolved. A successfully committed edit or a new scene version alone is not counted as a resolved conflict.

\subsection{Asset Acquisition and Physical Validation}
\label{sec:supp_assets}

We realize the planned architecture as a furnished, physically interactive scene through complementary generation and retrieval routes. The architectural state provides each room's geometry, openings, functional requirements, and available support surfaces. We use these constraints to generate a furnishing proposal, acquire suitable assets, and refine their placement with measured geometry. The resulting physical checks enter the same feedback process as architectural checks, allowing interior requirements to inform the responsible room or building task.

\paragraph{Visual furnishing and instance reconstruction.}
Following the image-conditioned approach of HomeWorld~\cite{li2026homeworld}, we render the room shell and condition a furnished image on its geometry and program. We bind the visible instances to semantic object identities and use additional perspective views to improve coverage. SAM~3 masks~\cite{carion2025sam3} and SAM~3D reconstruction~\cite{chen2025sam3d} provide individual object meshes, which are aligned to the room coordinate system using the observed layout and dimensional evidence. We retain each source instance and its support relationship, so an object on a desk remains associated with that desk during placement refinement. Generated images provide design proposals; they do not establish authoritative physical dimensions or valid interaction clearances.

\paragraph{Function review and articulated retrieval.}
We review the resulting inventory against the intended activities before selecting interactive replacements. This review identifies which objects require operation, their required actions, approach directions, user dimensions, functional surfaces, and simultaneous-use requirements. We then retrieve articulated assets from the ArtVIP catalogue~\cite{jin2026artvip} whose category, dimensions, components, and supported actions match these requirements. The retrieval path preserves native dimensions and joint definitions, and it rejects incompatible candidates rather than scaling an articulated object to conceal a spatial conflict. Once a replacement is selected, we repeat placement using its measured geometry and motion range. This second pass is necessary because a visually plausible proposal may use a smaller cabinet, shallower desk, or different opening mechanism than the acquired asset.

\paragraph{What an acquired asset changes.}
Asset acquisition supplies geometry and interaction properties that a visual furnishing proposal cannot fix in advance. We therefore retain the object's semantic identity while updating the dimensions, support interface, and motion geometry used for placement. A retrieved cabinet is placed using its native articulated model; a generated articulated replacement is accepted only after the supported part and motion checks. The second placement pass checks the realized asset together with its neighboring objects and room boundaries. If the resulting clearance cannot be accommodated by an admissible local edit, the finding retains its host-room and shared-component references for architectural revision. Asset-provider failure, invalid articulation, and insufficient architectural space remain distinguishable outcomes.

\paragraph{Asset provenance and realization evidence.}
For every adopted asset, we retain the semantic request, acquisition route, model identity, native or reconstructed dimensions, final transform, support relation, collision representation, and available joints. Rigid reconstruction may be scaled to measured scene evidence; retrieved articulated assets retain their native dimensions. Rejected candidates and failed acquisition attempts remain associated with the room task when they affect routing or cost.

\paragraph{Generation when retrieval is insufficient.}
When no admissible articulated asset is available, we retain the reconstructed object geometry and use the required actions to specify its moving parts. We apply Instruct-Particulate~\cite{li2026instructparticulate} to infer the corresponding parts and joints, then check whether the parts are coherent, move meaningfully, and avoid excessive self-intersection over their motion. Accepted parts are exported with collision geometry, mass and inertia estimates, and joint properties for simulation. Objects without a valid realization of the required action remain unresolved; retaining their static appearance does not satisfy an interaction requirement. Small objects and room decorations are represented as separate instances with explicit support relations, rather than being merged into a non-interactive room mesh.

\paragraph{Placement and functional checks.}
We refine poses using the acquired geometry, keeping supported objects attached to the surfaces that carry them. The checks cover containment, interpenetration, wall attachment, support, door access, approach space, functional height, and relevant service relationships such as a chair facing its work surface. We also evaluate reachability on the free floor using the declared body dimensions where available. Geometric access checks provide evidence for the specified users and configurations; they do not certify all possible robot bodies or task trajectories.

\paragraph{Simulation feedback.}
We export the realized scene for physical evaluation and distinguish initial placement collisions, support stability under gravity, and articulated motion. Joint checks inspect collisions over sampled joint configurations, including conflicts with the object's own body, other assets, and architecture. We record blockers and affected instances so that a placement conflict can trigger pose revision, an unsuitable acquired asset can trigger replacement, and an architectural conflict can be sent to its responsible task. We re-run the relevant checks after a change and invalidate evidence tied to a previous geometry or pose. These checks establish the tested physical properties; robot task success is evaluated separately in the downstream demonstrations.

\endgroup

\section{Dataset Details}
\label{sec:supp_dataset}
\subsection{CoReWorld Briefs and Coverage}
\label{supp:dataset_details}
\begin{figure*}[t]
\centering
\includegraphics[width=\textwidth]{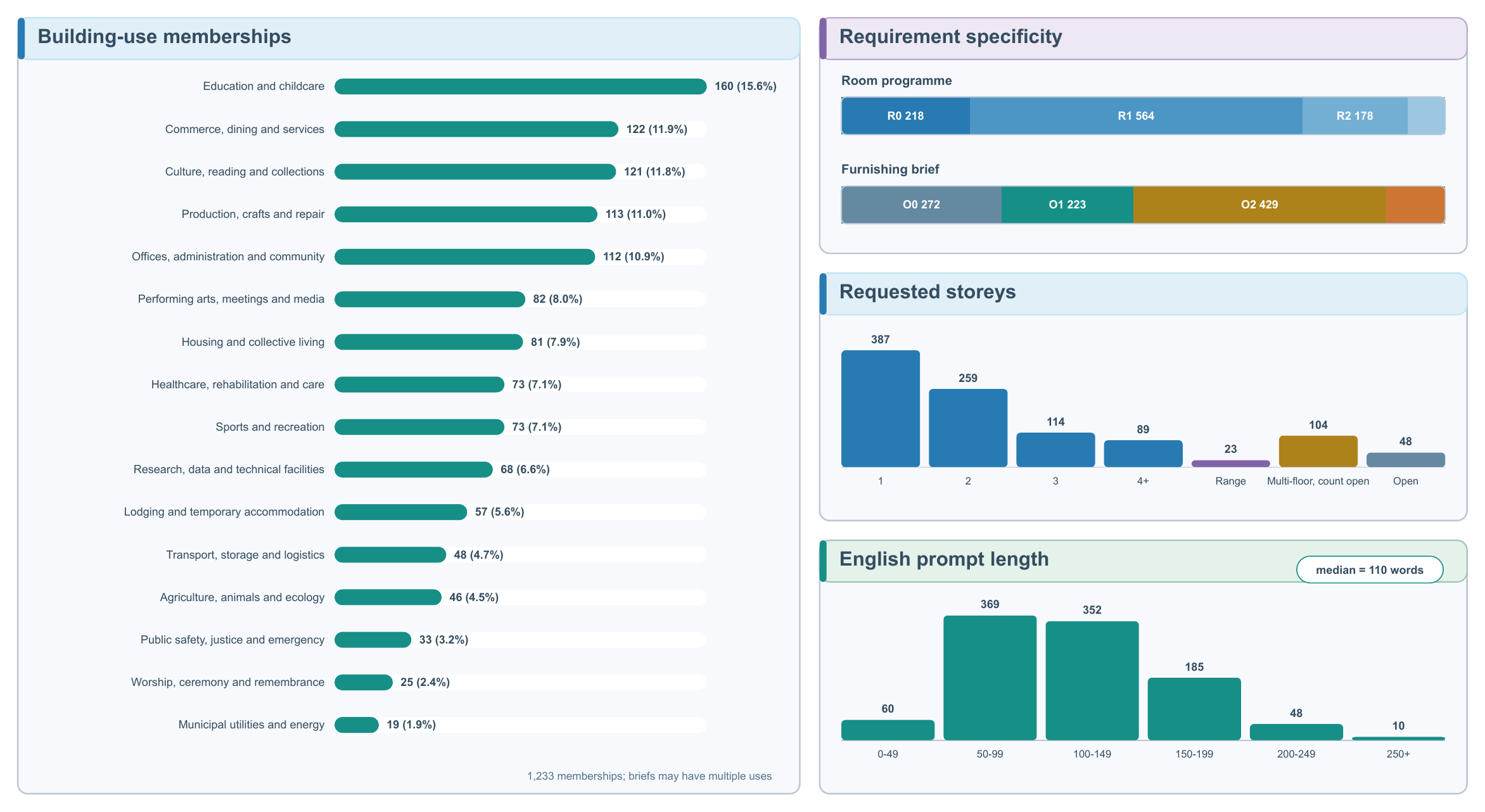}
\caption{\textbf{Detailed composition of the 1,024 CoReWorld briefs.} Building-use memberships are multi-label and sum to 1,233. Room and furnishing levels, storey categories, and prompt-length bins are mutually exclusive within their respective panels and each sum to 1,024. Storey ranges and open counts remain distinct from exact floor numbers.}
\label{fig:supp-dataset-brief-distributions}
\end{figure*}

CoReWorld pairs natural language briefs with interactive buildings generated by CoReGen (Sec.~\ref{sec:dataset}).
We organize CoReWorld around natural language briefs that describe the activities a building supports, its spatial requirements, and the objects needed to use its interiors.
The prompt catalogue contains 1,024 bilingual English--Chinese briefs covering 16 building-use categories and 132 building subtypes.
We distinguish these brief-level coverage statistics from the numbers of generated buildings, rooms, and object instances reported in the main paper.
For a building with several uses, we retain all applicable use categories rather than forcing it into a single mixed-use label.
Consequently, the 16 use categories contribute 1,233 memberships across 1,024 briefs. Figure~\ref{fig:supp-dataset-brief-distributions} reports the complete long-tail distribution together with other brief-level statistics.

\paragraph{Information recorded with each brief.}
Each entry contains a stable identifier, the English prompt and Chinese counterpart, floor-count information, room and furnishing specification levels, and semantic coverage annotations.
The coverage annotations record building uses and subtypes, spatial mechanisms, experiential intentions, and the text spans supporting them.
For every annotated mechanism, a modality distinguishes a requirement or preference from a prohibition, an avoidance preference, or an unresolved statement.
These labels support coverage analysis and case selection; the generator receives the natural language brief rather than an additional list of hidden constraints.
For each English prompt, we record its source, version, and checksum so that we can distinguish revisions to the annotations from changes to the input.

\paragraph{Open and detailed requirements.}
We preserve different levels of design freedom instead of rewriting every brief as a complete room schedule.
The four room-specification levels range from activity descriptions with an open programme (R0) to detailed, coordinated requirements across multiple spaces (R3).
The four furnishing-specification levels range from no explicit furniture or equipment list (O0) to a coordinated provision with quantities, dimensions, placement, and use relationships (O3).
An unspecified item is not treated as absent: for example, O0 leaves furnishing design to the generator.
Likewise, a floor-count range or an unspecified number of floors remains open; it is not converted to a midpoint or maximum for reporting.
Table~\ref{tab:supp-specifications} defines the specification levels, while Fig.~\ref{fig:supp-dataset-brief-distributions} gives their distributions together with the requested storeys.

\begin{table*}[t]
\centering
\small
\setlength{\tabcolsep}{3pt}
\caption{Room and furnishing specification levels. Each brief receives one room level and one furnishing level; the two level distributions each sum to 1,024. FF\&E denotes furniture, fixtures, and equipment.}
\begin{tabular}{p{0.05\textwidth}p{0.22\textwidth}p{0.61\textwidth}r}
\toprule
Level & Specification & Meaning & Briefs \\
\midrule
R0 & Activity brief & Users, activities and spatial intentions; the room programme remains open. & 218 \\
R1 & Space list & Main rooms or functional spaces are named; most quantities and sizes remain open. & 564 \\
R2 & Area \& capacity schedule & Selected spaces have quantities, areas or occupancy requirements, without a complete programme. & 178 \\
R3 & Detailed space programme & Multiple spaces have coordinated areas, capacities, relationships and support, approaching room-by-room requirements. & 64 \\
\midrule
O0 & Not specified & No explicit furniture or equipment provision; do not infer a list from building use. & 272 \\
O1 & FF\&E list & Required furniture, fixtures or equipment types are named; quantities and specifications are mostly open. & 223 \\
O2 & Quantities \& specifications & Selected items have quantities, dimensions, properties, mobility or location requirements. & 429 \\
O3 & Detailed FF\&E requirements & A coordinated furnishing provision includes quantities, specifications, arrangement and use relationships. & 100 \\
\bottomrule
\end{tabular}

\label{tab:supp-specifications}
\end{table*}

\paragraph{Prompt length.}
The English briefs range from 21 to 333 words, with quartiles at 78, 110, and 147 words and a mean of 115.4. The distribution includes concise room programmes and longer briefs that coordinate activities, circulation, architectural form, support spaces, and furnishing requirements. Length is reported as a descriptive property and is not used as a quality score.

\paragraph{Interpreting the requested scope.}
We treat each brief as one building or functional venue rather than assuming that every source description explicitly specifies a freestanding new building.
The catalogue classifies 794 briefs as single-building and 230 as single-building by interpretation; 610 specify new construction, while 414 leave the construction setting unspecified.
These annotations describe how the request is interpreted and do not add an unstated floor count, room schedule, or furnishing list.
We preserve the original wording and retain any additional generation assumption in the corresponding scene record.

\begin{figure*}[t]
\centering
\includegraphics[width=\textwidth]{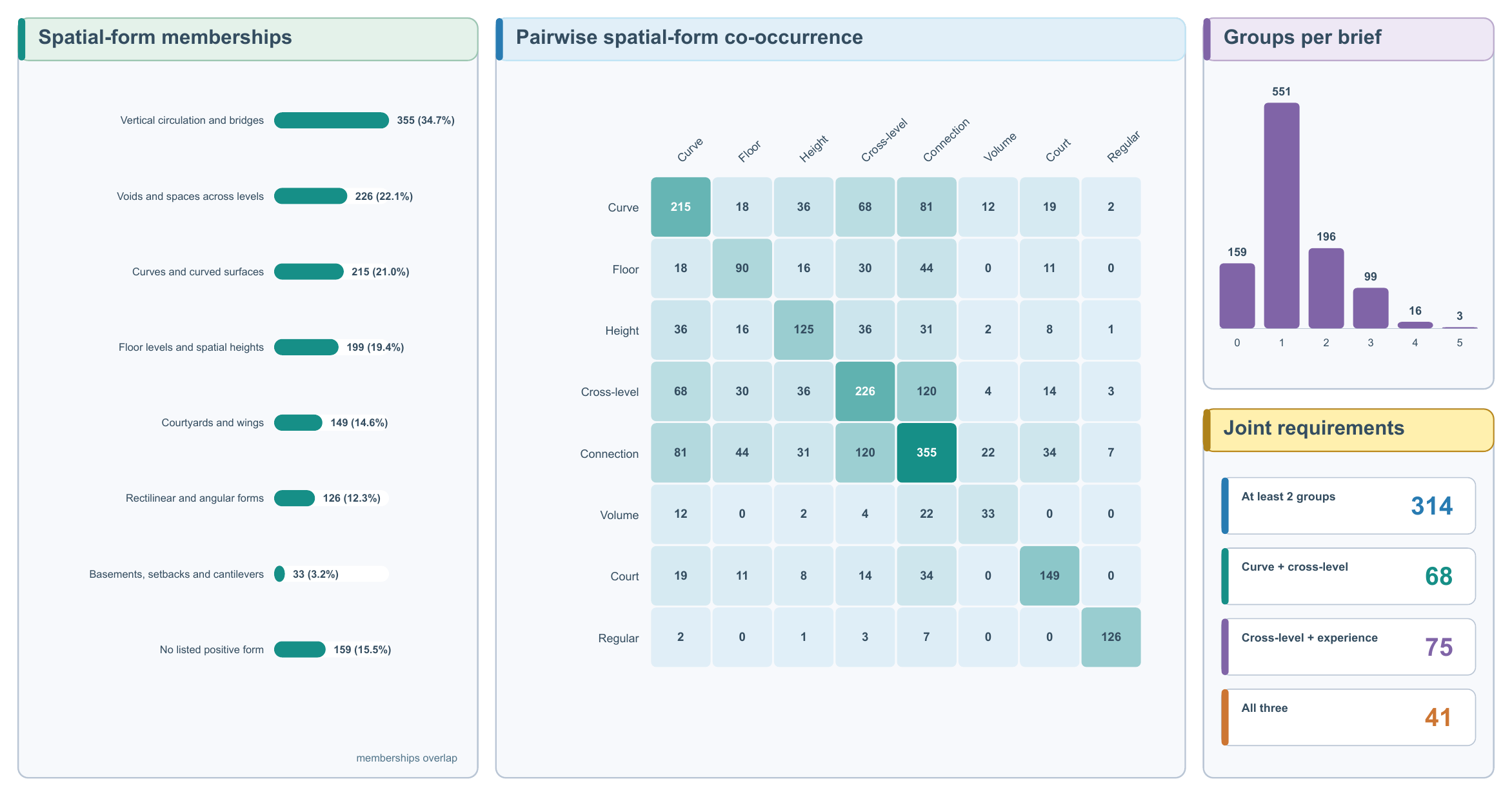}
\caption{\textbf{Spatial-form coverage and combinations in CoReWorld.} Membership bars count positive requirements or preferences and may overlap. The matrix reports raw brief-level pairwise co-occurrences; diagonal entries give group sizes. The multiplicity panel shows that 314 briefs contain at least two positive spatial-form groups.}
\label{fig:supp-dataset-spatial-complexity}
\end{figure*}

\paragraph{Spatial coverage.}
We count a spatial feature when the brief states it as a requirement or preference and exclude prohibited, discouraged, and unresolved features from positive coverage.
The catalogue contains 226 briefs with spaces spanning levels, 215 with curved geometry, and 68 with both; 41 of these joint cases additionally express a positive experiential intention such as light, spatial sequence, views, or material character.
The spatial-form groups are not mutually exclusive: a brief can combine, for example, a double-height space, a bridge, and a curved boundary.
Figure~\ref{fig:supp-dataset-spatial-complexity} reports the corresponding memberships, pairwise co-occurrences, and the number of positive spatial-form groups assigned to each brief.
In Fig.~\ref{fig:dataset}, each brief contributes a total weight of one to each axis, split equally among its active labels when necessary; ribbons show associations between adjacent axes rather than causal relationships.

\begin{table}[t]
\centering
\small
\caption{Joint architectural and experiential requirements in the 1,024 briefs.}
\label{tab:supp-joint-requirements}
\begin{tabularx}{\columnwidth}{@{}Xr@{}}
\toprule
Requirement or combination & Briefs \\
\midrule
Curved geometry & 215 \\
Cross-level spaces & 226 \\
Positive experiential intent & 201 \\
Curve and cross-level & 68 \\
Cross-level and experiential intent & 75 \\
Curve, cross-level, and experiential intent & 41 \\
At least two spatial-form groups & 314 \\
\bottomrule
\end{tabularx}
\end{table}

\paragraph{Generated scenes and data records.}
The collection contains approximately 1,000 buildings with 12,000 rooms and one million placed object instances.
These scene-level totals are distinct from brief-level coverage: a curved feature requested in a prompt is not counted as a realized feature without inspecting the generated scene.
A building record links its source prompt to the spatial hierarchy, architectural realization, room assignments, and instantiated assets.
Object records retain source identities, poses, scales where applicable, support relationships, and the available collision and articulation data.
We distinguish reuse of one asset model from multiple placed instances when reporting object counts.
Robot trajectories are generated separately for downstream tasks and are not part of the scene dataset.

All brief statistics use the same catalogue version (15.0-combinations).

\subsection{Scene-Record Schema and Correspondence}
\label{sec:supp-release-manifest}
We count briefs and generated scenes separately. A brief can have several generation attempts, and a retained building can have several visualization or simulator exports. Table~\ref{tab:supp-release-manifest} describes the record schema for the public release of CoReWorld. The schema links records through stable brief, attempt, scene, and artifact identities. We count each native building scene once across all exports.

\begin{table*}[t]
\centering
\small
\setlength{\tabcolsep}{4pt}
\caption{Scene-record schema for the public CoReWorld release. The linked records preserve prompt--scene correspondence, spatial inventories, asset provenance, execution settings, and distribution metadata.}
\begin{tabularx}{\textwidth}{@{}p{.17\textwidth}Xp{.22\textwidth}@{}}
\toprule
Record & Information retained & Purpose \\
\midrule
Source and input & Brief ID and version, original-text checksum, exact generation input, and any explicit variant or interpretation & Preserve prompt identity \\
Retained building & Source brief, ordered attempt and state IDs, native artifact digest, dependencies, retention rationale, and any manual edits & Identify the counted result \\
Spatial inventory & Room and region IDs, parent relations, occupied levels, and instance assignments & Reproduce scene totals \\
Asset instance & Model/source ID, retrieval or generation route, transform and scale, support relation, collision representation, and available joints & Distinguish model reuse from placed copies \\
Execution and checks & Model/tool versions, relevant configuration, check scope, outcome, and evidence artifact & Trace generation and validation \\
Distribution & Dataset license, asset-source license, redistribution status, required attribution, and download location & Specify what the release contains \\
\bottomrule
\end{tabularx}

\label{tab:supp-release-manifest}
\end{table*}

\paragraph{Asset provenance and distribution.}
For retrieved assets, the manifest preserves the source library, source model identifier, and applicable license or access condition.
For generated assets, it records the generation route and links the retained geometry to the available generation record.
We list directly redistributed files separately from dependencies that must be obtained from their original providers.
Robot demonstrations and their control trajectories remain separate from the scene dataset.

\paragraph{Validation scope.}
Release records distinguish native loading, geometric validation, articulated-motion checks, and bounded dynamic tests. Each check states its unit, scene version, applicable entities, tested configuration or range, and outcome. Passing sampled joint states or a bounded simulation establishes only the recorded scope; it does not certify every possible motion or downstream control policy.

\section{Evaluation Protocol and Additional Results}
\label{sec:supp-evaluation}

\subsection{Evaluation Prompt Collection}
\label{supp:prompt_collection}
We use a fixed collection of 100 prompts: 50 from CoReWorld, 25 from SceneSmith~\cite{pfaff2026scenesmith}, and all 25 public Text2BIM prompts~\cite{du2026text2bim}. The collection covers 24 single-room requests, 18 requests for multiple rooms on one floor, and 58 requests for multiple floors (Table~\ref{tab:supp-prompt-scope}). We preserve the source wording and identifiers throughout evaluation. This is a capability-oriented development and evaluation collection rather than a held-out random sample of buildings.

\begin{table}[t]
\centering
\small
\setlength{\tabcolsep}{4pt}
\caption{Composition of the 100 evaluation prompts. ``Floor'' denotes one floor containing multiple rooms; ``Multi-floor'' denotes a request involving multiple floors.}
\label{tab:supp-prompt-scope}
\begin{tabular}{lrrrr}
\toprule
Source & Room & Floor & Multi-floor & Total \\
\midrule
CoReWorld & 2 & 6 & 42 & 50 \\
SceneSmith~\cite{pfaff2026scenesmith} & 20 & 5 & 0 & 25 \\
Text2BIM~\cite{du2026text2bim} & 2 & 7 & 16 & 25 \\
\midrule
Total & 24 & 18 & 58 & 100 \\
\bottomrule
\end{tabular}
\end{table}

\paragraph{Adapting the requested scope.}
For the 24 single-room requests, room-only methods receive the original prompt. For the remaining 76 requests, we append one predetermined target-space instruction to the unchanged original prompt; the complete instructions appear in Sec.~\ref{supp:complete_prompts}. The targets comprise 52 explicitly named rooms, 16 explicitly named spaces, and 8 generic interior targets. Each target is grounded in a quoted span of the source prompt and adds no furniture, dimension, or new room function. Whole-building descriptions therefore remain available as context even when a method generates only the selected interior.

\paragraph{Source preservation.}
We retain the exact English text and a SHA-256 checksum for every prompt. The CoReWorld texts come from catalogue version 15.0-combinations. For SceneSmith and Text2BIM, we use the official example descriptions and numbered test prompts, respectively. Floor-count ranges and open requirements remain as written rather than being replaced with an exact count.

\subsection{Baselines, Scope Adaptation, and Budgets}
\label{sec:supp-baseline-settings}
We retain each method's native output and adapt the evaluation unit to its supported scope (Table~\ref{tab:supp-baseline-config}). DirectLayout~\cite{ran2025directlayout}, SceneCode~\cite{wang2026scenecode}, and SceneMosaic~\cite{ran2026scenemosaic} receive either the original single-room prompt or the same target-space instruction for a larger request. Holodeck~\cite{yang2024holodeck} and SceneSmith~\cite{pfaff2026scenesmith} use per-floor generation and assembly wrappers for multi-floor requests, marked with a dagger. We include planning and assembly costs in the wrapper budget. MANSION~\cite{che2026mansion}, Codex~\cite{openai2026codex}, and CoReGen receive the complete building request. No scored output is manually repaired.

\begin{table*}[t]
\centering
\caption{\textbf{Baseline configurations.} We evaluate geometry and articulation using each method's native output.}
\label{tab:supp-baseline-config}
\small
\setlength{\tabcolsep}{4pt}
\begin{tabular*}{\textwidth}{@{\extracolsep{\fill}}l>{\raggedright\arraybackslash}p{.155\textwidth}>{\raggedright\arraybackslash}p{.278\textwidth}>{\raggedright\arraybackslash}p{.266\textwidth}c@{}}
\toprule
Method & Evaluation unit & Asset acquisition and layout & Native output & Budget \\
\midrule
DirectLayout~\cite{ran2025directlayout} & Target room & Layout planning and ArtVIP asset import; fixed $8\!\times\!6\!\times\!3$\,m room & Imported GLB and scene report & 3\,h \\
SceneCode~\cite{wang2026scenecode} & Target room & Executable object programs with code-generated rigid and articulated assets & Scene states, asset registries, and SDF/Drake models & 3/10\,h \\
SceneMosaic~\cite{ran2026scenemosaic} & Target room & SAM3D reconstruction and object-level layout updates & GLB scenes and object metadata & 3\,h \\
Holodeck$^{\dagger}$~\cite{yang2024holodeck} & Floor or assembled building & Objathor retrieval and floor-by-floor generation & Native room/object JSON; static MuJoCo assembly export & 3\,h \\
SceneSmith$^{\dagger}$~\cite{pfaff2026scenesmith} & Floor or assembled building & Generated assets and articulated retrieval & Room scene states and SDF/Drake models & 3/10\,h \\
MANSION~\cite{che2026mansion} & Building & Objathor and runtime assets within hierarchical multi-floor generation & Building program and native floor-scene JSON & 3\,h \\
Codex~\cite{openai2026codex} & Building & Autonomous code generation with ArtVIP assets & MuJoCo XML and source asset dependencies & 3\,h \\
\bottomrule
\end{tabular*}
\end{table*}

\paragraph{Native validation.}
We run up to 16 cases concurrently for DirectLayout, Codex, and MANSION. MANSION also uses two floor workers per case. These scheduling settings do not imply identical hardware allocation. Codex uses the recorded ArtVIP releases, and its native checker loads the saved XML with MuJoCo 3.3.7 and advances 200 simulation steps. This establishes loadability and a bounded execution observation, not robot-task success. We retain native SDF models for SceneSmith and SceneCode because their GLB exports omit some physical and articulated properties. Holodeck's inspected MuJoCo exporter produces static geometry, so we do not infer articulated behavior from rendered doors or windows.

\paragraph{Budget-qualified products.}
We evaluate saved outputs at a 3\,h allowance and additionally at 10\,h for SceneSmith and SceneCode. For each budget, we select the latest eligible saved state using its recorded creation time and attempt history. An earlier usable state can be retained at the larger budget; a later artifact cannot be substituted retrospectively for an earlier checkpoint. When a process terminates early, its actual saved output and observed cost remain in the accounting.

\subsection{Metric Definitions and Aggregation}
\label{sec:supp-metric-aggregation}
We evaluate every method and budget on the same 100 requests for each applicable metric (RPS, 3DReq, CNT, COL, OOB, and ACC). An architectural metric requires a usable architectural product; an object metric requires an instantiated, nonempty product in the designated target space. Geometry elsewhere in a building does not establish that the target space exists or is furnished.

For metric $m$, let $s_{i,m}\in[0,1]$ denote the score for request $i$. We report
\begin{equation}
S_m=\frac{100}{N}\sum_{i=1}^{N}s_{i,m},\qquad N=100.
\end{equation}
For RPS, 3DReq, CNT, and ACC, larger is better and a missing corresponding-level output receives zero. For COL and OOB, $s_{i,m}$ is an error fraction and a missing output receives one. This completion-aware aggregation prevents a method from improving its collision or boundary score by omitting difficult scenes.

\paragraph{Requirement and structural scores.}
RPS evaluates explicit room and space requirements. 3DReq evaluates floor counts, dimensions, heights, architectural geometry, and specified spatial relations. CNT evaluates explicit object counts and numeric bounds in the target space. A case-level satisfaction score is the fraction of fulfilled applicable clauses, evaluated on one selected scene state. SCR uses the 32 briefs with mandatory curved-geometry, cross-floor, or varying-height requirements. We count a completion when the same building satisfies all applicable structural conditions. CoReGen completes 27 of 32 cases (84.4\%), while Codex completes 12 (37.5\%).

\paragraph{Incomplete observations.}
We distinguish an absent output from an output that cannot be fully scored. When a usable scene has no explicit clause for a satisfaction metric, it receives full credit for that metric. For partially observed architectural requirements, we use the fraction satisfied among the clauses that can be assessed from geometry and native room labels. We estimate relations that lack an exact test from native labels and bounding boxes when possible. If no clause can be assessed, we average scores from other cases of the same method, matching source and scope where possible.

For object metrics, we estimate missing measurements from other cases of the same method, first matching both source and scope, then scope or source alone. We pool both budgets, exclude the case being scored, and weight each remaining case equally. We use a minimum of four matching donor cases before falling back to the full method pool. When target membership itself is ambiguous, we include missing targets in this pool with their corresponding penalties. For a later state without a new accessibility measurement, we use the earlier measurement when available. Table~\ref{tab:supp-coverage} separates directly evaluated subsets from the resulting 100-case estimates. The latter depend on the imputation procedure, especially when target correspondence is ambiguous.

\begin{table*}[t]
\centering
\caption{\textbf{Baseline coverage and object placement scores.} We distinguish confirmed target outputs, missing outputs, and cases with ambiguous target correspondence. Direct scores (\%) average the $n$ cases with the corresponding geometric measurement. The final two columns include the imputation and penalties in Sec.~\ref{sec:supp-metric-aggregation}. A dash indicates that scene units cannot be converted to meters.}
\label{tab:supp-coverage}
\small
\setlength{\tabcolsep}{3pt}
\begin{tabular*}{\textwidth}{@{\extracolsep{\fill}}lcrrrrcrc@{}}
\toprule
 & & \multicolumn{3}{c}{Target space (cases)} & \multicolumn{2}{c}{Direct score ($n$)} & \multicolumn{2}{c}{All 100 cases} \\
\cmidrule(lr){3-5}\cmidrule(lr){6-7}\cmidrule(l){8-9}
Method & Budget & Present & Missing & Ambiguous & ACC & COL & ACC & COL \\
\midrule
DirectLayout~\cite{ran2025directlayout} & 3\,h & 74 & 26 & 0 & 96.7 (74) & 3.6 (74) & 71.6 & 28.7 \\
\multirow{2}{*}{SceneCode~\cite{wang2026scenecode}} & 3\,h & 36 & 64 & 0 & 87.6 (36) & 2.2 (36) & 31.5 & 64.8 \\
 & 10\,h & 67 & 33 & 0 & 88.9 (48) & 2.1 (51) & 59.6 & 34.3 \\
SceneMosaic~\cite{ran2026scenemosaic} & 3\,h & 52 & 48 & 0 & -- & -- & -- & -- \\
Holodeck$^\dagger$~\cite{yang2024holodeck} & 3\,h & 92 & 8 & 0 & 80.3 (90) & 19.9 (92) & 72.3 & 26.3 \\
\multirow{2}{*}{SceneSmith$^\dagger$~\cite{pfaff2026scenesmith}} & 3\,h & 48 & 48 & 4 & 87.4 (31) & 2.8 (34) & 43.4 & 52.0 \\
 & 10\,h & 51 & 45 & 4 & 89.5 (18) & 5.1 (31) & 46.0 & 49.7 \\
MANSION~\cite{che2026mansion} & 3\,h & 70 & 30 & 0 & 80.1 (70) & 8.6 (70) & 56.1 & 36.0 \\
Codex~\cite{openai2026codex} & 3\,h & 39 & 2 & 59 & 92.6 (36) & 2.5 (39) & 85.3 & 13.7 \\
\bottomrule
\end{tabular*}
\end{table*}

\paragraph{Effect of the budget on room layouts.}
Of 100 SceneSmith cases, 73 have usable layouts by 3\,h. We lack a qualifying layout for 16 cases and a verifiable cutoff for 11. At 10\,h, we retain 40 earlier layouts. The other 33 have records at both budgets with identical rooms and floor geometry. Of these, 27 show no change and six differ only in furnishings. RPS thus remains at 57.7\%. The estimated 3DReq score rises from 39.4\% to 40.2\% because it also covers object relations. In \scenecase{064}, the dining room contains 14 objects at 3\,h and 88 at 10\,h, including 24 plates on the table. In \scenecase{065}, the later layout places a bowl on the display table.

\subsection{Static Geometry Evaluation}
\label{sec:supp-static-quality}
We evaluate saved transformed geometry and semantic object instances without repairing a baseline layout. Articulated parts and mesh fragments are grouped into their parent object instance; uninstantiated proposals and unused assets are excluded. Original target-space membership is retained even when an assigned object lies outside its room.

\paragraph{Collision and boundary violations.}
COL is the fraction of object instances participating in at least one object--object collision, counting each instance once regardless of the number of contacts. Following the official SceneEval implementation~\cite{tam2026sceneeval}, we use its contact-directed 0.005\,m translation recheck (commit \texttt{116881e}). Potentially intersecting pairs undergo triangle-level collision tests, while disjoint bounding boxes provide an early rejection. OOB uses a 0.99 floor-ray coverage threshold and 10,000 area-weighted surface samples per instance with deterministic seeds. COL measures static intersections and OOB measures floor coverage. Articulated motion is tested separately.

\paragraph{Accessibility.}
For ACC, we sample a 0.5\,m access band along each functional side on a 0.02\,m grid. We project mesh triangles 0.02--1.5\,m above the host floor onto the grid, retaining furnishings and door and window poses on that floor. We use the largest free fraction among functional sides or average all four sides if the front is unspecified.

\paragraph{Metric scale.}
SceneMosaic provides no conversion to meters for the collision and access tests. We report CNT and scale-invariant OOB for its 26 final scenes and 26 intermediate reconstructions, penalize the 48 missing outputs, and omit COL and ACC.

\paragraph{Paired comparison of furnishings.}
Across 21 SceneSmith rooms with direct measurements at both budgets, manipulable objects increase from 109 to 216 and furniture counts change from 139 to 138. Collisions increase in three rooms, raising mean COL from 3.62\% to 6.64\%. Over all 100 requests, COL falls from 52.0\% to 49.7\% as missing targets decrease from 48 to 45 (Table~\ref{tab:supp-coverage}).

\subsection{Human Evaluation Protocol}
\label{sec:supp-human-protocol}
We compare Holodeck~\cite{yang2024holodeck}, SceneSmith~\cite{pfaff2026scenesmith}, MANSION~\cite{che2026mansion}, Codex~\cite{openai2026codex}, and CoReGen on all 100 cases. We exclude the three room-only methods from this scene-level study. A missing scene appears as a blank entry and cannot receive votes, so preferences reflect availability as well as quality.

Participants select a preferred scene independently for realism, requirement satisfaction, aesthetic quality, and overall quality. Table~\ref{tab:user-study} reports each method's share of valid selections per question. Overall quality is a separate vote.

\subsection{Efficiency Accounting}
\label{sec:supp-efficiency-normalization}
We match costs and outputs by method, case, and budget (Table~\ref{tab:efficiency-accounting}). Generation time covers recorded construction and export intervals; overlapping parallel-worker intervals are counted once, while evaluation-only geometry recovery is excluded. Provider-reported cached input and reasoning output remain within their parent token totals rather than being added twice. Room-only generators are excluded from the building-scale efficiency comparison.

For total time $T$ in seconds, $R$ rooms and $O$ objects, we report $T/(60R)$ minutes per room and $T/O$ seconds per object. We divide token totals by the same counts. Known empty outputs contribute cost but no output units. We exclude cases with unknown counts from the corresponding normalized results. We count bounded indoor rooms and separately placed objects, grouping parts and mesh fragments by parent instance.

\begin{table*}[t]
\centering
\caption{Baseline accounting coverage and output denominators. $N_{\mathrm{end}}$ counts observed budget outcomes, and $N_{\mathrm{eff}}$ is the cohort with a certified clock and semantic inventory. The final three columns average recorded expenditure over all 100 requests.}
\label{tab:efficiency-accounting}
\footnotesize
\setlength{\tabcolsep}{3pt}
\begin{tabular*}{\textwidth}{@{\extracolsep{\fill}}lcccrrrrr@{}}
\toprule
Method & \makecell{Budget\\(h)} & $N_{\mathrm{end}}$ & $N_{\mathrm{eff}}$ & Rooms & Objects & \makecell{Time\\(min/req.)} & \makecell{Input\\(k/req.)} & \makecell{Output\\(k/req.)}\\
\midrule
Holodeck$^\dagger$~\cite{yang2024holodeck} & 3 & 100 & 94 & 1,243 & 37,124 & 86.56 & $\geq$\,276.56 & $\geq$\,74.55 \\
SceneSmith$^\dagger$~\cite{pfaff2026scenesmith} & 3 & 97 & 87 & 814 & 2,331 & $\geq$\,127.40 & $\geq$\,18,026.30 & $\geq$\,169.66 \\
 & 10 & 48 & 47 & 168 & 692 & $\geq$\,168.42 & $\geq$\,23,120.13 & $\geq$\,222.64 \\
MANSION~\cite{che2026mansion} & 3 & 100 & 100 & 1,178 & 22,161 & 36.55 & $\geq$\,349.99 & $\geq$\,81.55 \\
Codex~\cite{openai2026codex} & 3 & 100 & 82 & 1,021 & 4,326 & 10.74 & 1,446.13 & 15.46 \\
\bottomrule
\end{tabular*}
\end{table*}

SceneSmith's 3\,h and 10\,h rows use different count-certified cohorts and are not interpreted as a paired speedup. For SceneSmith, sequential building-planner time is added to the union of parallel floor-worker intervals; for SceneCode, sequential attempt durations are accumulated. Queueing and inter-attempt downtime are excluded. Normalized cost therefore describes each complete pipeline per realized unit rather than the isolated latency of one room or asset.

\subsection{Embodied Demonstrations}
\label{sec:supp-embodied-protocol}
We complement the refrigerator and tray tasks in Fig.~\ref{fig:robot-demos} with two MuJoCo demonstrations in CoReWorld/B243 (\scenecase{008}). In the first, \mbox{RB-Y1} closes the hinged door between the receiving room and the courtyard. In the second, it transfers a pen cup from a laboratory bench into a box on a trolley. Both executions use GPT-generated control scripts and illustrate object interaction in the generated scene.

Videos~2 and~3 show synchronized third-person, head-camera, and gripper-camera views. Figures~\ref{fig:supp-b243-door-video} and~\ref{fig:supp-b243-pickplace-video} sample four identical timestamps from the three cameras. Figures~\ref{fig:supp-b243-door-progression} and~\ref{fig:supp-b243-pickplace-progression} add denser third-person sequences. In the pen-cup sequence, the recorded lift is 14.6\,cm and the slip is 1.3\,cm. The cup ends inside the box with a recorded upright cosine of 1.00.

\section{Failure Analysis and Visualizations}
\label{sec:supp_analysis}

\subsection{Limitations and Failure Analysis}
\label{sec:supp-limitations}

We examine four cases from a five-case run on an earlier development version. They illustrate how constraints can remain unresolved even after revision. The examples describe that diagnostic run and are separate from the 100-case scores in Table~\ref{tab:main-results}.

\paragraph{Coupled constraints across levels.}
The B1367 fire-station brief (\scenecase{033} in Sec.~\ref{supp:complete_prompts}) combines three storeys, varying interior heights, and a stair shared across levels. CoReGen retained a common cross-floor stair candidate, released the affected reservations, and searched for an alternative, but the shared component and the floor-local subproblems did not converge within the numerical budget. The search stopped without establishing infeasibility. A shared staircase can therefore remain unresolved even when each floor admits a plausible local layout.

Text2BIM-7 (\scenecase{082}) exposes a complementary dependency failure. After an accepted layout entered architectural construction, a local repair changed the supporting geometry. We could no longer measure the contact between the ground-floor hall and the staircase. An earlier check of that contact could no longer establish that the two spaces still met after the edit.

\paragraph{Stability under repeated revision.}
In an earlier run of B243 (\scenecase{008}), successive repairs improved several doorway-support candidates but later exposed neighboring-wall obstructions. Recovery eventually terminated because an obstruction record no longer referenced the current wall and datum after the surrounding construction changed. The revision procedure could no longer associate the obstruction with its source. Selective recomputation requires these references to remain valid after every edit. This diagnostic attempt is separate from the later retained B243 output used for the MuJoCo demonstrations in Sec.~\ref{sec:supp-embodied-protocol}.

\paragraph{Hard validity versus design quality.}
B371 (\scenecase{014}) passed the available hard architectural checks in the frozen diagnostic run, but the layout alone could not establish whether someone in the living area could see the child's doorway without seeing the bed. This check depends on both the final opening and the bed placement. The walkthrough in Figs.~\ref{fig:supp-walkthrough-private} and~\ref{fig:supp-walkthrough-shared} shows a later furnished output. A camera path through the home does not establish the requested sightline from the living area.

\paragraph{Architectural and asset scope.}
The current system has limited control over free-form building envelopes and becomes less stable when multiple curved surfaces must be coordinated with complex cross-floor structures in one design. Our asset pipeline also retrieves or generates missing geometry one object at a time and then enforces consistency through placement, support, collision, and revision. This representation supports heterogeneous furnishing and fine-grained reuse, but it does not directly model the shared style and geometry of an entire object group or room. Hierarchical generation at the object-group and room levels could therefore improve visual consistency while reducing repeated asset generation and adjustment. Finally, our simulation representation currently covers rigid and articulated objects, but not deformable objects; tasks involving cloth, bedding, curtains, and other soft materials remain outside the demonstrated capability.

\onecolumn
\raggedbottom
\visualheading{Articulated Door Manipulation}{2}{008}
The synchronized cameras show how \mbox{RB-Y1} approaches the door and follows its swing. The head and gripper cameras reveal the changing position of the handle relative to the robot, while the external view shows the space available for the mobile base.
\medskip
\begin{visualplate}
\includegraphics[width=\textwidth]{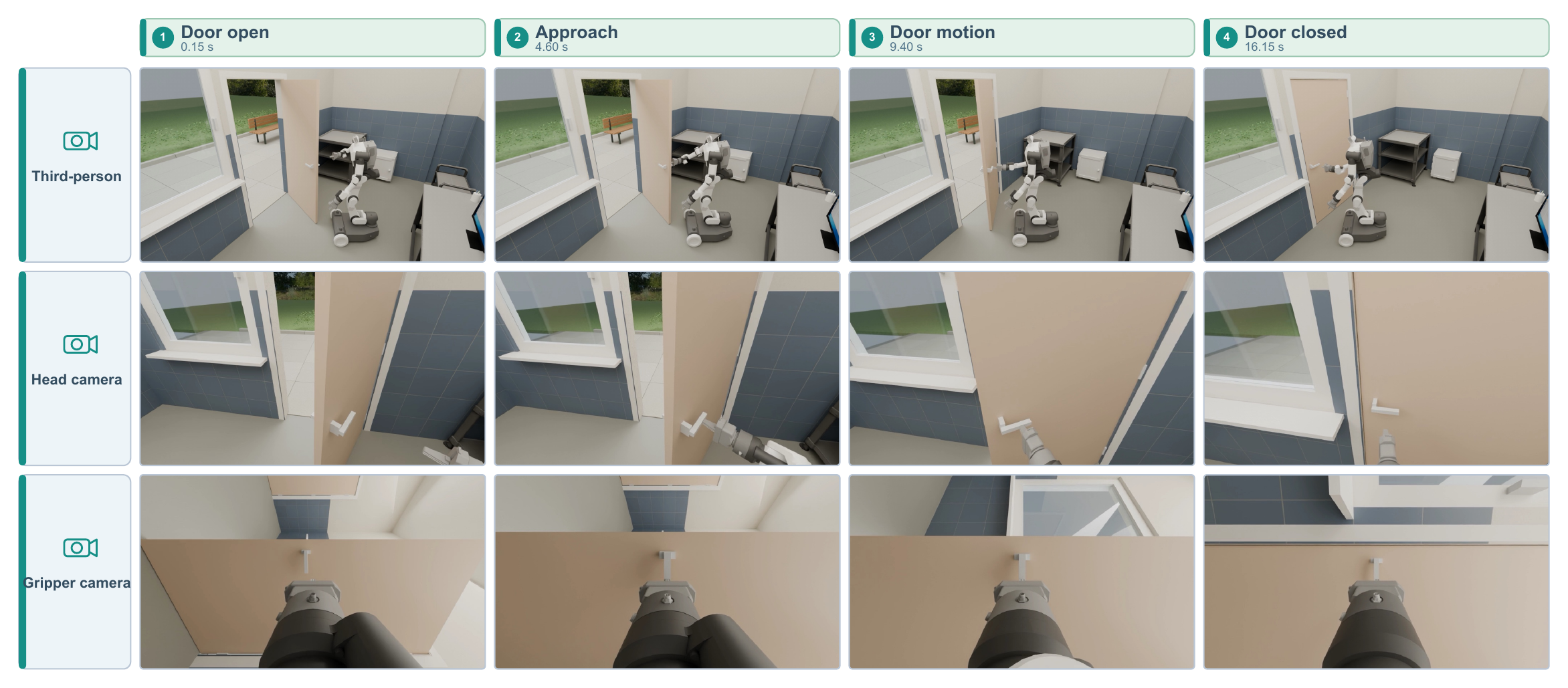}
\caption{\textbf{Articulated-door manipulation in a generated B243 interior.} Rows show synchronized third-person, head-camera, and gripper-camera views of the same RB-Y1 execution. Columns progress from the open door through approach and motion to the recorded closed state.}
\label{fig:supp-b243-door-video}
\end{visualplate}
\vspace{14pt}
\begin{visualplate}
\includegraphics[width=\textwidth]{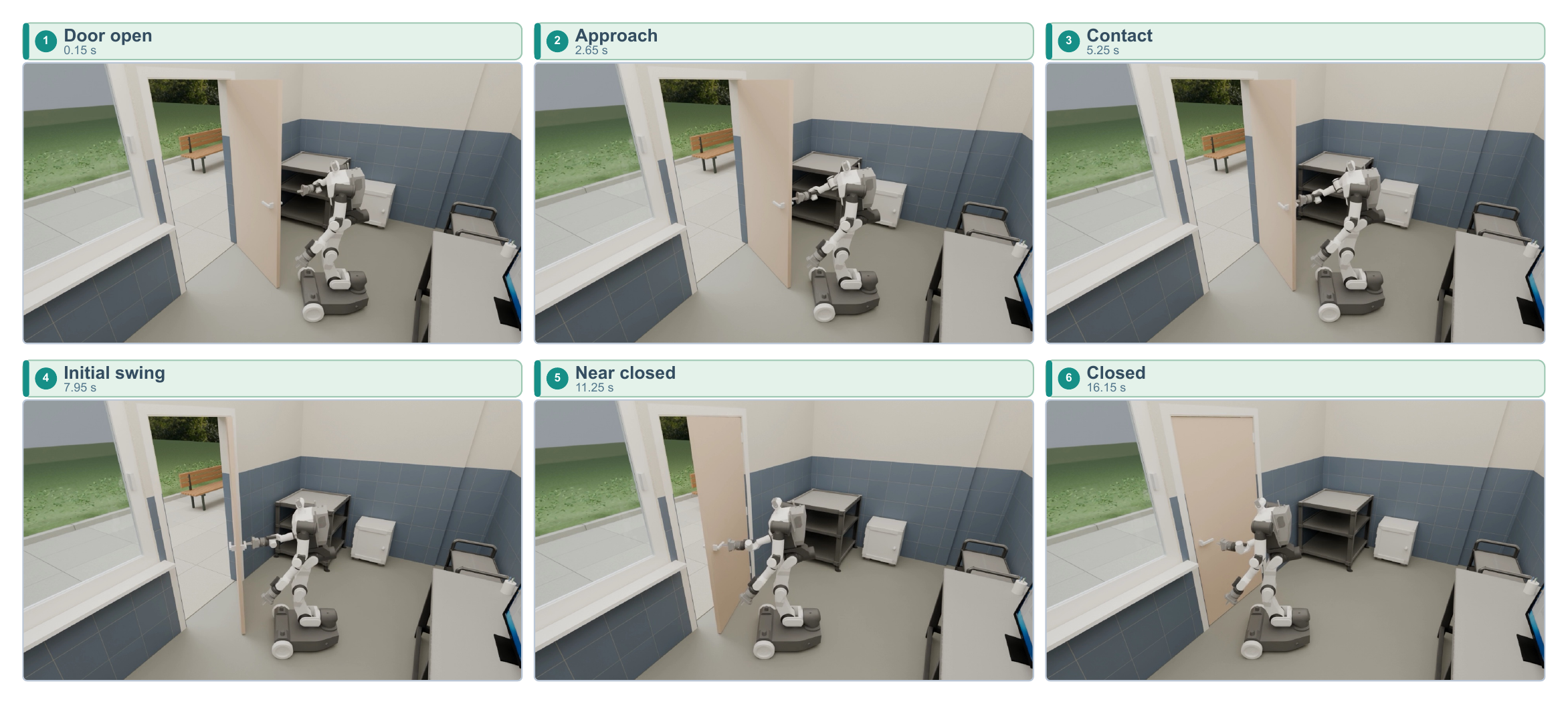}
\caption{\textbf{Closing the hinged door (Video~2).} The third-person view shows the approach, initial contact, door motion, and final position.}
\label{fig:supp-b243-door-progression}
\end{visualplate}

\clearpage
\visualheading{Object Pick-and-Place}{3}{008}
In the laboratory, \mbox{RB-Y1} grasps a pen cup on the bench and turns toward the trolley. The gripper camera follows the cup during transport. The third-person view shows the turn, the approach to the box, and the final position of the cup.
\medskip
\begin{visualplate}
\includegraphics[width=\textwidth]{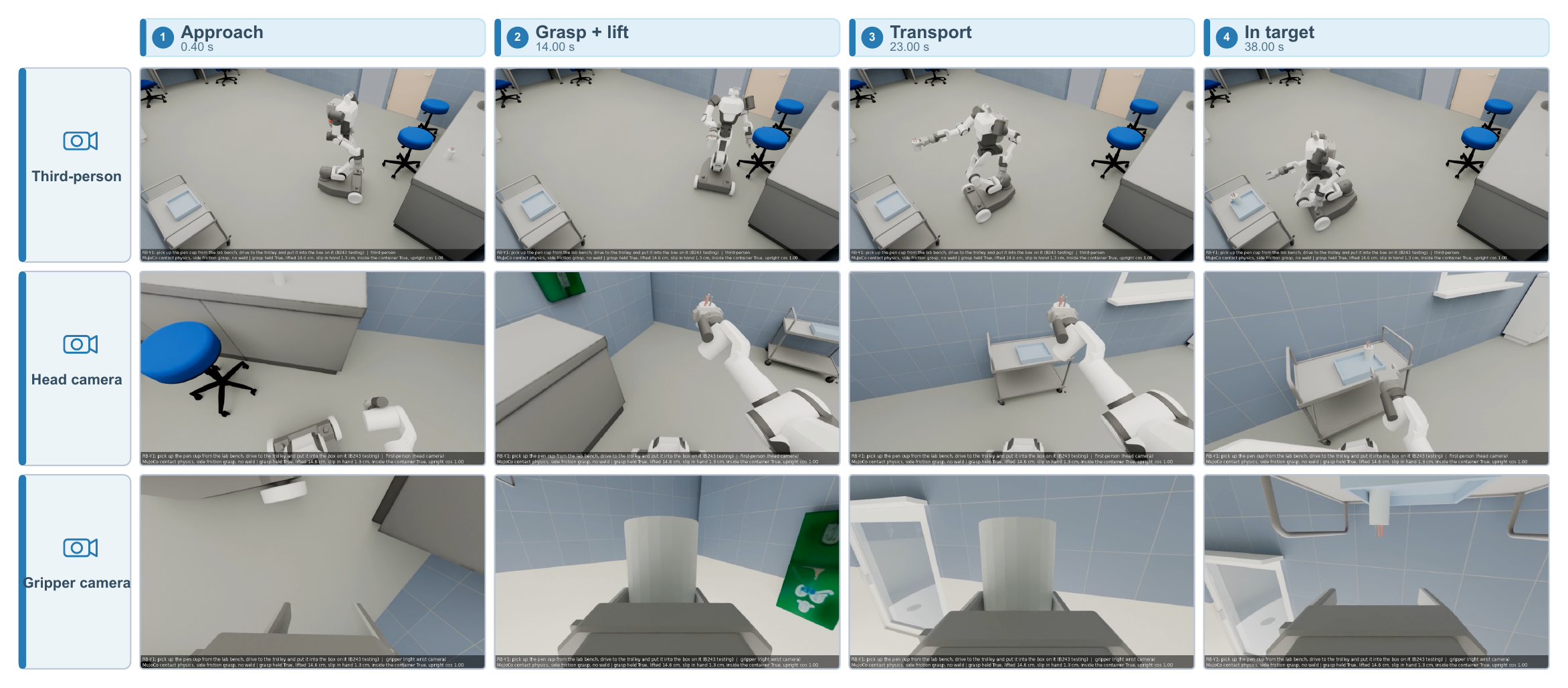}
\caption{\textbf{Object transfer in the B243 laboratory.} Synchronized views follow approach, grasp and lift, transport, and the recorded state with the pen cup inside the target box.}
\label{fig:supp-b243-pickplace-video}
\end{visualplate}
\vspace{14pt}
\begin{visualplate}
\includegraphics[width=\textwidth]{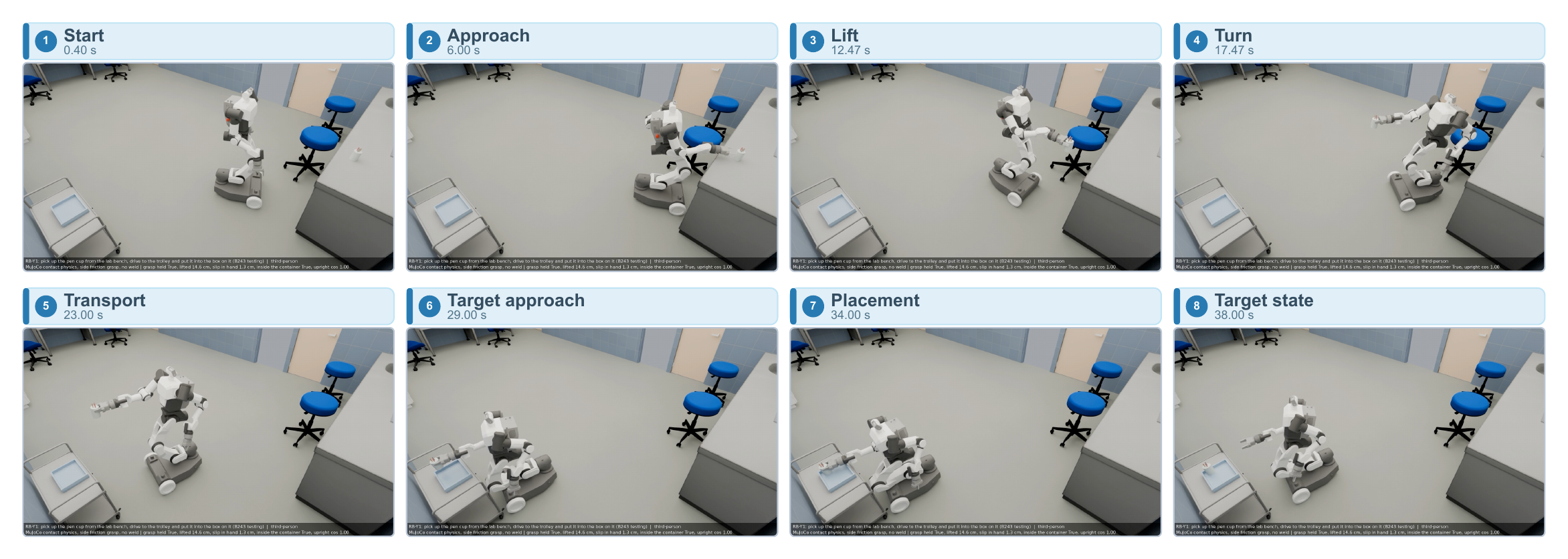}
\caption{\textbf{Moving a pen cup into a box (Video~3).} Eight third-person states follow the initial approach, lift, body turn, transport, target approach, placement, and recorded target state.}
\label{fig:supp-b243-pickplace-progression}
\end{visualplate}

\clearpage
\subsection{Autonomous B1605 Benchmark Output}
\label{sec:supp-visual-analysis}
Figure~\ref{fig:teaser} shows the exhibition building generated autonomously for CoReWorld/B1605 (\scenecase{042}).
Figures~\ref{fig:supp-cross-floor-components}--\ref{fig:supp-object-material-details} show its architecture, rooms, and individual object groups at larger scales.
For the architectural cutaways, we hide surrounding geometry to reveal the relationships between floors. The room views and detail crops show the corresponding interiors.

\paragraph{Cross-floor architectural components.}
Figure~\ref{fig:supp-cross-floor-components} connects a furnished second-storey axonometric view to three cross-floor components. The hall cutaway exposes the double-height volume, bridge, and curved glazed roof in one view. Separate lift and stair cutaways show how vertical circulation occupies several levels and meets the surrounding floor geometry.
\medskip
\begin{visualplate}
\includegraphics[width=\textwidth]{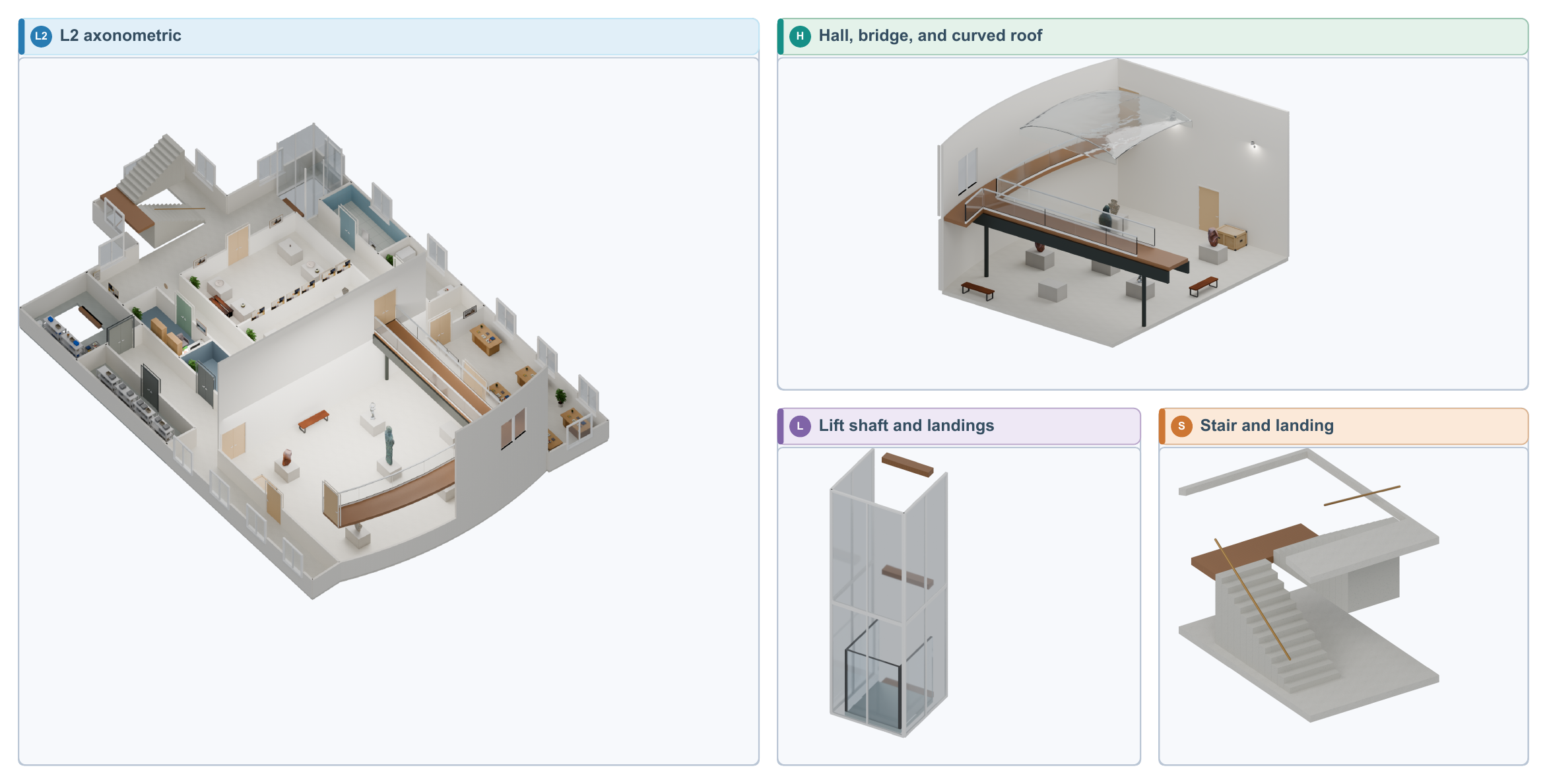}
\caption{\textbf{Cross-floor structure in B1605.} A second-storey axonometric view provides context for the double-height hall and bridge, the multi-level lift shaft and landings, and the stair connection. We hide surrounding surfaces in the cutaways.}
\label{fig:supp-cross-floor-components}
\end{visualplate}

\medskip
\paragraph{One structure, several layout constraints.}
The upper-level bridge must reach the prints gallery while leaving space for the sculpture below. The freight lift serves enclosed preparation rooms at both levels. Changing its shaft position alters the room boundaries available on both floors. These two examples illustrate the common configuration required by Eq.~\eqref{eq:coregen-shared}. In the original brief, six display plinths belong in the sculpture hall. Figure~\ref{fig:framework} moves that requirement to the history gallery to illustrate a room-level constraint separately from the hall geometry.

\paragraph{Rooms across levels.}
Figure~\ref{fig:supp-rooms-across-levels} shows four additional interiors. The L1 museum shop has central displays and stocked shelves. The education room contains groups of activity tables, and the washroom leaves access space around its fixtures. The L4 research library combines shelves, reading desks, and smaller tabletop objects.

\clearpage
\begin{visualplate}
\includegraphics[width=\textwidth]{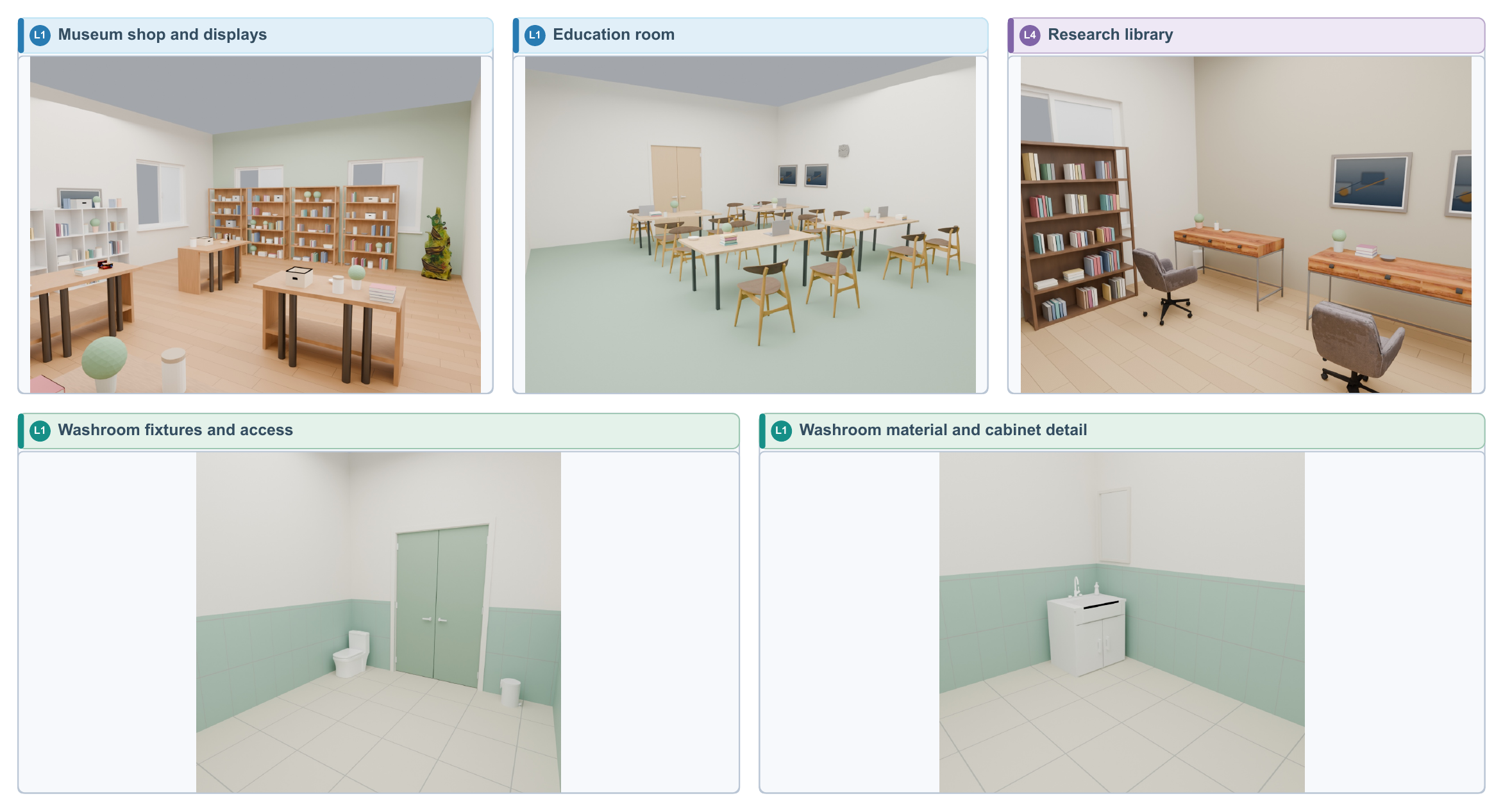}
\caption{\textbf{Room-scale furnishing across levels.} The top row shows the L1 museum shop and education room alongside the L4 library. The lower views show how the washroom fixtures meet the tiled walls.}
\label{fig:supp-rooms-across-levels}
\end{visualplate}
\medskip
\paragraph{Object groups and material details.}
Figure~\ref{fig:supp-object-material-details} shows how objects are grouped on display tables, shelves, and reading desks, as well as the placement of individual items inside articulated drawers.
\medskip
\begin{visualplate}
\includegraphics[width=\textwidth]{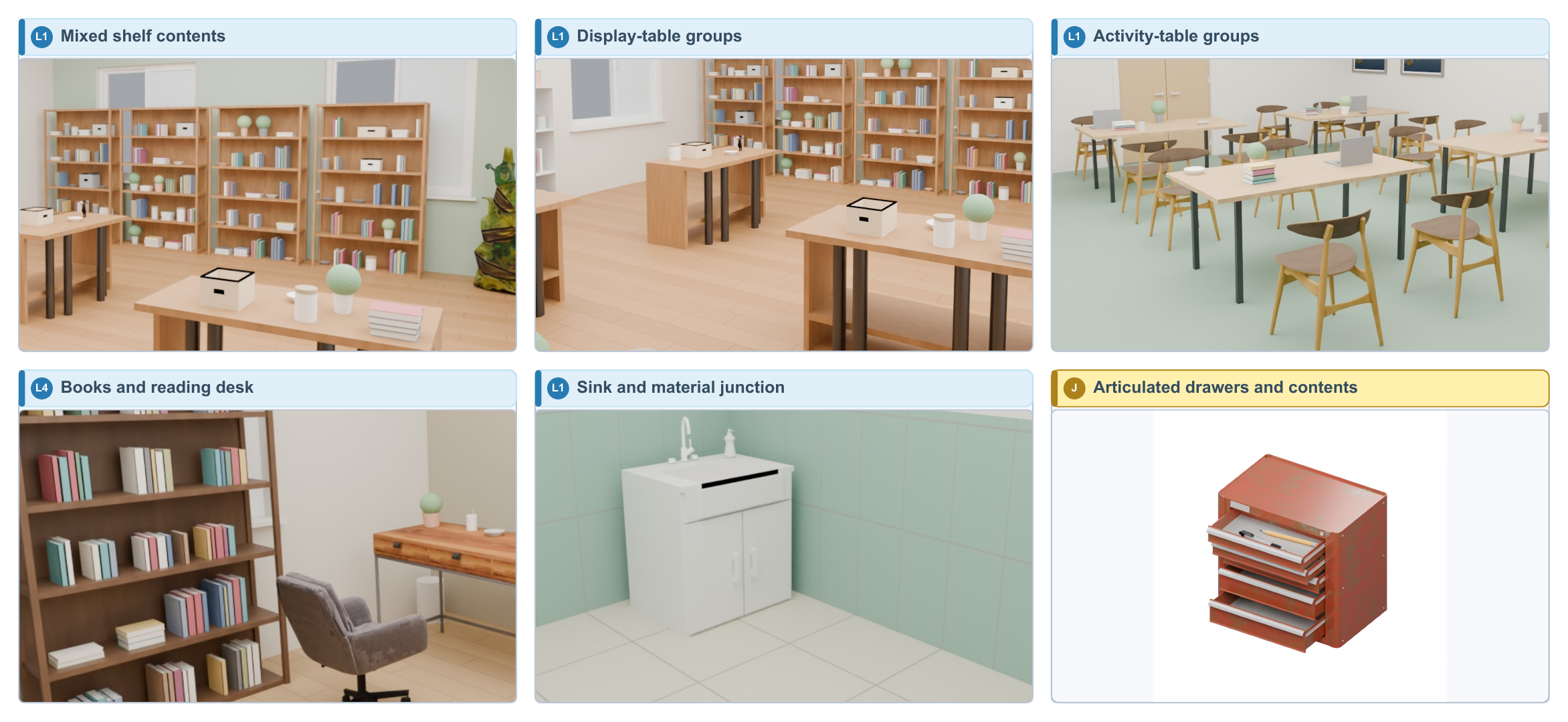}
\caption{\textbf{Object groups and materials in B1605.} The upper views show shelf displays and activity tables. The lower views show a reading desk, a sink, and an articulated cabinet with separate objects in its drawers.}
\label{fig:supp-object-material-details}
\end{visualplate}

\clearpage
\subsection{Continuous Building Walkthrough}
\label{sec:supp-walkthrough}
Video~1 follows a continuous camera route through the CoReWorld/B371 home (\scenecase{014} in Sec.~\ref{supp:complete_prompts}). The route begins in the private rooms, crosses the adjoining hall and bathroom, and continues through the shared dining and work area to the kitchen. The sequence shows the connections between furnished rooms on a single floor.

Figures~\ref{fig:supp-walkthrough-private} and~\ref{fig:supp-walkthrough-shared} sample twelve moments from the same uncut 49.709\,s recording. We show the private rooms and service areas first, followed by the shared spaces.
\bigskip
\begin{visualplate}
\includegraphics[width=\textwidth]{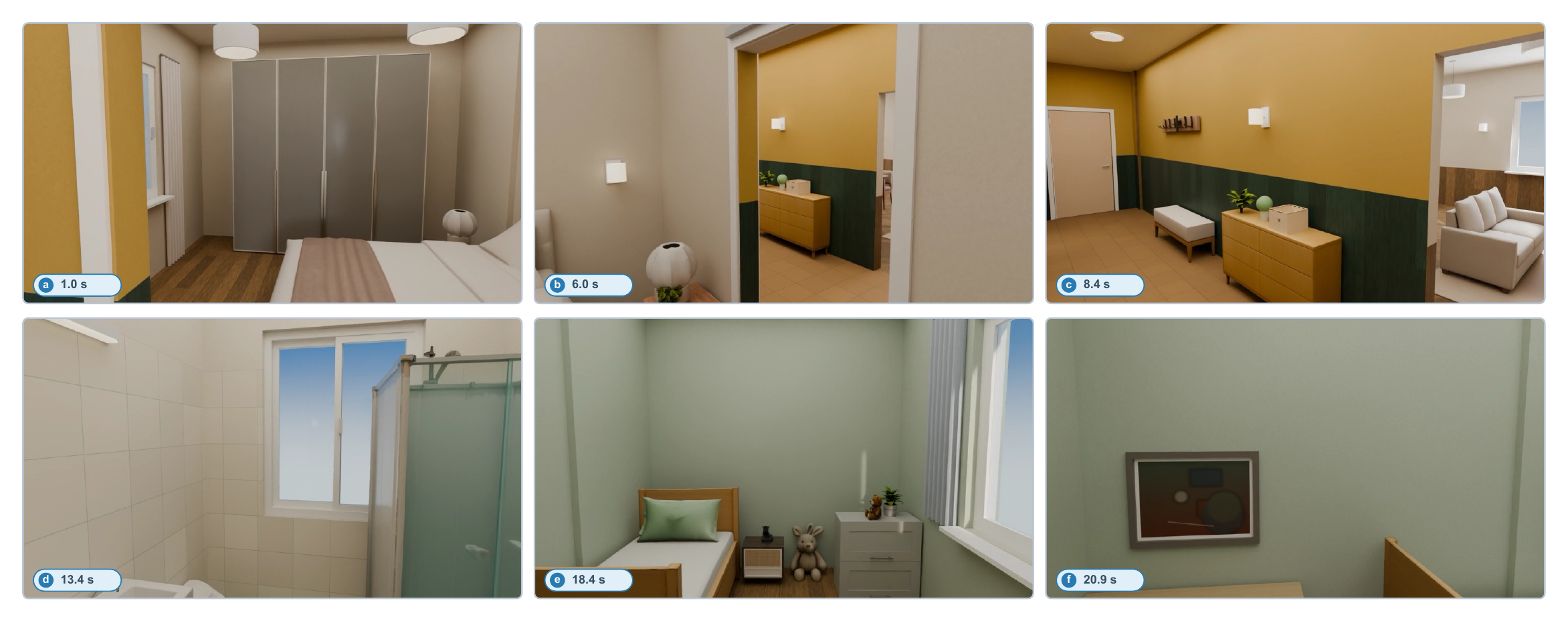}
\caption{\textbf{Native walkthrough, private and service segment.} Six frames follow the camera from the parents' bedroom through the adjoining hall and bathroom to the child's room. Times are measured from the start of the complete recording.}
\label{fig:supp-walkthrough-private}
\end{visualplate}
\vspace{14pt}
\begin{visualplate}
\includegraphics[width=\textwidth]{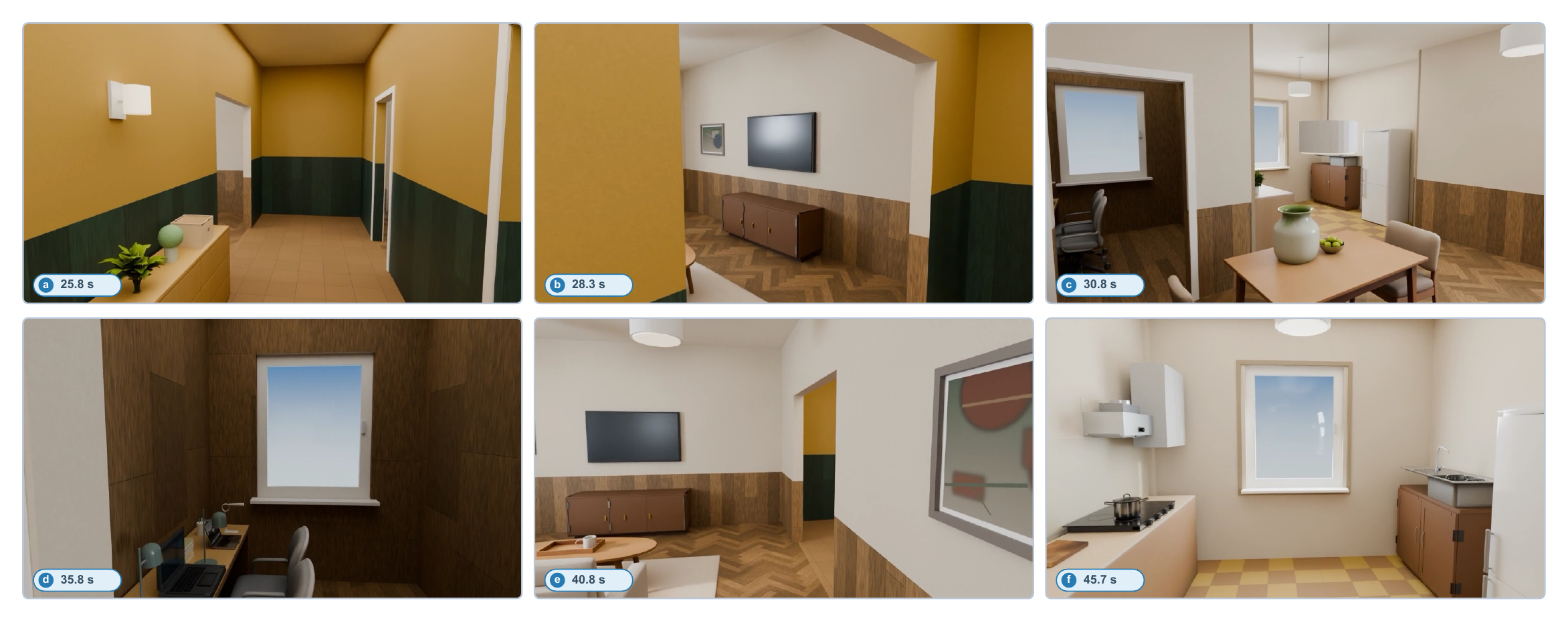}
\caption{\textbf{Native walkthrough, shared-space segment.} Six later frames continue through the hall, living and dining area, work nook, and kitchen. Together with Fig.~\ref{fig:supp-walkthrough-private}, they sample one continuous camera path.}
\label{fig:supp-walkthrough-shared}
\end{visualplate}
\twocolumn
\flushbottom

\clearpage
\section{Complete Evaluation Prompts}
\label{supp:complete_prompts}
We list the 100 original English prompts in evaluation order. Each entry identifies its source. For the 76 requests that cover more than one room, we append the italicized target instruction only when evaluating room-only methods.
\begingroup
\small
\setlength{\parskip}{.7pt plus .2pt}
\makeatletter
\renewcommand{\paragraph}{\@startsection{paragraph}{4}{0pt}{-12pt plus -1pt minus -1pt}{-0.55em}{\normalfont\small\bfseries}}
\makeatother

\subsection{CoReWorld Prompts}

\paragraph*{\protect\hypertarget{case.001}{}Case 001: CoReWorld/B030.} \textit{Single room.}
Design a single-storey place for quiet reflection, not dedicated to any one religion. It should allow solitude as well as a small group sitting quietly together, and leave people feeling a little more at ease when they go. Use a shallow continuous curved ceiling that descends toward the quiet sitting edges; its curve should not pick out a single front or ceremonial focus.

I'd like twelve light chairs that can form a loose circle, four individual floor cushions and two long benches, each about 2 m. A lockable storage space should hold the chairs or cushions not in use, without turning the quietest edge into a storage aisle. A low shelf for shoes and a simple water point can sit at arrival. Please avoid a permanent focal object that makes the place seem dedicated to a particular religion.

\par

\paragraph*{\protect\hypertarget{case.002}{}Case 002: CoReWorld/B041.} \textit{Single floor.}
Project: a single-storey community health station.
Everyday appointments and chronic-condition follow-ups overlap with scheduled vaccinations and talks. Many patients bring relatives.
The main problems are queues managed by shouting, staff taking detours and conversations lacking privacy. Please derive the spaces from the service process.

A small open-air court within the building would be valuable if waiting and health talks can borrow light from it. Keep clinical rooms on a continuous usable route around or beside it; the court is not a shortcut through private work. A modest L- or U-shaped footprint is fine if that is better than enclosing the whole site as a rectangle. Start with four 12\textendash{}14 m\textsuperscript{2} consultation rooms, an 18\textendash{}22 m\textsuperscript{2} vaccination room, a 30\textendash{}40 m\textsuperscript{2} health-talk room, 35\textendash{}45 m\textsuperscript{2} reception and waiting, 18\textendash{}22 m\textsuperscript{2} staff work, a 10 m\textsuperscript{2} store and separate small clean and used-item holding. Toilets and connecting space are additional; the courtyard is not part of the clinic's indoor usable area.

\noindent\textit{Room-only target instruction: Please generate the consultation room in this building.}

\par

\paragraph*{\protect\hypertarget{case.003}{}Case 003: CoReWorld/B071.} \textit{Multiple floors.}
Our family of five wants a two-storey home, about 180 m\textsuperscript{2}. The older family member dislikes stairs, the children need their own space, and we all want to meet naturally and eat together each day. Please decide which rooms belong on which floor. Keep the older relative\textquoteright{}s sleeping and washing spaces on the ground floor, together with the family table. Start the stair from a shared edge, and let it arrive upstairs at a landing outside the children\textquoteright{}s private rooms.

\noindent\textit{Room-only target instruction: Please generate the ground-floor sleeping room for the older relative in this building.}

\par

\paragraph*{\protect\hypertarget{case.004}{}Case 004: CoReWorld/B081.} \textit{Multiple floors.}
A small three-storey coworking building for independent professionals and small teams. Create gradations between public exchange and quiet work, with clear destinations for visitors. Floors can have different characters, but reaching one mustn't require crossing another team's workspace. Set the third floor back from the street-facing edge and keep the quietest work behind that setback. The shared landing should serve that floor directly before any team\textquoteright{}s door.

\noindent\textit{Room-only target instruction: Please generate the quiet work space on the third floor in this building.}

\par

\paragraph*{\protect\hypertarget{case.005}{}Case 005: CoReWorld/B095.} \textit{Multiple floors.}
I'd like a small three-storey museum with a gradually rising exhibition route that explains its theme, but with choices to reach a particular gallery without completing the whole route. Vary height and enclosure without sacrificing exhibit transport or staff's everyday routes to the visitor experience.

\noindent\textit{Room-only target instruction: Please generate the gallery in this building.}

\par

\paragraph*{\protect\hypertarget{case.006}{}Case 006: CoReWorld/B197.} \textit{Multiple floors.}
A group of small firms in Athens wants a new four-storey shared workplace. Teams vary in size and need open work areas, private calls, meetings and short informal conversations. Shaded outdoor terraces are welcome where they support daily breaks, but should not replace necessary indoor meeting or storage space. Some firms host visitors in the evening and others need a quiet secure working floor. Propose shared facilities and sensible closing boundaries; do not allocate one floor to each company automatically. Treat balcony proportions and facade rhythm as design choices to be coordinated with usable rooms. I would try a top-floor setback for one shaded break terrace, entered from a shared landing. Evening visitors can reach it without opening the quiet work area, and the setback must leave the indoor meeting room intact.

\noindent\textit{Room-only target instruction: Please generate the indoor meeting room in this building.}

\par

\paragraph*{\protect\hypertarget{case.007}{}Case 007: CoReWorld/B221.} \textit{Multiple floors.}
Design a four-storey, roughly fifty-room hotel with a series of courtyards and a gently curving shared lounge edge. Some upper links can cross a court, but guest rooms should remain comfortable and mostly regular. Breakfast, small exhibitions and evening conversation may overlap downstairs; guests need a quiet direct route home. Include linen, cleaning, staff and deliveries from the beginning. The hotel should work when no exhibition is on, not rely on art props to give empty circulation a purpose. Let the lounge curve around the arrival court and stop before the straight guest-room frontage. If an upper bridge is used there, let it meet the shared landing before the guest-room corridor; do not make it the only way back from breakfast.

\noindent\textit{Room-only target instruction: Please generate the guest room in this building.}

\par

\paragraph*{\protect\hypertarget{case.008}{}Case 008: CoReWorld/B243.} \textit{Single floor.}
Design a new single-storey water-testing and public-explanation centre with sample receiving, testing, reagent storage, a small exhibition and staff service access. Refrigerated samples, microscopes and reagent cabinets should be convenient for work; public screens must not occupy lab benches. Visitors arrive at the front, while samples and work waste have a suitable separate route. Keep boxes out of public waiting.

Allow sample receiving 12\textendash{}16 m\textsuperscript{2}, a 35\textendash{}45 m\textsuperscript{2} testing room, 8\textendash{}10 m\textsuperscript{2} controlled reagent storage, 20\textendash{}25 m\textsuperscript{2} public explanation and 12\textendash{}16 m\textsuperscript{2} staff support, plus washing and toilets. A received sample should not pass through the display area to enter testing. Public explanation may look into selected work, but visitors should have no reason to cross the controlled reagent threshold. One building with two short wings meeting at a supervised glazed edge could work: display on the public wing and testing on the other. Receive sample boxes at the outer end of the testing wing.

\noindent\textit{Room-only target instruction: Please generate the testing room in this building.}

\par

\paragraph*{\protect\hypertarget{case.009}{}Case 009: CoReWorld/B251.} \textit{Multiple floors.}
A community trust in Kathmandu is commissioning a new three-storey craft school around an outdoor working court. Ground-level work includes clay and larger materials; upper rooms support drawing, textiles and small-group teaching. Include a covered upper link between teaching wings so the court can remain open, but do not make that link the only way out of a room. Students sometimes display work to neighbours while classes continue. Please distinguish public visits, messy making and quiet study, and allow some workshops to combine. The project should feel locally rooted without copying a religious building or inventing ceremonial requirements.

\noindent\textit{Room-only target instruction: Please generate the ground-level clay-making space in this building.}

\par

\paragraph*{\protect\hypertarget{case.010}{}Case 010: CoReWorld/B265.} \textit{Multiple floors.}
Design a nine-storey engineering and design teaching building for about 700 learners. A few double-height project halls and upper review links can reveal work in progress, while classrooms, staff areas and quiet study stay complete. Models, material samples and equipment need a reliable handling route. Teaching should continue when one public demonstration opens, and a bridge should not be the only access to several unrelated rooms. Please propose a coherent area and course distribution.

\noindent\textit{Room-only target instruction: Please generate the double-height project hall in this building.}

\par

\paragraph*{\protect\hypertarget{case.011}{}Case 011: CoReWorld/B273.} \textit{Multiple floors.}
A four-storey market on a sloping urban site, with customer entrances from streets at two heights. A curved indoor market lane can rise in short stages through produce, prepared food and small independent shops. Keep a direct way to reach upper destinations and a separate practical replenishment network. Stalls and chilled displays must have workable backs, not just attractive fronts along the lane. Please avoid a single central void consuming all the best contiguous space.

\noindent\textit{Room-only target instruction: Please generate the small independent shop in this building.}

\par

\paragraph*{\protect\hypertarget{case.012}{}Case 012: CoReWorld/B311.} \textit{Multiple floors.}
Design an eight-storey hotel with around 110 rooms, an ordinary breakfast restaurant, small meeting facilities and staff support. Guests arrive at different times and some work from their rooms. Luggage, linen, cleaning and food deliveries should have useful holding places, not borrowed corners beside lifts. Bedroom floors can repeat, but allow several room types and a few accessible choices. Please keep the scale of the public facilities proportionate to the hotel.

\noindent\textit{Room-only target instruction: Please generate the hotel guest room in this building.}

\par

\paragraph*{\protect\hypertarget{case.013}{}Case 013: CoReWorld/B321.} \textit{Multiple floors.}
Please design a five-storey rehabilitation and day-activity centre. The ordinary consultation and rest rooms should have level floors, while one supervised movement sequence can use shallow changes in height linked by a continuous ramp. Give people a direct alternative when they do not want that exercise. The sequence may open beside a two-level social space, but quiet care must not become its spectator seating. Overnight accommodation is not needed.

\noindent\textit{Room-only target instruction: Please generate the consultation room in this building.}

\par

\paragraph*{\protect\hypertarget{case.014}{}Case 014: CoReWorld/B371.} \textit{Single floor.}
We need a compact one-storey home for two working parents and a young child. Please include a living room, kitchen, parents\textquoteright{} bedroom, child\textquoteright{}s bedroom, bathroom, and a small work nook. Keep some sightlines between shared areas and the child\textquoteright{}s room, while allowing bedrooms to feel private. Wall-mounted shelves and storage, plus a fold-down desk, would help keep the floor clear and make repairs straightforward. Think practical light-industrial details, not a showroom.

Use roughly 28\textendash{}34 m\textsuperscript{2} for living and dining, 9\textendash{}11 m\textsuperscript{2} kitchen, 13\textendash{}15 m\textsuperscript{2} parents' bedroom, 10\textendash{}12 m\textsuperscript{2} child's bedroom, 5\textendash{}6 m\textsuperscript{2} bathroom and a 5\textendash{}7 m\textsuperscript{2} work nook. A total usable area around 90\textendash{}105 m\textsuperscript{2} is a starting point, including everyday storage and routes. The work nook can be part of a larger shared space if it remains usable during homework and dinner, rather than automatically becoming an extra closed room. An L-shaped plan could put the two bedrooms in the short arm and the living and dining room in the long one. At the inside corner, a view towards the child's doorway is useful; a view straight to the bed is not.

\noindent\textit{Room-only target instruction: Please generate the living room in this building.}

\par

\paragraph*{\protect\hypertarget{case.015}{}Case 015: CoReWorld/B413.} \textit{Multiple floors.}
A seven-storey exhibition building that feels discovered rather than consumed in one prescribed circuit. Let a few broad curves in plan and section connect tall and intimate places, with local ramps where the change of level contributes to the story. Direct access should remain available. Installation and ordinary work cannot depend on pushing exhibits through visitors. Please derive a coherent programme and avoid turning all seven floors into one uninterrupted spiral. Put the main double-height exhibition space on the third and fourth floors. On the fourth floor, a level bridge gallery should link the public stair landing to a smaller gallery across that opening. Visitors taking the direct route can reach it without following the curving ramp, and the bridge structure stays clear of the tall work below.

\noindent\textit{Room-only target instruction: Please generate the main double-height exhibition space spanning the third and fourth floors in this building.}

\par

\paragraph*{\protect\hypertarget{case.016}{}Case 016: CoReWorld/B476.} \textit{Multiple floors.}
We want a cycling stop that feels like a useful house along the route. It will mainly have two storeys, although the site has not been chosen. A rider may only need water or a quick adjustment; another may stay to rest while a friend asks about the next section of the journey. Repair and advice can be close, but a bicycle being wheeled in should not pass between people who have already sat down.

Wall brackets, hooks beneath the eaves and storage at different heights can help keep wet coats, tools and bags in order. Please give the things used most often a convenient place near the task. Staff should not climb upstairs every time someone needs a common tool, and people who find floor changes difficult should get the quick public service near arrival.

Some other activities and staff work can go upstairs, with a clear accessible connection. Local changes in level may help distinguish arrival and longer stays, provided there is an easy everyday route and the bicycle handling still makes sense. We are not asking for a grand route through the whole building.

Start modestly, but leave a sensible place for a small later service addition. It should join the daily operation without taking over the only entrance. We would like ordinary materials that can take muddy shoes, repeated cleaning and occasional repair, with enough warmth that locals also feel welcome to pause.

\noindent\textit{Room-only target instruction: Please generate the bicycle repair space in this building.}

\par

\paragraph*{\protect\hypertarget{case.017}{}Case 017: CoReWorld/B487.} \textit{Multiple floors.}
Design an eight-storey performing-arts building with a main theatre, a small experimental venue, rehearsal, education and backstage support. The main audience and stage volumes occupy different height bands, with selected curved interior surfaces if useful. Please keep loading, performers and public journeys coherent, and fit ordinary rooms into complete usable areas. A successful building should support daily rehearsals and classes as well as the major evening show.

\noindent\textit{Room-only target instruction: Please generate the main theatre in this building.}

\par

\paragraph*{\protect\hypertarget{case.018}{}Case 018: CoReWorld/B514.} \textit{Multiple floors.}
I'd like a five-storey public building where science demonstrations, art, making and discussion inform one another. A gently curving shared ramp could rise locally around a display open through two storeys, but visitors should also find short paths to ordinary workshops and quiet rooms. Some places invite participation and others need enclosure. Develop the programme and spatial sequence together; I don't want a predetermined central atrium or every room following the same curve. Explain the main trade-offs rather than prescribe a complicated shape everywhere. If the display ramp is used, let the ceiling rise over its turning part and fall back at the level doorway to the quiet rooms. Keep the low edge out of the walking headroom and give the workshops a direct approach from that floor.

\noindent\textit{Room-only target instruction: Please generate the workshop in this building.}

\par

\paragraph*{\protect\hypertarget{case.019}{}Case 019: CoReWorld/B626.} \textit{Multiple floors.}
We need a five-storey discovery centre for children and accompanying adults, with about 300 visitors on a busy afternoon. Learning rooms can stay regular, joined by a few split-level shared places and short bridges around a courtyard. A child should understand where an activity is without every room being visible from everywhere. Include making, reading, performance and quiet retreat, with usable storage and family support. Views must be backed by actual access and manageable supervision.

\noindent\textit{Room-only target instruction: Please generate the learning room in this building.}

\par

\paragraph*{\protect\hypertarget{case.020}{}Case 020: CoReWorld/B629.} \textit{Multiple floors.}
I'd like a ten-storey public arts building with an interior sequence that changes from generous to intimate, sometimes curving in plan and sometimes in section. Local ramps or broad stepped places may connect selected levels, alongside straightforward accessible routes. Please propose activities that make those spaces worth using, including practical work and support. I want a diverse, inhabitable building, not a single giant spiral or a collection of sculptural leftovers.

\noindent\textit{Room-only target instruction: Please generate the practical work space in this building.}

\par

\paragraph*{\protect\hypertarget{case.021}{}Case 021: CoReWorld/B975.} \textit{Multiple floors.}
A multistorey fresh market like an unfolding street, not all stalls compressed onto one plane. Multiple entry heights and continuous ascent reveal produce, tasting and exchange, with local voids connecting floors, not every activity a performance. Wet goods, customers, replenishment and cleaning need rhythms not squeezed by queues. About 1,800 m\textsuperscript{2} usable area, including roughly 120 m\textsuperscript{2} seasonal distribution/sorting, with the rest arranged relationally. Exploratory and adaptable to seasonal abundance, without producers competing with shoppers over one narrow path.

\noindent\textit{Room-only target instruction: Please generate the seasonal distribution and sorting space in this building.}

\par

\paragraph*{\protect\hypertarget{case.022}{}Case 022: CoReWorld/B982.} \textit{Multiple floors.}
Plan a community innovation building with a low street wing and a higher park wing, provisionally three or four storeys. The floor slabs need not align; connect selected shared levels with bridges or platforms. Company teams work during the day and neighbours test ideas later. Both are everyday users, rather than one group touring the other's workplace.
Public users should reach shared facilities independently, without crossing quiet projects. Materials and equipment need reliable routes. A locally tall making space lets people above see the work, while meeting rooms, offices, stores and support remain complete. We would like a light, artistic character and the ability to operate only part of the building. We would prefer more than one bridge, with connections distributed so the building does not depend on a single crossing. Please suggest the area without assuming equal floors.
Where the tall making space passes through an upper level, it takes the place of rooms there. Bridges should occupy only the crossings that are needed. Ordinary upper workrooms still need daylight and continuous floors. A view of an activity does not establish access or safety for public users, staff or maintenance.

\noindent\textit{Room-only target instruction: Please generate the locally tall making space in this building.}

\par

\paragraph*{\protect\hypertarget{case.023}{}Case 023: CoReWorld/B1049.} \textit{Multiple floors.}
We are building a self-storage facility on a site that falls towards a lower side road. Use three occupied levels: a basement loading and storage level, a street-level reception floor, and one upper storage floor. Customers rent individually lockable units and move their own household goods; staff do not pick orders from a common stock.

Public reception has its own entrance from the upper street. The lower road should reach the basement loading entrance directly. A goods lift connects that loading level to the upper storage floor only, with no goods-lift stop in the reception floor. A separate passenger lift serves all three levels so customers can register and reach their units by a step-free pedestrian route without using the vehicle approach. Give trolleys places to wait clear of unit doors and lift entrances. Reception can close while authorised customers continue to use the storage areas; the staff office and records remain outside that customer route.

\noindent\textit{Room-only target instruction: Please generate the individually lockable self-storage unit in this building.}

\par

\paragraph*{\protect\hypertarget{case.024}{}Case 024: CoReWorld/B1066.} \textit{Single floor.}
A new single-storey municipal maintenance building will serve street and park crews. Early departures need tools, supplies and a briefing point close to the vehicle bays. Later, a wet crew may return while another prepares to leave. Give muddy tools and rainwear a route to washing and drying that does not cross the clean kit being issued for the next job.

The briefing room can become a break room between departures, but shift handover should still have a place when others are eating. Provide lockers, toilets, a small repair bench and separate places for usable stock and items waiting for repair. On rainy days, staff should be able to unload tools under cover before entering the building. Keep the programme to this one operations building; the streets, parks and any external storage yard are not part of the design. Project a cantilevered roof from the building over the return unloading bay. Keep its outer edge free of posts where wet tools pass from a vehicle to the wash door.

\noindent\textit{Room-only target instruction: Please generate the briefing room that also serves as a break room in this building.}

\par

\paragraph*{\protect\hypertarget{case.025}{}Case 025: CoReWorld/B1082.} \textit{Single floor.}
Our portrait and small-product photography business needs one new single-storey building. Keep a daylight studio with north-facing side windows and a separate studio that can be blacked out for controlled lighting. Adjustable external shading should let the daylight room soften glare without closing every window behind an opaque panel. Give the blackout studio a higher clear ceiling than the shared preparation area for the lighting rig. Keep that extra height inside the studio, behind the light-lock at the entrance.

The two studios may be booked at the same time. A client changing clothes or choosing images should not have to walk through the other shoot. Connect preparation, private changing and image selection to both studios, with an equipment route from delivery to storage that avoids the waiting seats. Background rolls and light stands must be put away without blocking the blackout room's entrance; opening that entrance should not spill daylight directly onto its set. We want to change lighting conditions without rebuilding the customer journey for each booking.

\noindent\textit{Room-only target instruction: Please generate the blackout photography studio in this building.}

\par

\paragraph*{\protect\hypertarget{case.026}{}Case 026: CoReWorld/B1087.} \textit{Multiple floors.}
We are building a family house on a narrow plot between neighbours. The two long side walls lie on the plot boundaries and must have no windows or other openings. Count three occupied levels altogether: one basement for a quiet study and laundry, a ground floor for cooking and shared living, and one upper bedroom floor. There is no mezzanine.

The basement study is used during the day, so give it daylight from a rear lightwell rather than treating it as a windowless store. The lightwell must remain open to the sky; do not cover it with the ground-floor extension. Upstairs, place bedrooms where front or rear windows can serve them without claiming an opening through a neighbour's boundary. Coming down to do laundry should not require crossing the person working in the study. We would rather adjust room proportions than invent side windows that the site cannot have.

\noindent\textit{Room-only target instruction: Please generate the quiet basement study in this building.}

\par

\paragraph*{\protect\hypertarget{case.027}{}Case 027: CoReWorld/B1092.} \textit{Multiple floors.}
We are planning one new three-storey collective shop for small independent retailers. The public browsing route should use escalators between the sales floors, with places to pause at displays before continuing. Someone collecting a reserved item from an upper-floor shop should also be able to go directly by lift or stair without following that browsing route. Both choices should begin at an understandable entrance, not at an unmarked service door.

Arrange stock receiving, a goods lift and back-of-shop access so staff taking cartons upstairs do not push through people standing at the escalator landings. Checkout queues and temporary promotions must not take over those landings either. A stopped escalator should not make an open sales floor unreachable: the direct visitor route must remain usable while it is serviced. Keep shared stock facilities distinct from each retailer's own cupboards, so the easy public walk does not conceal a confusing working layout.

\noindent\textit{Room-only target instruction: Please generate the upper-floor retail shop in this building.}

\par

\paragraph*{\protect\hypertarget{case.028}{}Case 028: CoReWorld/B1102.} \textit{Multiple floors.}
Design one new three-storey laboratory for routine water and soil sample testing. Receive and prepare samples on the ground floor, analyse them above, and place records and staff work on the top floor. Labels, pending samples and completed results should move through an understandable sequence without visitors wandering through bench work.

Reserve one continuous service shaft along the east edge, serving all three floors. Its inspection panels should open from a staff service corridor on each level, not over active sample benches. Technicians need room there for tools and a removed component, while laboratory staff can still reach their ordinary rooms. A pump or control unit being replaced should leave by that service route without being carried across the public sample handover counter. Coordinate storage with the inspection positions; a shaft shown on the plan is not useful if every panel is covered by cupboards.

\noindent\textit{Room-only target instruction: Please generate the sample analysis space above the ground floor in this building.}

\par

\paragraph*{\protect\hypertarget{case.029}{}Case 029: CoReWorld/B1104.} \textit{Single floor.}
Our collective makes mixed-material objects and exhibition prototypes. We want one new single-storey workshop with an enclosed quiet room placed entirely inside the larger shared making hall. The quiet room is for drawing, checking an idea or a short private discussion; it is on the same floor as the hall, and its roof is not another usable level. Give the inner room a simple rectangular plan. Put the entrance lobby on its short end and reserve one long face for the controllable view back to the hall.

Give the room a small shared entrance lobby where someone can put down materials and pause before going in, rather than opening its door between the busy ends of two workbenches. A maker should be able to leave an unfinished object in a stable place in the hall and step inside without forcing everyone else to stop. Keep the route from the building entrance to the inner room clear of cutting and assembly work. Inside, the view back to the hall can be controlled by the person using the room; quiet withdrawal should not mean becoming unreachable.

\noindent\textit{Room-only target instruction: Please generate the enclosed quiet room inside the making hall in this building.}

\par

\paragraph*{\protect\hypertarget{case.030}{}Case 030: CoReWorld/B1306.} \textit{Multiple floors.}
Design one new community badminton building with two occupied levels in total: the ground floor and a partial viewing mezzanine. Keep the playing rectangles beneath a high ceiling, with changing and equipment storage beside them. Give the viewing gallery a gentle curve so waiting families can look towards different courts without all gathering at one corner.

The gallery edge should cantilever over the waiting strip below, supported from the changing-room block behind it; no supports may intrude into the playing areas. Keep the mezzanine outside the clear playing volumes. Its stair should begin on the entrance side, separate from players moving between changing and the courts. People who cannot use stairs must also reach the viewing level. The whole building should work when a lesson ends and the next players arrive, with spectators able to leave without turning the changing-room approach into their queue.

\noindent\textit{Room-only target instruction: Please generate the badminton playing hall in this building.}

\par

\paragraph*{\protect\hypertarget{case.031}{}Case 031: CoReWorld/B1312.} \textit{Multiple floors.}
We want one four-storey community swimming and fitness building. The broad ground-level podium contains the pool hall, changing, pool plant and reception. One compact tower above its dry service end contains three further floors for resistance training, stretching and staff support. Keep the tower's occupied floors out of the pool hall's volume.

Give the pool hall a high barrel-vaulted interior, with lower ordinary ceilings over changing and service rooms. From reception, people going to an upper fitness session should find a dry vertical route without crossing the pool deck or swimmers' changing sequence. The swimming part may close for cleaning while an upstairs class continues, so the dry arrival and its necessary support must still work. Maintenance reaches the plant from the service side; a public trip upstairs should not go through that working entrance.

\noindent\textit{Room-only target instruction: Please generate the pool hall in this building.}

\par

\paragraph*{\protect\hypertarget{case.032}{}Case 032: CoReWorld/B1363.} \textit{Multiple floors.}
Families visit our columbarium in different ways. Some go straight to a familiar niche; others take time to walk before stopping. Please design one new building with two occupied floors of niche rooms and a small room for a family gathering.

An internal ramp should curve in plan between the two floors, offering a slow walking route with places to pause clear of the moving line. Keep the niche rooms and the spaces immediately in front of the niches level. The ramp should not make someone stand on a slope to read a name or place flowers. A passenger lift and a direct stair should also reach both floors from reception.

An appointment to place an urn may temporarily close one niche room while ordinary visits continue elsewhere. Staff need a place for the urn and its records, and a route for the tools used to open and close that niche. Closing the room must not cut the only connection to the other floor. Let a family wait privately until the room is ready, without holding up people who came for a brief visit.

\noindent\textit{Room-only target instruction: Please generate the niche room in this building.}

\par

\paragraph*{\protect\hypertarget{case.033}{}Case 033: CoReWorld/B1367.} \textit{Multiple floors.}
Our new fire station will have three stacked storeys: vehicles and equipment return below, offices and training in the middle, and duty rest and a kitchen at the top. Give the vehicle storey a greater floor-to-floor height than the office storey above it. Keep complete floors over the bays; the extra height belongs to the ground storey, not a void through the office floor. The internal stair should land beside dry, ready equipment, while returning wet gear goes first to cleaning. Sleeping staff and people leaving a training session should reach that stair without walking through one another's rooms.

\noindent\textit{Room-only target instruction: Please generate the top-floor duty rest space in this building.}

\par

\paragraph*{\protect\hypertarget{case.034}{}Case 034: CoReWorld/B1371.} \textit{Multiple floors.}
Our propagation house is for the horticultural team, with no public gallery. Plan one new building with a main growing floor and a partial mezzanine for records, staff discussion and light supplies: two occupied levels altogether.

The greenhouse roof should rise in a smooth curve over the taller plants. Put the mezzanine above the dry preparation and storage strip at one edge, leaving the planted part open to the roof and its daylight. A young specimen must not become trapped under the mezzanine as it grows. Plants in large pots still need to reach the work door for repotting or removal. Keep that route clear of the mezzanine stair and supports, and give the team a way to reach roof shading and vents for maintenance. Growing benches and watering stay below; staff should not carry wet pots upstairs merely because the records are there. The horticulturists will set the plants' growing conditions.

\noindent\textit{Room-only target instruction: Please generate the main growing space in this building.}

\par

\paragraph*{\protect\hypertarget{case.035}{}Case 035: CoReWorld/B1381.} \textit{Multiple floors.}
One new two-storey relief building will support households after a local disaster. The upper street reaches advice, private conversations and a short waiting area; the lower road reaches the supplies store and collection counter. People needing only basic supplies should be able to collect them at the lower entrance without first attending an upstairs interview.

Use a curved internal ramp to connect the two public levels, with a passenger lift as a direct alternative. Someone coming down after a conversation can collect a bag and leave by the lower door, rather than carrying it back up the same route. Keep the whole ramp clear of waiting seats and supply stacks. Volunteers receiving cartons from the lower service side need to replenish the counter without crossing the place where families discuss personal needs. Provide toilets and a small staff break room that remain reachable from either public level.

\noindent\textit{Room-only target instruction: Please generate the supplies store in this building.}

\par

\paragraph*{\protect\hypertarget{case.036}{}Case 036: CoReWorld/B1385.} \textit{Multiple floors.}
One new hospital building should combine acute inpatient care and scheduled outpatient clinics. Count six occupied levels altogether: a broad two-storey podium, with a single ward tower occupying four further levels above it. Ground-level reception, waiting and consultation serve the outpatient clinics; the second podium level contains assessment rooms and clinical support shared with the wards.

Give the podium's street-facing wall a broad concave curve to mark outpatient arrival. Behind that public edge, keep a direct route between the ward lift and the shared clinical rooms, with ordinary straight approaches for occupied beds. The curve must not push a clinical doorway into the outpatient waiting area.

When public clinics close, ward patients and staff must still reach the shared assessment rooms. A lift for occupied beds should serve ground-level admission, the shared clinical level and every ward floor. Each ward needs patient rooms, a care base, clean supplies and a separate place for used materials. Meal and linen carts need holding beside service receiving and a route upstairs that does not use the public waiting space.

\noindent\textit{Room-only target instruction: Please generate the patient room in this building.}

\par

\paragraph*{\protect\hypertarget{case.037}{}Case 037: CoReWorld/B1441.} \textit{Multiple floors.}
Design one covered recycling-reception building on a sloping site, with two occupied levels. Residents enter from the upper road onto a curved unloading gallery; separate containers stand below its open edge on the staff service floor. The gallery should follow the receiving bays without making the containers themselves curved. A lower service door lets staff remove a full container along a straight path and put an empty one back.

When one container is being changed, its public bay must close while the remaining bays stay reachable. A resident should not have to walk through that closed bay to leave. Keep the lower container-handling route outside public circulation, with staff washing and records accessible from the service side. Limit the programme to this building and its door approaches.

\noindent\textit{Room-only target instruction: Please generate the lower-floor container-handling space in this building.}

\par

\paragraph*{\protect\hypertarget{case.038}{}Case 038: CoReWorld/B1446.} \textit{Multiple floors.}
Plan one new two-storey regional airport terminal with two wings joined at ground level. An enclosed upper bridge links their departure lounges across an opening above the main public hall. Let the bridge's outer wall bow outward in plan, but keep its horizontal moving walkway straight. Fit the walking lane and waiting space at both belt ends within that changing-width enclosure; do not bend the machine to follow the wall. The level walking lane must still connect the lounges when the moving walkway is closed for service. Maintenance access at its ends should not close that lane or leave passengers waiting on the bridge's narrowest part.

\noindent\textit{Room-only target instruction: Please generate the departure lounge in this building.}

\par

\paragraph*{\protect\hypertarget{case.039}{}Case 039: CoReWorld/B1458.} \textit{Single room.}
A new single-storey shared repair workshop should have a shallow bowl-shaped hollow in its floor for briefings and showing a small repair to colleagues. Use a smooth concave floor section, with no seating steps. The centre is lower than the level workshop floor around it, and the curved transition should be broad enough to use as floor rather than a decorative groove. Keep ordinary repair benches on the level perimeter. The hollow should make a small gathering feel held together without enclosing it in a separate room.

\par

\paragraph*{\protect\hypertarget{case.040}{}Case 040: CoReWorld/B1520.} \textit{Multiple floors.}
Design one new three-storey apartment building with horizontal, elliptical floor plates. Turn the long axis a little at each successive floor, and join their outlines with a smoothly twisting outer wall. Keep the stair-and-lift core in the same position and orientation on all three floors.

Each home needs usable bedrooms, living, cooking and washing spaces, with its own entrance from common circulation. Check the changing depth between the fixed core and the outer wall on every floor; a workable room below does not mean the same partition will work above. Windows should belong to the rooms behind them. Choose the amount of rotation and the dwelling mix together, while keeping the living floors level.

\noindent\textit{Room-only target instruction: Please generate the bedroom in an apartment in this building.}

\par

\paragraph*{\protect\hypertarget{case.041}{}Case 041: CoReWorld/B1603.} \textit{Multiple floors.}
We need a three-storey choir rehearsal building. Think of one shared rehearsal room for 48 singers extending across the ground and middle storeys, with a curved ceiling that rises towards the far end of the room. It should be possible for eight singers to sing from the upper gallery and be heard from above in the room below. The gallery is an occupied viewing and singing edge, reached from the middle-storey landing. Stop the middle floor at this edge and keep the uppermost teaching floor and its four small music rooms complete.

Fit 48 movable chairs and 24 folding music stands, with two usable layouts. In rehearsal the chairs form a shallow horseshoe around a piano; for an informal concert the piano stays in place and the chairs turn towards the far wall. Keep its 1.5 by 1.6 metre parked footprint clear of both the adjacent piano-store door and the side passage in either layout. Eight additional seats on the gallery sit outside the through-route between the stair landing and the teaching wing.

When practice runs upstairs and a guest group arrives downstairs, let the latter find coat storage and their own briefing room off the entrance. Doors to the enclosed practice rooms should stay closed so the effects of singing in the hall and singing in the smaller rooms remain distinct. The curved ceiling should help distinguish the collective overhead voices from spoken instructions at the lower level.

\noindent\textit{Room-only target instruction: Please generate the shared choir rehearsal room in this building.}

\par

\paragraph*{\protect\hypertarget{case.042}{}Case 042: CoReWorld/B1605.} \textit{Multiple floors.}
Plan a four-storey exhibition building with a double-height sculpture room connecting the second and third storeys. Its visible wall curves gently in plan and leads visitors from the smaller, low entry room to a high rooflight above the centre of the sculpture room. Keep an upper opening along the curved wall and a level bridge to the third-storey prints gallery. Provide a direct route by passenger lift and landing that works when the bridge closes. The prints gallery needs about 95 square metres of uninterrupted floor. Leave another 45-square-metre quiet room to one side of it and keep the fourth-storey workrooms on a complete floor set back from the sculpture rooflight.

Fit six 1.2 by 0.8 metre display plinths and two movable benches in the sculpture room. Leave a level staging spot beside the lower service door for one 0.9 by 1.4 metre display crate. A 2.8-metre-tall work must turn in place at two alternative plinth locations without hitting the bridge or the rooflight shade. Put the light-sensitive work in the third-storey prints room and keep the rooflight glare off its display faces.

At one end, the freight lift must land in an enclosed preparation room on the second and third storeys. During installation a visiting group can still use the small exhibit room, lift and prints gallery, and the delivery crew can move a crate to the sculpture room without taking the public bridge. While rooflight blinds are being changed, close the zone under them and keep both upper rooms reachable.

\noindent\textit{Room-only target instruction: Please generate the double-height sculpture room spanning the second and third storeys in this building.}

\par

\paragraph*{\protect\hypertarget{case.043}{}Case 043: CoReWorld/B1622.} \textit{Multiple floors.}
Design a four-storey hostel for walking groups. From the covered arrival porch, guests should first pass under a low ceiling at the boot racks and then enter a common room that is open through storeys one and two. A broad vaulted ceiling may help people read the tall room as a place to stop; keep the outside wall of the second-storey bunk rooms straight so their beds fit without angled gaps. Frame a view of the entrance porch from a short gallery at the edge of the opening.

Allow 36 beds in all, including at least one six-bed dormitory on the arrival storey. Set six two-person tables in the common room and leave one clear side along the luggage route. Provide eight 1.2-metre boot racks, with two in a recessed wet-drop area outside the route to the bunks. If the gallery closes for repair, guests should still reach their rooms and drinking water without crossing the repair area; the cleaning trolley must still have a route from its cupboard to the wet-drop area.

\noindent\textit{Room-only target instruction: Please generate the six-bed dormitory on the arrival storey in this building.}

\par

\paragraph*{\protect\hypertarget{case.044}{}Case 044: CoReWorld/B1628.} \textit{Multiple floors.}
Make a single two-storey farewell centre. One 72-seat farewell room spans both occupied storeys, with its highest part over the far wall and a lower ceiling at arrival. A shallow curved ceiling could soften this transition. Put a high side window above the far wall so mourners notice a change from shade to a clear band of light as they reach their seats. A small family waiting room should feel sheltered beside that arrival edge, with a route to the toilet that remains usable if the main room is shut. Upstairs, keep counselling rooms behind a solid partition on intact floor area.

The bier is 0.75 metres wide and 2.2 metres long. It must travel level from the rear service door to the presentation position without passing any public waiting seat. Keep 12 folding chairs and a mobile lectern in a store reached from behind the presentation position. While one family is leaving and another is arriving for the next service, a trolley must be able to take the chairs to the store without crossing either family route.

\noindent\textit{Room-only target instruction: Please generate the farewell room in this building.}

\par

\paragraph*{\protect\hypertarget{case.045}{}Case 045: CoReWorld/B1635.} \textit{Multiple floors.}
Make a three-storey ferry terminal in one building at a steep shore. At high tide boarding is reached from the middle storey, and at low tide staff take people to the lower landing. Both landing doors belong to this terminal. The waiting hall should be one tall room through the two lowest storeys, with a separate upper waiting edge. Let the approach run beside a blank windward wall and turn just far enough to reveal the water and both landing doors together. Use a straight, sheltered stair and a passenger lift to link the two waiting levels; a slow alternative along a gently ramped indoor promenade is welcome if it keeps those direct choices.

On the bottom storey give people coming off the ferry a short route to the street without sending them through the boarding queue. Provide a 48-seat main wait, a quieter room for eight and a staff office with views to both doors. For the queue, store ten movable posts and their retractable belts in a nearby recessed cupboard. When one landing is closed, the waiting hall, toilet and other landing must stay usable. Keep the route for a 0.75-metre luggage cart clear of the movable posts in both conditions.

\noindent\textit{Room-only target instruction: Please generate the waiting hall spanning the two lowest storeys in this building.}

\par

\paragraph*{\protect\hypertarget{case.046}{}Case 046: CoReWorld/B1636.} \textit{Multiple floors.}
A two-storey animal shelter. Show arriving families the planted court first, then let them look down into the supervised dog introduction hall. That hall needs both storeys of height. A curved enclosing wall should shield the dog's retreat from the upper overlook. Keep the interview room upstairs enclosed on its own floor. In the hall, two washable screens should make a greeting bay with a pair of seats and a separate staff approach behind it. Staff carrying an animal crate need a short route to the wash room, even when the overlook is closed for intake.

\noindent\textit{Room-only target instruction: Please generate the dog introduction hall in this building.}

\par

\paragraph*{\protect\hypertarget{case.047}{}Case 047: CoReWorld/B1640.} \textit{Multiple floors.}
The engineering prototype workshop occupies four storeys. A single fabrication hall rises through the bottom two storeys; the two above contain ordinary enclosed offices and meeting rooms. Cross the high bay with a bridge that connects a six-person review room on one side to a materials reference room on the other. At the centre of the bridge, a person should be able to read the full profile of an upright 3.2-metre test rig below, including its base. I'd prefer a matte concrete wall behind the rig and light from above washing across that wall, so the outline stands out during a review. Leave the rig a 3.0-by-5.0-metre assembly bay with 5.0 metres clear above the floor for lifting. The bridge must sit outside that clearance, with no lights or braces hanging into it.

On the lower floor, the 12-square-metre tool room opens into an area with a 2.5 by 1.2 metre assembly table and two locking wheeled tool cabinets. They should be usable while a loaded 1.4-metre-wide trolley brings the new rig from the service door to the assembly bay without turning. If one part of the high bay is shut off to change the rig, reviewers should still be able to use the bridge and both upper rooms. Give the technicians and visiting reviewers distinct approaches to their entrances.

\noindent\textit{Room-only target instruction: Please generate the fabrication hall spanning the bottom two storeys in this building.}

\par

\paragraph*{\protect\hypertarget{case.048}{}Case 048: CoReWorld/B1653.} \textit{Multiple floors.}
We need a two-storey public plant centre. A growing room for young trees occupies both storeys in height, with ordinary enclosed propagation and staff rooms beside it. Visitors should first see the shaded trunks from a low entrance canopy and then the foliage from an upper walk. Let a curved canopy over the tree room distribute daylight, with a narrow opening of light where the upper walk meets the trees. Give the lower work floor a straight approach to the potting room for an approximately 0.75 by 1.3 m plant trolley. A tray washing day should not close the visitor walk. Keep a wet tray station below that walk, away from its stair and from the level dry area where ordered plants are wrapped.

\noindent\textit{Room-only target instruction: Please generate the growing room for young trees in this building.}

\par

\paragraph*{\protect\hypertarget{case.049}{}Case 049: CoReWorld/B1659.} \textit{Multiple floors.}
Design an emergency coordination centre in a single three-storey building. Make the coordination room a single volume through the lowest two storeys. During a major incident, seated dispatchers below and teams at an upper working gallery need to see the same situation display. Set the eight work positions in the upper gallery on two shallow terraces so the second row can see over the first. The third floor holds shift rest and briefing rooms, away from the tall room. The everyday arrival should be quiet, with a low briefing threshold and an opening onto the tall operations room only after the controlled door. Borrow light from the far wall if it can wash across the ceiling without putting reflections on the display.

Start with six dispatch desks and two mobile map boards. During a surge, two folding support tables are rolled out near the boards. Teams arriving for shift handover must still be able to reach the upper gallery when the tables are in place. Give the ground floor a separate exercise room for twelve people. On a training day staff should be able to shut off the exercise room and keep the live dispatch desks and the communications room in service.

\noindent\textit{Room-only target instruction: Please generate the coordination room in this building.}

\par

\paragraph*{\protect\hypertarget{case.050}{}Case 050: CoReWorld/B1660.} \textit{Multiple floors.}
Make a two-storey materials recovery building for collecting and sorting bulky household goods for reuse. Give it one shared sorting hall that stays open through both floors. In one bay of this hall, put a sorting deck 600 mm above the intake floor and let it meet a straight ramp beside the wall. This is a working deck for examining objects at the bench, not a raised route through the hall. On the floor above, provide a parts store with a transfer hatch into the tall hall, so staff can lower bulky reusable components from the store to the lower intake floor on a hoist. The hatch should be approached from the side and closed whenever the hoist is idle.

Arrange four roll cages along the sorting deck and give the timber inspection bench a clear end so a long door can rest on it flat. A rejected item can be rolled into a separate holding bay without passing the bench again. Keep one receiving lane open while the other is closed for unloading from the upper store. I want staff entering from the side to see the daylight on the sorting bench before they see the rows of cages. A strip of high side windows, offset from the lifting bay, would suit that.

\noindent\textit{Room-only target instruction: Please generate the shared sorting hall spanning both floors in this building.}

\par

\subsection{SceneSmith Prompts}

\paragraph*{\protect\hypertarget{case.051}{}Case 051: SceneSmith/0.} \textit{Single room.}
A bedroom with a bed, two nightstands, and a wardrobe in the corner of the room.

\par

\paragraph*{\protect\hypertarget{case.052}{}Case 052: SceneSmith/7.} \textit{Single room.}
A living room with a TV, sofa, and bookshelf. There is no coffee table in the room.

\par

\paragraph*{\protect\hypertarget{case.053}{}Case 053: SceneSmith/34.} \textit{Single room.}
A dining room with a bar table positioned in the middle of the room. A wooden shelf is mounted on the wall, holding a potted plant and a jug, adding a touch of decor and functionality. Along the wall, there is a fridge and a wine cabinet, providing ample storage and a cohesive design.

\par

\paragraph*{\protect\hypertarget{case.054}{}Case 054: SceneSmith/69.} \textit{Single room.}
A gym-purpose basement featuring a treadmill and an exercise bike positioned against one wall, with a tall mirror mounted on a wall directly facing the exercise bike.

\par

\paragraph*{\protect\hypertarget{case.055}{}Case 055: SceneSmith/93.} \textit{Single room.}
A living room with a comfortable loveseat against the wall, adorned with plush cushions. Next to the loveseat, a small table holds a cup of tea and a remote control. A mid-century style coffee table sits in front of the loveseat with art magazines spread out. A large bookshelf containing books and newspapers lines the wall across from the door.

\par

\paragraph*{\protect\hypertarget{case.056}{}Case 056: SceneSmith/102.} \textit{Single room.}
A small grocery store with two refrigerated display cases along one wall. Two tables near the entrance hold produce bins, each containing at least three fruits. At least four shopping baskets are stacked by the door.

\par

\paragraph*{\protect\hypertarget{case.057}{}Case 057: SceneSmith/108.} \textit{Single room.}
A hotel lobby with a reception desk in the back of the room. A seating area in the center features two sofas facing each other with a coffee table between them. A luggage cart stands near the entrance, and a large chandelier hangs from the ceiling.

\par

\paragraph*{\protect\hypertarget{case.058}{}Case 058: SceneSmith/118.} \textit{Single room.}
A classroom with six student desks, each with a chair. A teacher's desk sits at the front near the chalkboard, which hangs on the wall.

\par

\paragraph*{\protect\hypertarget{case.059}{}Case 059: SceneSmith/123.} \textit{Single room.}
A medical exam room with an exam table, a doctor's stool, and a cabinet with medical supplies and a blood pressure monitor.

\par

\paragraph*{\protect\hypertarget{case.060}{}Case 060: SceneSmith/128.} \textit{Single room.}
A gym with two treadmills and two exercise bikes along the wall. A weight rack holds dumbbells. A squat rack has five 45-pound weight plates stacked next to it. Exercise balls are in the corner, and a large mirror covers one wall.

\par

\paragraph*{\protect\hypertarget{case.061}{}Case 061: SceneSmith/132.} \textit{Single room.}
A robotics lab with two workbenches with robotic arms. Tool shelves on the wall hold tools, and a 3D printer sits in the corner.

\par

\paragraph*{\protect\hypertarget{case.062}{}Case 062: SceneSmith/137.} \textit{Single room.}
A commercial kitchen with a large stainless steel prep table, an industrial stove, a commercial refrigerator, and shelves with pots and pans. A utensil crock holds utensils including a spatula, tongs, and whisk. A cutting board with a chef's knife on top sits on the table.

\par

\paragraph*{\protect\hypertarget{case.063}{}Case 063: SceneSmith/150.} \textit{Single room.}
A pantry with a single three-level shelf. The first level holds at least 10 cans, the second level holds at least 10 pasta packs, and the third level holds at least 10 potatoes.

\par

\paragraph*{\protect\hypertarget{case.064}{}Case 064: SceneSmith/158.} \textit{Single room.}
A dining room with a long table set for 12 people. Each setting has a small plate stacked on a large plate, a glass, a fork, and a knife.

\par

\paragraph*{\protect\hypertarget{case.065}{}Case 065: SceneSmith/164.} \textit{Single room.}
A pottery store with shelves along the walls. The shelves hold at least 30 cups and 30 bowls. There is a table with a large painted bowl.

\par

\paragraph*{\protect\hypertarget{case.066}{}Case 066: SceneSmith/168.} \textit{Single room.}
A closet with a shoe rack holding exactly 5 pairs of shoes.

\par

\paragraph*{\protect\hypertarget{case.067}{}Case 067: SceneSmith/172.} \textit{Single room.}
A playroom with two bins. One bin contains 2 teddy bears. The other bin contains at least 5 wooden blocks. There is a carpet with a toy car and a toy train. There is a pile of lego blocks on the carpet containing at least 5 blocks.

\par

\paragraph*{\protect\hypertarget{case.068}{}Case 068: SceneSmith/177.} \textit{Single room.}
An Art Deco styled living room. The room features an Art Deco style sofa with geometric patterns, an Art Deco style coffee table positioned in front of the sofa, and an Art Deco style floor lamp with a geometric shade.

\par

\paragraph*{\protect\hypertarget{case.069}{}Case 069: SceneSmith/180.} \textit{Single room.}
A steampunk styled home office. The room features a steampunk desk with brass fittings and exposed gears, a steampunk style desk lamp with copper pipes and vintage bulb, a steampunk themed wall clock with visible clockwork mechanisms, and a steampunk styled office chair with leather and metal accents.

\par

\paragraph*{\protect\hypertarget{case.070}{}Case 070: SceneSmith/184.} \textit{Single room.}
A Frozen themed nursery. The room features a Frozen themed crib with Elsa and Anna bedding, a Frozen themed rocking chair, a Frozen themed rug with snowflake patterns on the floor, a Frozen themed lamp on a side table, a Frozen poster on the wall, and a Frozen themed toy box for storage.

\par

\paragraph*{\protect\hypertarget{case.071}{}Case 071: SceneSmith/185.} \textit{Single floor.}
A compact studio apartment with a single open-plan room and a bathroom. The studio contains a bed against the wall, a sofa, and a desk with a chair. The bathroom has a toilet, a sink, and a blue bathtub.

\noindent\textit{Room-only target instruction: Please generate the open-plan living and sleeping room in this building.}

\par

\paragraph*{\protect\hypertarget{case.072}{}Case 072: SceneSmith/195.} \textit{Single floor.}
A two-bedroom apartment with a master bedroom, a second bedroom, a living room, a hallway, and a bathroom. The master bedroom has a bed and a nightstand. The second bedroom has a bed and a desk with a chair. The living room has a sofa, a coffee table, and a TV. The hallway has a coat rack. The bathroom has a toilet, a sink, and a bathtub.

\noindent\textit{Room-only target instruction: Please generate the master bedroom in this building.}

\par

\paragraph*{\protect\hypertarget{case.073}{}Case 073: SceneSmith/199.} \textit{Single floor.}
A dental office with a reception-waiting area, two exam rooms, an X-ray room, a corridor, and a bathroom. The reception-waiting area has a reception desk with a computer and three chairs. The first exam room has a dental chair and a cabinet. The second exam room has a dental chair and a sink. The X-ray room has an X-ray machine. The corridor has a bench. The bathroom has a toilet and a sink.

\noindent\textit{Room-only target instruction: Please generate the first dental exam room in this building.}

\par

\paragraph*{\protect\hypertarget{case.074}{}Case 074: SceneSmith/201.} \textit{Single floor.}
A co-working space with an open office, two meeting rooms, a lounge, a kitchen, a reception, and a bathroom. The open office has four desks with chairs and computers. The first meeting room has a conference table with six chairs. The second meeting room has a whiteboard and four chairs. The lounge has two sofas and a coffee table. The kitchen has a refrigerator and a microwave on a counter. The reception has a reception desk with a computer. The bathroom has a toilet and a sink.

\noindent\textit{Room-only target instruction: Please generate the open office in this building.}

\par

\paragraph*{\protect\hypertarget{case.075}{}Case 075: SceneSmith/209.} \textit{Single floor.}
A boutique hotel with a reception, four guest bedrooms with en-suite bathrooms, a restaurant, a kitchen, a gym, a lounge, and a corridor. The reception has a desk with a computer and two armchairs. The first guest bedroom has a bed with two nightstands and its bathroom has a toilet, a sink, and a shower. The second guest bedroom has a bed and a desk and its bathroom has a toilet, a sink, and a bathtub. The third guest bedroom has a bed and an armchair and its bathroom has a toilet, a sink, and a shower. The fourth guest bedroom has a bed and a wardrobe and its bathroom has a toilet, a sink, and a bathtub. The restaurant has four dining tables with chairs. The kitchen has a refrigerator, a stove, and a counter. The gym has a treadmill and a weight rack with dumbbells. The lounge has two sofas and a coffee table. The corridor has a console table with a vase on top.

\noindent\textit{Room-only target instruction: Please generate the first guest bedroom in this building.}

\par

\subsection{Text2BIM Prompts}

\paragraph*{\protect\hypertarget{case.076}{}Case 076: Text2BIM/1.} \textit{Multiple floors.}
I want to build a two-story hotel with eight rooms on each floor. The rooms are arranged in groups of four on each side, separated by a 4-meter-wide corridor in the middle. Each room has a door and a window. The doors of the rooms are on the corridor side of the wall, and the windows are on the outside wall of the building. The building should have a wooden pitched roof and brick walls.

\noindent\textit{Room-only target instruction: Please generate the hotel guest room in this building.}

\par

\paragraph*{\protect\hypertarget{case.077}{}Case 077: Text2BIM/2.} \textit{Multiple floors.}
Create a basic 3D model of a four-story residential house with dimensions of 5 by 3 meters.

\noindent\textit{Room-only target instruction: Please generate the ground-floor interior space in this building.}

\par

\paragraph*{\protect\hypertarget{case.078}{}Case 078: Text2BIM/3.} \textit{Single floor.}
Create a single-story residential house with a total floor area of 120 square meters. Include three bedrooms, two bathrooms, a kitchen, and a living room. The house should have a wooden pitched roof, and incorporate at least four windows and one main entrance door. Use the concrete walls.

\noindent\textit{Room-only target instruction: Please generate the living room in this building.}

\par

\paragraph*{\protect\hypertarget{case.079}{}Case 079: Text2BIM/4.} \textit{Single floor.}
Create a building with three connected sections. Each section should be a rectangle (10m x 5m) with walls of 3 meters in height. The sections should be connected by 5-meter-long walls. Add slabs and a continuous, concrete pitched roof that covers all sections. Add doors and windows to each section. Choose the right material for the wall.  

\noindent\textit{Room-only target instruction: Please generate the interior space of one of the three connected rectangular sections in this building.}

\par

\paragraph*{\protect\hypertarget{case.080}{}Case 080: Text2BIM/5.} \textit{Multiple floors.}
Create an 3-story L-shaped house with each leg of the L being 8 meters long and 4 meters wide. Place a door at the corner of the L and a window on each side of the L. I want the whole building to be made of wood.

\noindent\textit{Room-only target instruction: Please generate the ground-floor interior space in this building.}

\par

\paragraph*{\protect\hypertarget{case.081}{}Case 081: Text2BIM/6.} \textit{Single room.}
Design a building with a complex polygonal footprint (e.g., hexagonal). Each side of the hexagon should be 5 meters. Add a slab for the floor and a pitched roof. Include a door on one side and a window on each of the other sides.

\par

\paragraph*{\protect\hypertarget{case.082}{}Case 082: Text2BIM/7.} \textit{Multiple floors.}
Construct a residential building with a rectangular footprint (15m x 10m), a pitched roof and two floors. Create balconies by extending the floor slab outwards from the exterior walls on the first floor. Add doors and windows to each floor. Make sure that the balconies are accessible from the inside.

\noindent\textit{Room-only target instruction: Please generate the upper-floor interior space in this building.}

\par

\paragraph*{\protect\hypertarget{case.083}{}Case 083: Text2BIM/8.} \textit{Single floor.}
Construct a modern office building with a rectangular base of 20 meters by 20 meters. Set the wall height to 3 meters. Include four rooms (5x5 meters each) along the perimeter, with a central open space. Add doors and windows to each room and a main entrance door to the building. 

\noindent\textit{Room-only target instruction: Please generate the one of the perimeter rooms in this building.}

\par

\paragraph*{\protect\hypertarget{case.084}{}Case 084: Text2BIM/9.} \textit{Multiple floors.}
Design a two-story apartment building with an H-shapped base. Each floor consists of two apartments with two rooms each.

\noindent\textit{Room-only target instruction: Please generate the one room in one apartment in this building.}

\par

\paragraph*{\protect\hypertarget{case.085}{}Case 085: Text2BIM/10.} \textit{Single floor.}
Create a T-shaped, single-story building with a horizontal section of 10 meters x 30 meters and a vertical section of 10 meters x 20 meters. Connect the two sections by placing a door at their junction. Each section has three windows. The entire building is made of concrete.

\noindent\textit{Room-only target instruction: Please generate the interior space of the horizontal section in this building.}

\par

\paragraph*{\protect\hypertarget{case.086}{}Case 086: Text2BIM/11.} \textit{Multiple floors.}
Design a two-story mixed-material building with a brick first floor and wooden second floor. The footprint should be 12m x 8m. Include 3 rooms on each floor with appropriate doors and windows.

\noindent\textit{Room-only target instruction: Please generate the one room on the first floor in this building.}

\par

\paragraph*{\protect\hypertarget{case.087}{}Case 087: Text2BIM/12.} \textit{Multiple floors.}
Create a three-story building where each floor uses different wall materials: concrete ground floor, brick first floor, and wood second floor. The building should be 10m x 10m with two rooms per floor separated by interior walls.

\noindent\textit{Room-only target instruction: Please generate the one room on the ground floor in this building.}

\par

\paragraph*{\protect\hypertarget{case.088}{}Case 088: Text2BIM/13.} \textit{Multiple floors.}
Build a two-story community center with a cross-shaped floor plan. Each arm of the cross should be 6m x 4m. The center intersection should be a 4m x 4m open space. Add doors at the end of each arm and windows on the outer walls. Use brick walls and a wooden pitched roof.

\noindent\textit{Room-only target instruction: Please generate the central open space at the cross intersection in this building.}

\par

\paragraph*{\protect\hypertarget{case.089}{}Case 089: Text2BIM/14.} \textit{Multiple floors.}
Design a three-story residential building with a U-shaped footprint. The main section should be 16m x 8m, with two 6m x 4m wings. Each floor should contain four apartments. Place the main entrance at the center of the U and individual apartment doors along interior corridors.

\noindent\textit{Room-only target instruction: Please generate the interior space within one apartment in this building.}

\par

\paragraph*{\protect\hypertarget{case.090}{}Case 090: Text2BIM/15.} \textit{Single floor.}
Create a single-story community center with a large central hall (15m x 10m) surrounded by 6 smaller rooms (3m x 4m each) on three sides. Each small room should have a door connecting to the central hall and a window on the exterior wall.

\noindent\textit{Room-only target instruction: Please generate the central hall in this building.}

\par

\paragraph*{\protect\hypertarget{case.091}{}Case 091: Text2BIM/16.} \textit{Multiple floors.}
Design a two-story library with an open floor plan. The ground floor (18m x 12m) should have one large open space with walls on three sides. The upper floor should be divided into four study rooms with windows.

\noindent\textit{Room-only target instruction: Please generate the one upper-floor study room in this building.}

\par

\paragraph*{\protect\hypertarget{case.092}{}Case 092: Text2BIM/17.} \textit{Multiple floors.}
Create a two-story building with a combination of multiple roofs. The main section (10m x 8m) should have a pitched roof, while an attached single-story extension (5m x 8m) has another roof.

\noindent\textit{Room-only target instruction: Please generate the upper-floor interior space of the two-storey main section in this building.}

\par

\paragraph*{\protect\hypertarget{case.093}{}Case 093: Text2BIM/18.} \textit{Single room.}
Create a single-story octagonal pavilion with each side measuring 3m. Place a door on one side and windows on alternating sides. Use wooden walls and a pyramidal roof converging to a central point.

\par

\paragraph*{\protect\hypertarget{case.094}{}Case 094: Text2BIM/19.} \textit{Multiple floors.}
Design a two-story building with a stepped footprint. The ground floor should be 12m x 12m, and the upper floor should be 8m x 8m, centered on the lower floor. Add a terrace on the exposed lower roof and ensure door access from the upper floor to the terrace.

\noindent\textit{Room-only target instruction: Please generate the upper-floor interior space in this building.}

\par

\paragraph*{\protect\hypertarget{case.095}{}Case 095: Text2BIM/20.} \textit{Single floor.}
Create a single-story building with a rectangular footprint (40m x 25m) featuring a figure-8 circulation pattern. The corridors should form two connected loops with resident rooms on the exterior and common spaces in the interior courtyards. Use concrete walls.

\noindent\textit{Room-only target instruction: Please generate the resident room in this building.}

\par

\paragraph*{\protect\hypertarget{case.096}{}Case 096: Text2BIM/21.} \textit{Multiple floors.}
Build a three-story apartment building where each floor has a different layout. First floor: two large units; second floor: three medium units; third floor: four small units. Each unit should have its own entrance door and at least two windows.

\noindent\textit{Room-only target instruction: Please generate the interior space within one dwelling unit in this building.}

\par

\paragraph*{\protect\hypertarget{case.097}{}Case 097: Text2BIM/22.} \textit{Multiple floors.}
Build a three-story building with a different footprint on each floor: rectangular ground floor (15m x 10m), L-shaped first floor, and T-shaped top floor. Ensure structural continuity between floors.

\noindent\textit{Room-only target instruction: Please generate the ground-floor interior space in this building.}

\par

\paragraph*{\protect\hypertarget{case.098}{}Case 098: Text2BIM/23.} \textit{Multiple floors.}
Create a two-story office building with an atrium. The building footprint should be 16m x 16m with a 4m x 4m central void through both floors. Surround the void with corridors and place offices around the perimeter with windows on exterior walls. Don't let the roof cover atrium.

\noindent\textit{Room-only target instruction: Please generate the perimeter office in this building.}

\par

\paragraph*{\protect\hypertarget{case.099}{}Case 099: Text2BIM/24.} \textit{Single floor.}
Build a single-story school with a 25m x 10m footprint containing five classrooms of equal size arranged linearly. Each classroom should have a door to a 2m wide corridor on one side and two windows on the opposite exterior wall. Use brick walls and a pitched roof.

\noindent\textit{Room-only target instruction: Please generate the classroom in this building.}

\par

\paragraph*{\protect\hypertarget{case.100}{}Case 100: Text2BIM/25.} \textit{Multiple floors.}
Build a two-story house with complex interior wall arrangements. The ground floor should have 7 interconnected rooms of varying sizes, and the upper floor should have 5 bedrooms arranged around a central hallway. The building footprint should be approximately 16m x 12m.

\noindent\textit{Room-only target instruction: Please generate the upper-floor bedroom in this building.}

\par

\endgroup

\end{document}